\pdfoutput=1
\documentclass[11pt]{article}
\usepackage[margin=1in]{geometry}
\usepackage[T1]{fontenc}
\usepackage{lmodern}
\usepackage{microtype}
\usepackage[round]{natbib}
\usepackage{authblk}
\usepackage{amsmath,amssymb,amsthm}
\usepackage{thmtools}
\usepackage{mathtools}
\usepackage{bm}
\usepackage{enumitem}
\usepackage{hyperref}
\usepackage{url}
\usepackage{titletoc}
\usepackage{graphicx}
\usepackage{xcolor}
\usepackage{wrapfig}
\hypersetup{
  colorlinks=true,
  linkcolor=blue!60!black,
  citecolor=blue!60!black,
  urlcolor=blue!60!black,
  pdftitle={Alignment and Convergence Analyses of Gradient Flow in Two-Layer Convolutional Neural Networks},
  pdfauthor={Wang Xiang, Saptarshi Chakraborty}
}

\theoremstyle{plain}
\newtheorem{theorem}{Theorem}
\newtheorem{lemma}{Lemma}
\newtheorem{proposition}{Proposition}
\newtheorem{corollary}{Corollary}
\theoremstyle{definition}
\newtheorem{definition}{Definition}
\newtheorem{assumption}{Assumption}
\theoremstyle{remark}

\newcommand{\R}{\mathbb{R}}

\newcommand{\E}{\mathbb{E}}
\newcommand{\Prob}{\mathbb{P}}
\newcommand{\Sphere}{\mathbb{S}}
\newcommand{\ind}{\mathbf{1}}

\newcommand{\Leb}{\operatorname{Leb}}
\newcommand{\sgn}{\operatorname{sign}}

\newcommand{\norm}[1]{\left\lVert #1 \right\rVert}
\newcommand{\inner}[2]{\langle #1,\, #2 \rangle}
\newcommand{\abs}[1]{\left\lvert #1 \right\rvert}
\newcommand{\cossim}[2]{\cos\!\left(#1,#2\right)}

\newcommand{\xa}{x_a}
\newcommand{\ths}{\theta_\star}
\newcommand{\us}{\bu_\star}

\newcommand{\Pp}{\mathcal{P}}
\newcommand{\Sp}{\mathcal{S}_+}
\newcommand{\Sm}{\mathcal{S}_-}
\newcommand{\Vp}{\mathcal{V}_+}
\newcommand{\Vm}{\mathcal{V}_-}
\newcommand{\Ip}{\mathcal{I}_+}
\newcommand{\Imn}{\mathcal{I}_-}
\newcommand{\Amc}{\mathcal{A}}

\newcommand{\Xmax}{X_{\max}}
\newcommand{\Wmax}{W_{\max}}
\newcommand{\sxi}{\sigma_\xi}
\newcommand{\Vsig}{V_{\mathrm{sig}}}

\newcommand{\bxi}{\bm{\xi}}
\newcommand{\bu}{\bm{u}}
\newcommand{\bv}{\bm{v}}
\newcommand{\bw}{\bm{w}}
\newcommand{\bx}{\bm{x}}
\newcommand{\by}{\bm{y}}
\newcommand{\bz}{\bm{z}}
\newcommand{\bg}{\bm{g}}
\newcommand{\bs}{\bm{s}}
\newcommand{\bp}{\bm{p}}
\newcommand{\br}{\bm{r}}
\newcommand{\be}{\bm{e}}
\newcommand{\bX}{\bm{X}}
\newcommand{\bmu}{\bm{\mu}}

\newcommand{\mus}{\mu_\star}
\newcommand{\RA}{R_{\Amc}}
\newcommand{\rmin}{\rho_{\min}}
\newcommand{\Rmin}{R_{\min}}

\newcommand{\Tw}{T}                 %
\newcommand{\resid}{\varrho}        %

\newcommand{\rev}[1]{#1}
\newcommand{\xg}[1]{x_{a,#1}^{\gamma}}   %
\newcommand{\Gpar}{G_{\parallel}}        %

\title{Alignment and Convergence Analyses of Gradient Flow in Two-Layer Convolutional Neural Networks}

\author{Wang Xiang\thanks{Email: \texttt{swanx@umich.edu}}\ }
\author{Saptarshi Chakraborty\thanks{Email: \texttt{saptarsc@umich.edu}}}
\affil{Department of Statistics, University of Michigan}
\date{}
\begin{document}

\maketitle

\begin{abstract}
Understanding why gradient-based training of neural networks learns to extract signal and ignore noise remains a central open problem in deep learning theory. We take a step toward this goal by analyzing the gradient-flow dynamics of two-layer ReLU convolutional networks with sum-pooling, trained on the exponential or logistic loss for binary classification from a small, balanced initialization. Each input consists of one signal patch and some noise patches; the signal patches of the two classes lie in two well-separated, nearly antipodal cones, so that the label-signed signal patches share a common axis $\boldsymbol{u}_\star$, and the noise patches are orthogonal to the signal subspace. Our main result indicates that during the early phase of the training, every filter that activates a signal patch of its own class at initialization aligns with either $\boldsymbol{u}_\star$ or $-\boldsymbol{u}_\star$, depending on the sign of its second-layer weight, to a prescribed cosine $\boldsymbol{c}^\star$ and within an explicit time determined by the signal geometry; such a filter thereafter activates every signal patch of its class and none of the other class. The alignment is driven by a self-reinforcing feedback mechanism. Since same-class signal patches lie in a narrow cone, every activated signal patch pushes the filter toward all the others, thus toward the axis. The noise patches, being orthogonal to the signal subspace, enter the analysis only through a single scalar that bounds their aggregate effect. In the second phase of the training, the projection of the aligned filter onto $\pm \boldsymbol{u}_\star$ grows monotonically, and the training loss decays at rate $\mathcal{O}(1/t)$. Experiments on synthetic and MNIST data confirm the two phases.

\end{abstract}

\section{Introduction}\label{sec:intro}
Neural networks trained by gradient descent from a small random initialization,
without explicit regularization, routinely generalize well despite being heavily
overparametrized. A leading explanation is the implicit bias of the training
algorithm: first-order methods started near the origin favor sparse or low-rank
solutions, a phenomenon established for matrix factorization
\citep{gunasekar2017implicit,li2018algorithmic,arora2019implicit,stoger2021small}
and for linear networks, whose weights are learned one singular direction at a
time \citep{saxe2014exact,gidel2019implicit,jacot2021saddle,pesme2023saddle}.
For a network of fixed width, the scale of the initialization controls the regime of training: a large initialization places it in the kernel regime, where the parameters barely move and the network behaves as its linearization, and a small one in the rich regime, where the features change substantially and the implicit bias departs from that of the kernel \citep{chizat2019lazy,woodworth2020kernel}.

For two-layer ReLU networks the rich regime has a concrete geometric
description. \citet{maennel2018gradient} observed that, in the limit of a
vanishing initialization, first-layer neurons first rotate toward one of finitely
many directions determined by the data while their norms stay small, and only
afterwards grow to fit the labels. This ``align, then fit'' picture underlies a
line of results on shallow ReLU networks: on orthogonally separable data the
neurons converge to the positive or the negative data center and the first-layer
weights become low-rank \citep{phuong2021inductive}; on orthogonal inputs the
whole trajectory can be described \citep{boursier2022gradient}, and on
correlated inputs generated by a single neuron as well
\citep{chistikov2023learning}; on two nearly parallel data points that are linearly but not orthogonally separable, the trajectory passes through four phases in which the activation pattern first simplifies and then grows again \citep{wang2023understanding}; the
alignment phase explains the simplicity bias of the learned classifier
\citep{lyu2021gradient,tsoy2024simplicity} and, through
the margin-maximization results for homogeneous networks
\citep{lyu2020gradient,ji2020directional,chizat2020implicit}, the solution
reached at the end of training. \citet{min2024early} made the early phase
quantitative for a finite initialization scale $\epsilon$: the directional
dynamics of every neuron follow, up to a controlled error, the signed sum of the
inputs it activates during a window of length $\Theta(\frac1n\log\frac1\epsilon)$, and
on this window a neuron can only gain activations on inputs of its own class and
lose activations on inputs of the other class, so that alignment is reached in
time $O(\log n/\sqrt\mu)$, where $\mu$ measures the separation of the data.
Related alignment mechanisms have been analyzed at non-small initialization
\citep{wang2022early,frei2023implicit,kou2023implicit}
and for general homogeneous networks \citep{kumar2024directional,kumar2025early,bantzis2026saddle}.
All of these results concern fully connected networks, in which a neuron sees each
input as a single vector.

On the other hand, the theory of convolutional networks has developed along a different path. For
linear convolutional networks, gradient descent is biased toward sparsity in the
frequency domain \citep{gunasekar2018implicit}, the geometry of the function
space is understood \citep{kohn2022geometry}, and convergence of the gradient
flow has recently been established \citep{diederen2026convergence}; hierarchical
tensor factorizations give a related picture for deep convolutional
architectures \citep{razin2022implicit}. For nonlinear one-hidden-layer
convolutional networks, early results establish convergence of gradient descent
for a single filter on Gaussian inputs \citep{brutzkus2017globally,du2018gradient}.
The most developed line studies two-layer convolutional networks with
sum-pooling on patch data, in which each input carries one label-dependent
signal patch and otherwise noise patches: with polynomial ReLU activations
\citep{cao2022benign}, with ReLU activations and label noise
\citep{kou2023benign}, with XOR-type signals \citep{meng2024benign}, with
several signal ``views'' \citep{allenzhu2023towards}, and under momentum or
adaptive methods \citep{jelassi2022towards,zou2023understanding}. These works
decompose every filter into a signal coefficient and noise coefficients and
track these scalars over the entire trajectory, which determines whether the
trained network generalizes. What the current literature do not provide, however, is a description of the
filter directions: whether, when, and toward which direction the filters align
before their norms grow, and which filters take part. In the fully connected
case, this is precisely the content of the early alignment phase; for
convolutional networks it has not been well-understood.

The quantitative theory of small initialization rests on a two-step structure. Near the origin the loss is approximately linear in the network output, so for a window of time of order $\log(1/\epsilon)$ the weights stay small while their directions follow a flow that depends only on the data \citep{maennel2018gradient,min2024early,kumar2024directional}; once the directions have settled, the norms grow and the trajectory passes through a sequence of saddles at which the effective rank of the weights increases \citep{jacot2021saddle,pesme2023saddle,bantzis2026saddle}. Turning the first step into a theorem requires two estimates: the error of the directional approximation over the whole window, and the time the directions need to converge, which must be shorter than the window. For fully connected networks both are available \citep{min2024early}. The resulting alignment is not unconditionally beneficial, since it produces sparse features but can also trap the gradient flow at spurious stationary points \citep{boursier2025early}. Carrying this program to convolutional networks meets three obstacles. First, the object that drives a filter changes: it is the signed sum of the patches the filter activates, typically a few signal patches together with many noise patches. Noise patches carry no label information, so the pairwise-correlation condition on which the fully connected analysis relies, and which ensures that every change of the activation pattern goes in the right direction, fails once patches are the unit of activation. Second, the noise has to be controlled uniformly over all filter directions, because the filters are data-dependent; the resulting bound is linear in \rev{the number $P$ of patches per input}, since the $P-1$ noise patches of one input share its label and add coherently. Third, sum-pooling shortens the window: each filter contributes $P$ terms to the output, the directional approximation is valid for a window shorter by a factor of $P$, and the initialization scale has to compensate for this.
\paragraph{Contributions.}
We provide a complete, non-asymptotic analysis of the gradient flow for a
two-layer ReLU convolutional network with sum-pooling trained on patch data
for binary classification with a balanced initialization of small scale. Our data model is the
signal--noise patch model similar to the setting of \citet{cao2022benign,kou2023benign}, with the
distributional assumptions on the signal replaced by a geometric one: the signal
patches of the two classes lie in two narrow, nearly antipodal cones. Under this assumption the label-signed signal patches lie within a fixed angle of a single direction $\us$, the bisector of the two class axes, and the analysis tracks every filter through one scalar, its cosine with $\us$.
\begin{itemize}[leftmargin=*,itemsep=2pt,topsep=2pt]
\item \emph{Early alignment} (Theorem~\ref{thm:main}, Part~1). For an explicit upper bound on $\epsilon$, every filter that activates a signal patch of its own class at initialization aligns with $\pm\us$ to a prescribed cosine within an explicit time $t_1$, and from then on activates every signal patch of its class and none of the other class. The time $t_1$ depends on the cone geometry, the prescribed cosine, the initialization margin and the class signal masses, and contains no logarithmic factor in the number of samples.
\item \emph{Mechanism.} Two facts drive the proof. The set of signal patches a filter activates can change in one direction only, although the filter may activate and deactivate noise patches freely; and the rate at which a filter turns toward $\pm\us$ admits an explicit lower bound in every region of the sphere, including the directions nearly orthogonal to $\us$, where a filter may activate only a few of the signal patches, possibly a single one. A potential function that rescales time by the available drift then yields $t_1$ directly, without counting activation transitions.
\item \emph{Noise.} The noise enters the analysis through a single deterministic quantity, $G$, the largest norm of a signed sum of noise patches that one direction can activate, and Theorem~\ref{thm:main} holds for any noise, random or not, for which $G$ satisfies Assumption~\ref{asm:snr}. Independent sub-Gaussian noise is one sufficient way to meet this condition: a uniform argument over all activation patterns bounds $G$ by a quantity that grows linearly in $P$ up to a logarithmic factor and as $\sqrt n$ in the sample size.
\item \emph{Final convergence} (Theorem~\ref{thm:main}, Part~2). After alignment the filters never leave their signal cone, the projection of each filter onto $\pm\us$ grows monotonically, and the loss decays at rate $O(1/t)$ after an explicit transition time.
\end{itemize}

Experiments on synthetic patch data and on MNIST confirm that alignment precedes fitting and identify the initialization scale and noise level at which it degrades (Section~\ref{sec:exp}).

\section{Preliminaries}\label{sec:setup}

\subsection{Problem setting}\label{sec:problem}
An input datum is a collection of $P$ patches
$\bX=[\bx^{(1)},\dots,\bx^{(P)}]\in\R^{D\times P}$. We consider a two-layer ReLU
convolutional network with a single shared filter bank
$W=[\bw_1,\dots,\bw_h]\in\R^{D\times h}$, second-layer weights
$\bv=[v_1,\dots,v_h]^\top\in\R^{h}$, and sum-pooling:
\begin{equation}\label{eq:network}
  f(\bX;W,\bv)
  \;=\;
  \sum_{j=1}^{h} v_j \sum_{p=1}^{P}\sigma\left(\langle \bw_j, \bx^{(p)}\rangle \right),
  \qquad \sigma(z)=\max\{z,0\}.
\end{equation}
Given a training set $\{(\bX_i,y_i)\}_{i=1}^n$ with $y_i\in\{\pm1\}$, we train
with the exponential loss $\ell(y,\hat y)=\exp(-y\hat y)$ or the logistic loss
$\ell(y,\hat y)=2\log(1+\exp(-y\hat y))$ on
$L(W,\bv)=\sum_{i=1}^n \ell(y_i, f(\bX_i;W,\bv))$, via the gradient flow (GF)
\begin{equation}\label{eq:gf}
  \dot W=-\nabla_W L(W,\bv),\qquad \dot\bv=-\nabla_{\bv}L(W,\bv),
\end{equation}
\rev{where} the factor of two in the logistic loss is introduced to facilitate a unified analysis of the two loss functions under a common notation. \rev{Since $\sigma$ is not differentiable at $0$, the loss is not differentiable at parameters for which some pre-activation $\inner{\bw_j}{\bx_i^{(p)}}$ vanishes, and \eqref{eq:gf} is understood as a differential inclusion. A \emph{solution} is a trajectory $(W(t),\bv(t))_{t\ge0}$, absolutely continuous on compact intervals, such that for almost every $t$ the chain-rule expression of \eqref{eq:gf} holds with each $\sigma'(\inner{\bw_j}{\bx_i^{(p)}})$ replaced by a number $\gamma_{jip}(t)$ that equals $1$ if the pre-activation is positive, $0$ if it is negative, and lies in $[0,1]$ if it vanishes (Definition~\ref{def:solution}). Every solution of the Clarke inclusion $(\dot W,\dot\bv)\in-\partial L(W,\bv)$, the usual notion of gradient flow for ReLU networks \citep{lyu2020gradient,ji2020directional}, is of this form. Solutions exist for all $t\ge0$ from every initialization, and for almost every $t$ their velocity is determined by the current parameters, as minus the element of minimal norm of the admissible set (Propositions~\ref{prop:existence} and~\ref{prop:minnorm}). Fixing a value of $\sigma'(0)$ instead is not sufficient: under Assumptions~\ref{asm:noise}--\ref{asm:snr} below, an absolutely continuous trajectory satisfying \eqref{eq:gf} almost everywhere with $\sigma'(0)=0$ may cease to exist before the alignment time (Proposition~\ref{prop:counterexample}). All our statements hold for every solution in the above sense; Appendix~\ref{app:solutions} is devoted to this notion.}
Throughout, $\Ip=\{i:y_i=+1\}$, $\Imn=\{i:y_i=-1\}$, and
$\Xmax:=\max_{i\in[n],\,p\in[P]}\norm{\bx_i^{(p)}}$.

\paragraph{Balanced small initialization.}
Given a matrix $W_0\in\R^{D\times h}$ with nonzero columns and a scale
$\epsilon>0$, we initialize
\begin{equation}\label{eq:init}
  W(0)=\epsilon W_0,\qquad
  v_j(0)\in\{\norm{\bw_j(0)},-\norm{\bw_j(0)}\},\quad j\in[h],
\end{equation}
and write $\Wmax:=\max_{j}\norm{[W_0]_{:,j}}$. Thus $W_0$ fixes the initial
shape of the filters, $\epsilon$ their scale, and only the sign of $v_j(0)$
remains to be chosen; we are interested in the regime where $\epsilon$ is
small. The initialization is balanced, $v_j(0)^2=\norm{\bw_j(0)}^2$, and the
gradient flow preserves both the balance and the sign of $v_j$
(Lemma~\ref{lem:balance}), so the sign of $v_j(0)$ splits the neurons once and
for all into $\Vp:=\{j:v_j(0)>0\}$ and $\Vm:=\{j:v_j(0)<0\}$. Balancedness is
a standard technical device to simplify the analysis \citep{phuong2021inductive,boursier2022gradient,min2024early};
our experiments use an unbalanced Gaussian initialization of small variance.

\begin{sloppypar}
\paragraph{Notation.}
For nonzero $\bx,\by$ we write $\cossim{\bx}{\by}=\inner{\bx}{\by}/(\norm{\bx}\norm{\by})$
and $\angle(\bx,\by):=\arccos\cossim{\bx}{\by}\in[0,\pi]$; the angle is a metric on
the unit sphere. For nonzero $\bw$, $\Pp_{\bw}=I-\bw\bw^{\top}/\norm{\bw}^2$ is
the orthogonal projection onto $\bw^{\perp}$. The \emph{signed activation field}
of a filter $\bw$ is the signed sum of the patches it activates,
  \(\xa(\bw)\;:=\;\sum_{(i,p):\,\inner{\bw}{\bx_i^{(p)}}>0} y_i\,\bx_i^{(p)}.\)
\end{sloppypar}

\subsection{Data model and assumptions}\label{sec:data}
\begin{figure}[t]
\centering
\begin{minipage}[c]{0.47\linewidth}
  \centering
  \includegraphics{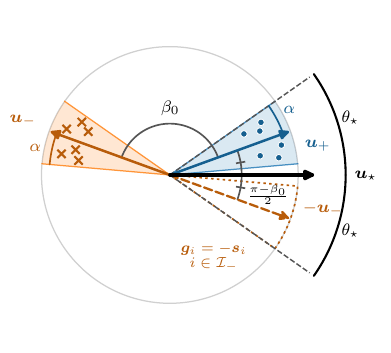}
\end{minipage}\hfill
\begin{minipage}[c]{0.50\linewidth}
  \caption{The two-cone signal model in the signal plane
  (Definition~\ref{def:model}; angles not to scale). Positive signal patches
  (blue dots) lie within angle $\alpha$ of the class axis $\bu_+$, negative ones
  (orange crosses) within $\alpha$ of $\bu_-$, and the class axes make an angle
  $\beta_0>\pi/2$. Signing the negative patches by their labels reflects their
  cone through the origin (dotted), and the common axis $\us$ bisects the angle
  between $\bu_+$ and $-\bu_-$, so that every signed generator $\bg_i=y_i\bs_i$
  lies within $\ths=(\pi-\beta_0)/2+\alpha$ of $\us$ (dashed rays).}
  \label{fig:model}
\end{minipage}
\end{figure}

Each input consists of one patch carrying the class information and $P-1$
patches carrying noise, and the signal patches of the two classes are confined
to two cones around two class axes (Figure~\ref{fig:model}).

\begin{definition}[Two-cone signal--noise patch model]\label{def:model}
Let $\Ip:=\{i\in[n]:y_i=+1\}$ and $\Imn:=\{i\in[n]:y_i=-1\}$, both nonempty.
Each input consists of one \emph{signal} patch and $P-1$ \emph{noise} patches,
\[
  \bx_i^{(1)}=\bs_i\in\R^D\setminus\{0\},\qquad
  \bx_i^{(p)}=\bxi_i^{(p)},\quad 2\le p\le P,
\]
and $\Vsig:=\operatorname{span}\{\bs_i:i\in[n]\}$ denotes the signal subspace.
The model is parametrized by two unit vectors $\bu_+,\bu_-\in\Vsig$, the
\emph{class axes}, and a half-angle $\alpha\in[0,\pi/4)$. For $\bu_+$ and $\bu_-$, we can set them as $\bu_+ = \sum_{i\in I+}s_i/\norm{\sum_{i\in I+}s_i}, \bu_- = \sum_{i\in I-}s_i/\norm{\sum_{i\in I-}s_i}.$
\end{definition}

We write $\bg_i:=y_i\bs_i$ for the \emph{signed generators},
$\rho_i:=\norm{\bs_i}$ for the signal norms, and
$\rmin:=\min_i\rho_i$, $R_\pm:=\sum_{i\in\mathcal I_\pm}\rho_i$,
$\Rmin:=\min\{R_+,R_-\}$, $R:=R_++R_-$. For $\Amc\subseteq[n]$ we write
$\RA:=\sum_{i\in\Amc}\rho_i$ and $\bz_\Amc:=\sum_{i\in\Amc}\bg_i$. The
\emph{signal cones} are
\begin{equation}\label{eq:Scones}
  \Sp:=\big\{\bw\in\R^D:\inner{\bw}{\bg_i}>0\ \ \forall i\in[n]\big\},
  \qquad
  \Sm:=-\Sp ;
\end{equation}
since $\inner{\bw}{\bg_i}=y_i\inner{\bw}{\bs_i}$, a filter in $\Sp$ activates
every positive signal patch and no negative one, and a filter in $\Sm$ the
opposite. Let $\nu_0:=\inner{\bu_+}{\bu_-}$ and $\beta_0:=\arccos\nu_0$.
Whenever $\bu_+\neq\bu_-$, we define the \emph{common signal axis} and the
associated angle and cosines
\begin{equation}\label{eq:axis}
  \us:=\frac{\bu_+-\bu_-}{\norm{\bu_+-\bu_-}}\in\Vsig,\qquad
  \ths:=\frac{\pi-\beta_0}{2}+\alpha,\qquad
  \mus:=\cos\ths,\qquad
  \mu:=\cos2\ths .
\end{equation}
In words, label signing folds the two classes onto one side of the sphere:
the positive generators lie within $\alpha$ of $\bu_+$, the negated negative
generators within $\alpha$ of $-\bu_-$, and these two axes are only
$\pi-\beta_0$ apart, a small angle when the cones are nearly antipodal. The
axis $\us$ is the direction halfway between $\bu_+$ and $-\bu_-$, the natural
common reference for the signed generators of both classes, and $\ths$ is how
far a signed generator can stray from it: half the gap between the two axes
plus the cone half-angle. The two cosines measure the resulting coherence,
$\mus$ between a signed generator and $\us$, and $\mu$ between two signed
generators, which can be up to $2\ths$ apart. A small $\ths$ thus means that,
once signed, all signal patches point roughly the same way, and this is what
the analysis exploits.

Figure~\ref{fig:model} shows these quantities in the signal plane; that
$\ths$ is indeed the largest angle between a signed generator and $\us$ is
Lemma~\ref{lem:axis} below.

\begin{assumption}[Noise--signal orthogonality]\label{asm:noise}
Every noise patch is orthogonal to the signal subspace:
$\inner{\bxi_i^{(p)}}{\bs_k}=0$ for all $i,k\in[n]$ and $2\le p\le P$.
\end{assumption}

This is the deterministic core of the noise model of
\citet{cao2022benign,kou2023benign}, where the noise is Gaussian in the
orthogonal complement of the signal. It makes the signed activation
field \(\xa(\bw)\;:=\;\sum_{(i,p):\,\inner{\bw}{\bx_i^{(p)}}>0} y_i\,\bx_i^{(p)}\) split exactly into a signal part and a noise part
(Lemma~\ref{lem:split}): the former is $\bz_{\Amc(\bw)}$ for the set
$\Amc(\bw):=\{i:\inner{\bw}{\bs_i}>0\}$ of activated signal patches, and the
latter is the \emph{noise field}
\begin{equation}\label{eq:gw}
  \bg(\bw):=\sum_{i=1}^n\sum_{p=2}^P\ind_{\inner{\bw}{\bxi_i^{(p)}}>0}\,y_i\,\bxi_i^{(p)}
  \;\in\;\Vsig^{\perp},
\end{equation}
and its size \(G:=\sup_{\bw\in\Sphere^{D-1}}\norm{\bg(\bw)} .\)
The noise thus contributes nothing along any signal direction, and enters the
analysis only through $G$, the largest signed sum of noise patches that a
single direction can activate.
\rev{Exact orthogonality is needed for part of our results only. The early-alignment statement extends to noise that is not orthogonal to $\Vsig$, provided the component in $\Vsig$ of the activated noise is at most half the residual threshold $\resid_1$ defined in \eqref{eq:t1} (see Proposition~\ref{prop:leak}, Appendix~\ref{app:leak}); the final-convergence statement uses exact orthogonality.}

\begin{assumption}[Initialization]\label{asm:init}
Every column of $W_0$ is nonzero, and there is $\zeta_0\in(0,1]$ such that
$\cossim{\bw_j(0)}{\us}\ge-1+\zeta_0$ for $j\in\Vp$ and
$\cossim{\bw_j(0)}{-\us}\ge-1+\zeta_0$ for $j\in\Vm$.
\end{assumption}

A filter in $\Vp$ pointing exactly along $-\us$ sits at a critical point of
the directional dynamics, so a quantitative alignment time needs a margin
$\zeta_0$ away from it; when $W_0$ has a density the assumption holds with
probability one. Fix a target cosine $c^*\in(\sin\ths,1)$ and set $\kappa:=\min\Big\{\frac{\zeta_0}{2},\;1-2\sin\ths,\;1-c^{*2}\Big\}$.

\begin{assumption}[Signal geometry]\label{asm:geometry}
\textup{(a)} \emph{(Two cones.)} Every signal patch lies within angle $\alpha$
of its class axis, and the class axes are nearly antipodal:
$\cossim{\bs_i}{\bu_+}\ge\cos\alpha$ for $i\in\Ip$,
$\cossim{\bs_i}{\bu_-}\ge\cos\alpha$ for $i\in\Imn$, and $\nu_0<-\sin2\alpha$.
\textup{(b)} \emph{(Cone width.)} $\tan\ths\le\kappa/4$.
\end{assumption}

Under (a), $\nu_0<0$, so $\bu_+\neq\bu_-$ and \eqref{eq:axis} is well defined,
and the two cones collapse to a single one once the patches are signed by
their labels:

\begin{restatable}[Common signal axis]{lemma}{lemaxis}\label{lem:axis}
Under Assumption~\ref{asm:geometry}(a), $\ths<\pi/4$, so that
$\mus>1/\sqrt2$ and $\mu>0$, and $\cossim{\bg_i}{\us}\ge\mus$ for all $i\in[n]$.
\end{restatable}

The proof is in Appendix~\ref{app:axis}. The lemma says that, after label
signing, all signal patches point roughly the same way: every $\bg_i$ lies
within $\ths<\pi/4$ of $\us$. Two things follow. Because any two signed
generators are less than $\pi/2$ apart, they are positively correlated
(Lemma~\ref{lem:cone}), so the pull of one activated signal patch also
increases the pre-activation of every other one. And because each $\bg_i$ is nearly parallel to
$\us$, the total signal pull on a filter is mostly along $\us$, with a
sideways component of at most $\tan\ths$ times the axial one;
Assumption~\ref{asm:geometry}(b) makes this ratio small enough that the
sideways pull never overturns the alignment toward $\us$.

\begin{assumption}[Signal-to-noise ratio]\label{asm:snr}
\rev{\textup{(a)}} $\ G\le\frac{\kappa}{8}\Rmin\mus\quad$
\rev{\textup{(b)}}$\ G\sin\ths\le\frac{\rmin}{48}.$
\end{assumption}

The two conditions compare the noise with the signal in two situations. A
filter that leans clearly toward $\pm\us$ sees the signal patches of a whole
class (Lemma~\ref{lem:pattern}), so the first condition asks the noise to be a
small fraction of a class mass. A filter nearly orthogonal to $\us$ may see a
single patch of mass $\rmin$, but there only a fraction $\sin\ths$ of the noise
can turn the filter toward or away from $\us$; the second condition keeps that
part below the pull of one patch, the price of assuming nothing about how the
patches are spread inside their cones.

Assumptions~\ref{asm:noise}--\ref{asm:snr} are conditions on the realized data,
and so is our main theorem. Distributional assumptions enter only as a sufficient condition to bound $G$ in
Lemma~\ref{lem:noise}: if the labels are independent
Rademacher variables independent of the noise, and the noise patches are
independent and $\sxi$-sub-Gaussian, then with probability at least $1-\delta$
\begin{equation}\label{eq:Gbound}
  G\le C\,\sxi\,(P-1)\sqrt{\,n\Big(D\log\tfrac{5enP}{D}+\log\tfrac2\delta\Big)}
\end{equation}
for an absolute constant $C$, provided $n(P-1)\ge D+\log(2/\delta)$. The bound
grows linearly in $P$ up to a logarithmic factor; the linear factor comes from
bounding the $P-1$ noise patches of one input, which share its label, by their
number, and we do not claim it is tight. The alignment result itself holds for any noise,
dependent or not, whenever the realized $G$ satisfies
Assumption~\ref{asm:snr}.

\paragraph{\rev{The validity of assumptions.}}
\rev{Assumption~\ref{asm:init} is mild: it holds with probability one for a random $W_0$. Assumption~\ref{asm:geometry}(a) is moderate and common: it makes all label-signed signal patches pairwise positively correlated, which gives the one-way switching of the signal activations. It is the analogue of the correlation assumption used for fully connected networks, imposed on the signal patches only. Assumption~\ref{asm:geometry}(b) is strong: it keeps the sideways pull of the signal patches small enough for the cosine with the common axis $u_\star$ to reach $c^*$. Much of this comes from measuring alignment with $u_\star$. Assumption~\ref{asm:snr}(a) relaxes as $n$ grows, since $\Rmin$ grows linearly in $n$ and the bound \eqref{eq:Gbound} like $\sqrt n$. Assumption~\ref{asm:snr}(b) is void for $\ths=0$ and otherwise tightens as $n$ grows, because it compares $G$ with a single patch: with \eqref{eq:Gbound} it confines $\sin\ths$ to the order of $\rmin/(\sxi P\sqrt{nD})$, up to logarithmic factors. Section~\ref{sec:exp} and Appendix~\ref{app:exp-oat} examine empirically which of these conditions the phenomenon needs.}

\section{Main Results}\label{sec:main}
\subsection{Early alignment and final convergence}\label{sec:theorem}
Under a small initialization, training from \eqref{eq:init} proceeds in two
phases \citep{maennel2018gradient,boursier2022gradient,min2024early}: during an
early phase every filter keeps a small norm while its direction changes
substantially, and only afterwards do some filters grow their norms to fit
the labels. During the early phase the outputs are small, the loss gradient
$-\nabla_{\hat y}\ell(y_i,\hat y_i)$ is close to $y_i$, and by balancedness the
direction of each filter obeys, up to a residual controlled by $\epsilon$
(Corollary~\ref{cor:approx}),
\begin{equation}\label{eq:approx}
  \frac{d}{dt}\frac{\bw_j}{\norm{\bw_j}}
  \;\simeq\;\sgn(v_j(0))\,\Pp_{\bw_j}\,\xa(\bw_j):
\end{equation}
a filter in $\Vp$ is attracted by the positive patches it activates and
repelled by the negative ones, and a filter in $\Vm$ the opposite. Our main
result describes the resulting two phases: an early phase during which every
filter that activates a signal patch of its own class aligns with the common
axis to a prescribed cosine, and a later phase during which the aligned filters fit the data and the
loss decays at rate $O(1/t)$. The alignment time and the admissible residual
in \eqref{eq:approx} are
\begin{equation}\label{eq:t1}
  t_1:=\frac{4}{\kappa\Rmin\mus}+\frac{6\sin\ths}{\rmin},
  \qquad
  \resid_1:=\min\Big\{\frac{\rmin}{48},\ \frac{\mu\rmin}{2},\ \frac{\kappa\Rmin\mus}{8}\Big\},
\end{equation}
and the length of the window on which \eqref{eq:approx} is valid is $\Tw:=\frac{1}{4nP\Xmax}\log\frac{1}{\sqrt h\,\epsilon}$.
For the second phase we also need the total patch norm of each input and the
cosine of each signed generator with the common axis,
\begin{equation}\label{eq:Gamma}
  d_i:=\sum_{p=1}^P\norm{\bx_i^{(p)}},\qquad
  \mu_i:=\cossim{\bg_i}{\us}\ \ (\ge\mus\text{ by Lemma~\ref{lem:axis}}),\qquad
  \Gamma:=\max_{i\in[n]}\frac{d_i}{\rho_i\mu_i}\ \ (\ge1).
\end{equation}

\begin{theorem}\label{thm:main}
Suppose Assumptions~\ref{asm:noise}--\ref{asm:snr} hold, and let
\begin{equation}\label{eq:eps0}
  \epsilon\;\le\;\min\Big\{\frac{1}{4\sqrt h\,P\Xmax\Wmax^2},\;
  \frac{\resid_1}{4\sqrt h\,nP^2\Xmax^2\Wmax^2},\;
  \frac{1}{\sqrt h}\exp\big(-4nP\Xmax\,t_1\big)\Big\}.
\end{equation}
Then every solution to the gradient flow \eqref{eq:gf} starting from the
initialization \eqref{eq:init} has the following properties.
\begin{enumerate}[label=\textup{\arabic*.},leftmargin=*,itemsep=4pt]
\item\label{it:early} \textup{(Early alignment.)} We have $\Tw\ge t_1$. Every neuron $j\in\Vp$ whose filter activates some positive
signal patch at initialization, $\max_{i\in\Ip}\inner{\bw_j(0)}{\bs_i}>0$,
satisfies
\[
  \cossim{\bw_j(t)}{\us}\ge c^*
  \qquad\text{for all }t\in[t_1,\Tw],
\]
and in particular $\bw_j(t)\in\Sp$ for all $t\in[t_1,\Tw]$. Symmetrically,
every $j\in\Vm$ with $\max_{i\in\Imn}\inner{\bw_j(0)}{\bs_i}>0$ satisfies
$\cossim{\bw_j(t)}{-\us}\ge c^*$ and $\bw_j(t)\in\Sm$ for all $t\in[t_1,\Tw]$.
\item\label{it:final} \textup{(Final convergence.)} Let
$\widetilde\Vp:=\{j\in\Vp:\max_{i\in\Ip}\inner{\bw_j(0)}{\bs_i}>0\}$ and
$\widetilde\Vm:=\{j\in\Vm:\max_{i\in\Imn}\inner{\bw_j(0)}{\bs_i}>0\}$, and
suppose both are nonempty. Then:
\begin{enumerate}[label=\textup{(\alph*)},itemsep=2pt,topsep=2pt]
\item for every $j\in\widetilde\Vp$, $\bw_j(t)\in\Sp$ for all $t\ge t_1$, and
$t\mapsto\inner{\us}{\bw_j(t)}$ is positive and nondecreasing on $[t_1,\infty)$;
symmetrically, for every $j\in\widetilde\Vm$, $\bw_j(t)\in\Sm$ for all
$t\ge t_1$ and $t\mapsto\inner{-\us}{\bw_j(t)}$ is positive and nondecreasing;
\item for every $b_0>0$ and $\epsilon\le1$ there is a time $t_2\ge t_1$,
bounded explicitly in \eqref{eq:t2bound}, such that
\[
  L(t)\;\le\;\frac{L(t_2)}{1+\alpha\,L(t_2)\,(t-t_2)}\qquad\text{for all }t\ge t_2,
  \qquad
  \alpha:=\tfrac12\,b_0\,(\mus\rmin\bar\chi)^2>0,
\]
with $\bar\chi=1$ for the exponential loss and $\bar\chi=\bar\chi(n)\in(0,1]$
given in Lemma~\ref{lem:chi} for the logistic loss. In particular,
$L(t)=O(1/t)$ and $L(t)\to0$.
\end{enumerate}
\end{enumerate}
\end{theorem}

The proof is given in Appendices~\ref{app:gf}--\ref{app:final} and sketched
in Section~\ref{sec:sketch}. Our main theorem results in the following inference.

\paragraph{Early alignment.}
Theorem~\ref{thm:main}, Part~\ref{it:early} describes the filters at the end of the alignment phase:
every filter in $\Vp$ with some activation on a positive signal patch at
initialization points, by time $t_1$, within angle $\arccos c^*$ of $\us$, and
therefore activates every positive signal patch and no negative one; filters in
$\Vm$ do the same with $-\us$. The target $c^*<1$ is arbitrary and enters only
through $\kappa$. The alignment is not a snapshot: $\{c_j\ge c^*\}$ is forward
invariant on the whole window, and afterwards the exact dynamics keep the
filter in $\Sp$ (Part~\ref{it:final}(a)). The hypothesis
$\max_{i\in\Ip}\inner{\bw_j(0)}{\bs_i}>0$ holds with probability at least $1/2$
for each filter in $\Vp$ under a symmetric random $W_0$, so with $m$ neurons in
$\Vp$ at least one aligns with probability at least $1-2^{-m}$; mild
overparametrization makes $\widetilde\Vp$ and $\widetilde\Vm$ nonempty, as
Part~\ref{it:final} requires. A filter that activates no positive signal
patch at initialization aligns within time $t_1$ after its first such
activation, and before that it can activate signal patches only during a
bounded total time (Proposition~\ref{prop:general}, Appendix~\ref{app:early-prop}).

\paragraph{The alignment time and the choice of $\epsilon$.}
The approximation \eqref{eq:approx} is valid only on the window $[0,\Tw]$, so alignment can be concluded
only if it is achieved before the window closes; the third condition in
\eqref{eq:eps0} is exactly $\Tw\ge t_1$, and without an explicit $t_1$ one would
not know how small $\epsilon$ must be. 
\rev{And the first two bounds in condition \eqref{eq:eps0} make the approximation (8) accurate to within $\varrho_1$ on a window $[0,T]$. All three are worst-case estimates.}
The two terms of $t_1$ scale
differently: the first is the time spent outside the band, where a whole class
pushes the filter, and it decreases with the class masses $R_\pm$; the second
is the time spent inside the band, where in the worst case a single patch of
mass $\rmin$ pushes, and it is proportional to the band width $\sin\ths$. When
the cones degenerate to a single direction, $\ths=0$, the band disappears and
$t_1=4/(\kappa\Rmin\mus)$. Since $\Rmin$ grows linearly with the class sizes,
the exponent $4nP\Xmax t_1$ in \eqref{eq:eps0} is $O(P\Xmax/\rmin)$ from the
first term and $O(nP\Xmax\sin\ths/\rmin)$ from the second.

\paragraph{Final convergence.}
Once a filter is in $\Sp$ it never leaves, and its component along the axis
can only grow (Lemma~\ref{lem:trap}); in particular the aligned filters cannot
be trapped at a spurious stationary point, a failure mode of early alignment
identified by \citet{boursier2025early}. \rev{Let $Q_+(t):=\sum_{j\in\widetilde\Vp}\inner{\us}{\bw_j(t)}^2$ and $Q_-(t):=\sum_{j\in\widetilde\Vm}\inner{-\us}{\bw_j(t)}^2$ denote the \emph{aligned masses}; the time $t_2$ is the first time by which both have reached $b_0$. From then on, the components of the velocity along $\pm\us$ alone give $\norm{\dot W}_F^2\ge\alpha L^2$, and the rate follows from $\dot L=-\norm{\dot W}_F^2-\norm{\dot\bv}^2$.} The bound
\eqref{eq:t2bound} on $t_2$ is of the form
$t_1+O\left(\frac{\log(1/\epsilon)}{\mus\Rmin}\right)\exp(C\epsilon^{-2(\Gamma-1)})$: it
compares the growth of the aligned mass with that of the total mass of $\Vp$,
and the exponent $\Gamma$ in \eqref{eq:Gamma} equals $1$ only in the noiseless
case with $\ths=0$. For $\Gamma=1$ the bound has the expected order $\frac1n\log\frac1\epsilon$; for $\Gamma>1$ it grows exponentially in $\epsilon^{-2(\Gamma-1)}$. The exponent comes from a crude bound on the total norm of the filters of a class, which is our only control on the network outputs before $t_2$, rather
than from a mechanism that slows the dynamics; we expect it can be removed with a noise bound that tolerates unequal contributions from different inputs.

\paragraph{Comparison to prior work.}
For fully connected networks on inputs with
$\min_{i,k}\cossim{y_i\bx_i}{y_k\bx_k}=\mu>0$, \citet{min2024early} obtain
alignment within $O(\log n/\sqrt\mu)$ by counting activation transitions:
each activation pattern is left within a time inversely proportional to the
number of active inputs, and the harmonic sum over at most $n$ transitions
produces the $\log n$. In the patch model a filter also activates noise
patches, which are orthogonal to every signal patch, so the transition
argument does not apply to the full activation pattern; we track the cosine
with the common axis instead and obtain $t_1$ from a potential function, at
the price of a geometric assumption on the signal and a separate control of
the noise through $G$. Their $t_2=\Theta(\frac1n\log\frac{1}{\sqrt h\epsilon})$
relies on each class being fitted by a linear subnetwork after alignment; here
the filters in $\Vm$ keep activating noise patches of positive inputs, which
breaks this decoupling and is the source of our weaker bound on $t_2$. The
network
\eqref{eq:network} and the data of Definition~\ref{def:model} are those of
\citet{cao2022benign,kou2023benign} up to a fixed second layer and the special
case $\alpha=0$, $\bu_-=-\bu_+$; those works track the coefficients
$\inner{\bw_j}{\bmu}$, $\inner{\bw_j}{\bxi_i^{(p)}}$ along the whole trajectory
to characterize benign overfitting, and say nothing about the direction of the
filters or the time at which a filter activates a whole class of signal
patches. Our result is complementary and does not address test error; with
\eqref{eq:Gbound}, the condition $G\le\kappa\Rmin\mus/8$ reads
$n\cdot\mathrm{SNR}^2\gtrsim P^2$ up to logarithms, with
$\mathrm{SNR}=\rmin/(\sxi\sqrt D)$, the same form as their benign regime.

\paragraph{\rev{Role of the convolutional structure.}}
\rev{The network \eqref{eq:network} differs from a fully connected network on the concatenated patches in two respects: the filter is shared across patch positions, and the activation is applied to each patch. In our data model the first is what helps: the signal patches drive a filter with the full class mass $R_\pm$ wherever they sit in the input, whereas a fully connected neuron holds one weight block per position, and each block is driven only by the inputs whose signal patch occupies that position. The second is what the analysis has to overcome: since each patch has its own gate, the noise patches switch on and off independently of the signal patch, which is why the noise is controlled uniformly over directions through $G$. Appendix~\ref{app:exp-arch} compares the four combinations numerically.}

\subsection{Proof sketch}\label{sec:sketch}
The proofs are given in Appendices~\ref{app:gf}--\ref{app:final}. For the
early phase, we first show that for $\epsilon$ small the network outputs stay
small on a window $[0,\Tw]$ with $\Tw$ of order $\frac{1}{nP}\log\frac1\epsilon$,
and that on this window the direction of every filter $\bw_j$ evolves, up to a
residual of size at most $\resid_1$, as if it were driven by its signed
activation field $\xa(\bw_j)$ (Appendix~\ref{app:gf}). By
Assumption~\ref{asm:noise}, $\xa(\bw_j)$ splits into the sum of the activated
signed generators, which lies in $\Vsig$, and the activated-noise sum, which
is orthogonal to $\Vsig$; the former pushes $\bw_j$ toward $\us$ with a
strength governed by Lemma~\ref{lem:axis}, and the latter enters only through
$G$ (Appendix~\ref{app:geometry}). We then track $c_j=\cossim{\bw_j}{\us}$
for a neuron $j\in\Vp$. Two facts drive the argument. First, the activation
pattern of the signal patches can only change in one direction: once
$\bw_j$ activates a positive signal patch it never deactivates it, and as long
as it activates some signal patch it never activates a negative one. Second,
$\dot c_j$ admits explicit lower bounds in each region of the sphere: of order
$\kappa\Rmin\mus$ when $\abs{c_j}>\sin\ths$, where a whole class is activated,
and of order $\rmin$ inside the band $\abs{c_j}\le\sin\ths$, where at least
one signal patch is activated. Integrating these bounds through a potential
function that rescales time by the available drift gives the alignment time
$t_1$ in \eqref{eq:t1}, and the last condition in \eqref{eq:eps0} ensures
$\Tw\ge t_1$ (Appendix~\ref{app:early}). 

For the later phase, the
small-initialization approximation is no longer available, and we use exact
identities instead: once $\bw_j\in\Sp$, the derivative of each
$\inner{\bw_j}{\bg_i}$ is a positive combination of the generators, so $\Sp$
is never left and $\inner{\us}{\bw_j}$ can only grow. The aligned mass
$\sum_{j\in\widetilde\Vp}\inner{\us}{\bw_j}^2$ grows
exponentially at a rate that stays bounded below as long as the network
outputs are small, and we keep the outputs small by bounding the total mass of $\Vp$; this yields the transition time $t_2$. After $t_2$, the components of
the \rev{velocity} along $\pm\us$ alone give \rev{$\norm{\dot W}_F^2\ge\alpha L^2$},
and integrating $\dot L\le-\alpha L^2$ gives the $O(1/t)$ rate
(Appendix~\ref{app:final}).

\section{Experiments}\label{sec:exp}
We first train on synthetic data drawn from our model: a base run that exhibits the two phases of
Theorem~\ref{thm:main}, followed by ablation studies over different parameters. We then check
whether similar pattern in our theorem appears on real data, in a binary classification task on two MNIST digits.

\begin{figure}[t]
\centering
\includegraphics[width=\linewidth]{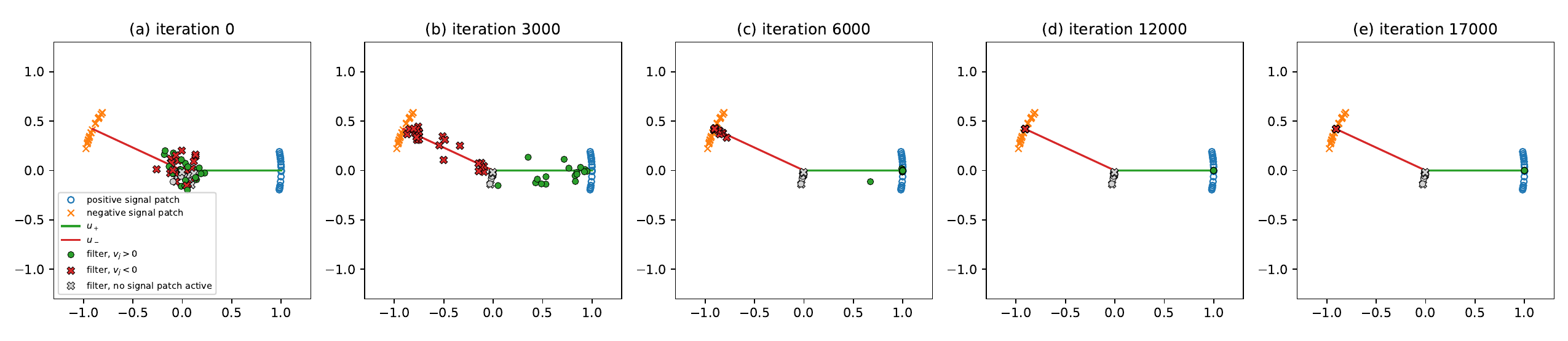}
\caption{Filters projected onto the signal plane and normalized to unit norm,
at five iterations of the base run ($\ths=24^\circ$, $n=40$, $P=5$, $D=100$,
$\mathrm{SNR}=10$, $\epsilon=10^{-6}$).}
\label{fig:base}
\vspace{4pt}
\includegraphics[width=\linewidth]{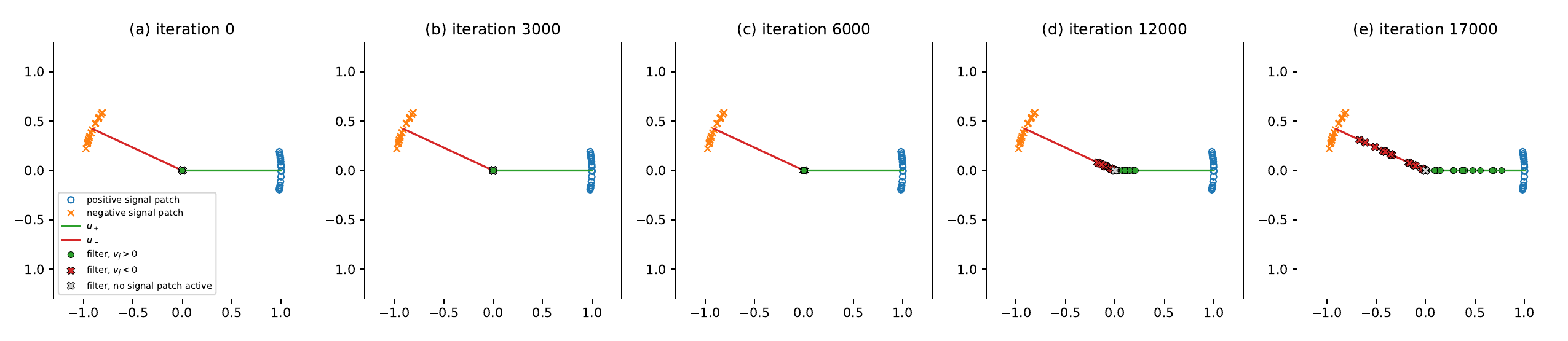}
\caption{Same run and iterations as Figure~\ref{fig:base} without
normalization: the projections $\Pp_{\Vsig}\bw_j$ show that the norms stay at
their initial scale until the directions have converged, and then grow along the class axes.}
\label{fig:base-raw}
\end{figure}

\paragraph{Base experiment.}
We train the network of Section~\ref{sec:setup} by full-batch gradient descent
on the mean exponential loss, from the unbalanced Gaussian initialization
$W_{ij},v_j\sim\mathcal N(0,\epsilon^2)$; the sign of $v_j$ splits the filters
into $\Vp$ and $\Vm$ as in Section~\ref{sec:setup}. Synthetic data follow
Definition~\ref{def:model} with $n=40$, $P=5$, $D=100$, $h=50$,
$\ths=24^\circ$ and Gaussian noise patches of norm about $0.1\rho$
($\mathrm{SNR}=10$); all settings and details are in Appendix~\ref{app:exp}.

\begin{figure}[t]
\centering
\begin{minipage}[t]{0.34\linewidth}
  \centering
  \includegraphics[width=\linewidth]{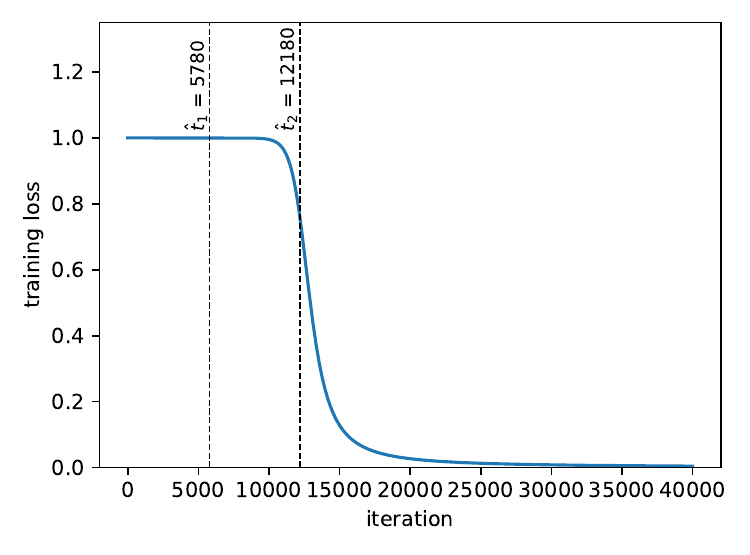}
  \caption{Training loss of the base experiment. The dashed lines mark the empirical value
  $\hat t_1=5780$ and $\hat t_2=12180$; the loss does not move during the
  alignment phase.}
  \label{fig:loss-base}
\end{minipage}\hfill
\begin{minipage}[t]{0.63\linewidth}
  \centering
  \includegraphics[width=\linewidth]{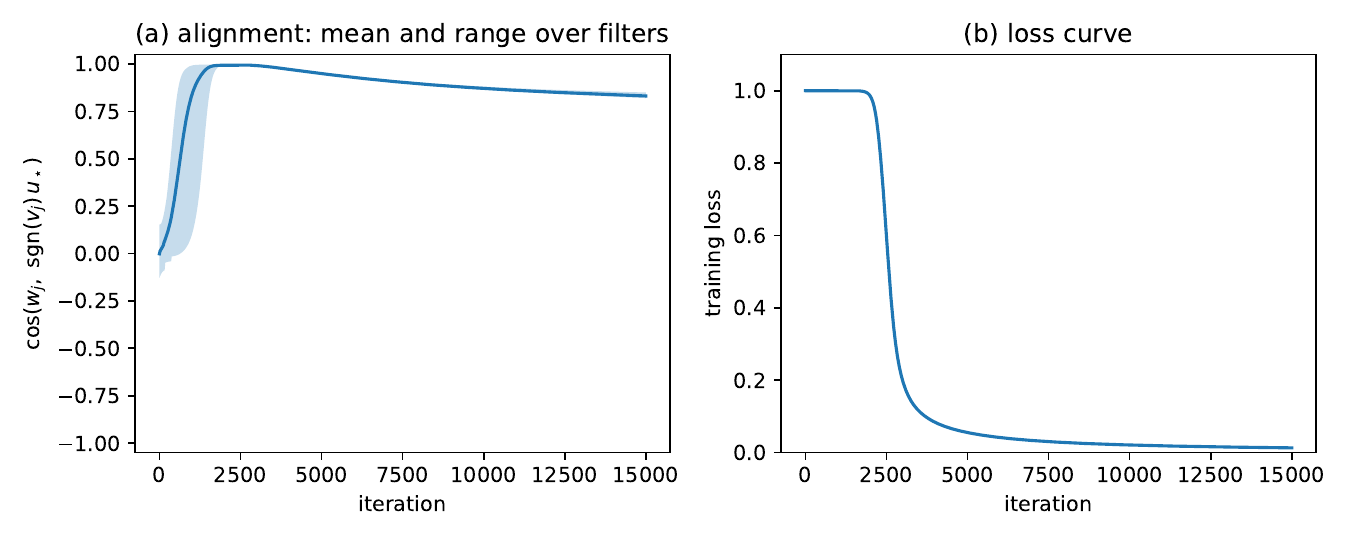}
  \caption{MNIST digits 1 vs 0, $14\times14$ patches ($P=4$, $D=196$,
  $n=2000$). (a) $\cossim{\bw_j}{\sgn(v_j)\us}$, mean (line) and range (band)
  over the $h=50$ filters; (b) training loss. Alignment completes before the
  loss decreases and recedes slowly during fitting.}
  \label{fig:mnist}
\end{minipage}
\end{figure}

Figures~\ref{fig:base} and~\ref{fig:base-raw} show the filters of the base
experiment projected onto the signal plane, normalized and unnormalized. Figure~\ref{fig:loss-base} gives a curve of the training loss for the base experiment.
\rev{We mark two iterations: $\hat t_1$, the first iteration at which every filter that activates a signal patch at the end of training lies, in the signal plane, within the cone half-angle $\alpha$ of the axis of its class; and $\hat t_2$, the first iteration at which both aligned masses $Q_\pm$ exceed $b_0=1/4$. They are landmarks of the two phases, not estimates of the bounds $t_1$ and $t_2$ (Appendix~\ref{app:exp-setup}).}
The two
phases of Theorem~\ref{thm:main} are visible directly: the filters first turn
toward the class axes at essentially constant norm of 0, and by
$\hat t_1=5780$ almost every filter that activates a signal patch lies
inside the cone of its class while the loss is still $1.0$; only afterwards
do the norms grow along the class axes, the aligned masses exceed \rev{$b_0$}
at $\hat t_2=12180$, and the loss decreases. 

\paragraph{Ablation studies.}
Additional ablation studies are provided in Appendix~\ref{app:exp-ablation} where we vary the initialization scale, the noise
level, the number of patches and the cone width (five seeds each), analyzing the
mean alignment of the filters that activate a signal patch at four different iterations of training.
\rev{Our experimental setup in Appendix~\ref{app:exp-ablation} shows neural alignment occurs even without satisfying all the theoretical assumptions. The base run and these ablations deliberately violate Assumption 3(b) and both conditions of Assumption 4, so that the geometry is visible. Appendix~\ref{app:exp-oat} reports a complementary experiment that starts from a configuration satisfying Assumptions~\ref{asm:noise}--\ref{asm:snr} and violates one condition at a time. There, the alignment reached when the loss starts to decrease is unaffected by isotropic noise, by cones ten times wider than Assumption~\ref{asm:geometry}(b) allows, by a violation of the second condition of Assumption~\ref{asm:snr} and by an unbalanced initialization; it is lost when the noise level approaches the class signal mass, which the first condition of Assumption~\ref{asm:snr} excludes, or when $\epsilon\ge10^{-2}$.}

\paragraph{Real data.}
We take $1000$ images each of the digits $1$ ($y=+1$) and $0$ ($y=-1$) from
the MNIST training set, scale the pixels to $[0,1]$, subtract the mean image,
which is the same as centring every patch position, and cut each image into
\rev{$4$} non-overlapping $14\times14$ patches, so that $P=4$ and $D=196$; no patch
is designated as signal or noise. 
We use the unbalanced Gaussian
initialization with $\epsilon=10^{-6}$, and step size $\eta=2\times10^{-3}$;
the network has $h=50$ filters and is trained for $15000$ iterations of
full-batch gradient descent. 
Since there is no notion of a signal patch in the real-data experiment, no
filter is excluded, and Figure~\ref{fig:mnist} reports the mean and the range
of $c_j$ over all $h=50$ filters. All filters align with $\pm\us$ within about
$2500$ iterations, while the loss is still $1.0$; the loss then decreases
rapidly, and during this fitting phase the alignment recedes slowly. This is
expected: once some inputs are fitted, the gradient is dominated by those that
are not, and the filters move away from the class axes to fit them. The early
phase, which is what Theorem~\ref{thm:main} describes, is unaffected. Here the
signed patches are spread over a wide range of angles rather than confined to
a narrow cone, and the early alignment nevertheless takes place.

\section{Conclusion}\label{sec:conclusion}
We analyzed the gradient flow of a two-layer ReLU convolutional network with
sum-pooling, trained for binary classification on patch data from a small
balanced initialization. When the signal patches of the two classes lie in
two narrow, nearly antipodal cones, the label-signed patches share a common
axis $\us$, and every filter that activates a signal patch of its own class
at initialization aligns with $\pm\us$ by an explicit time $t_1$ that
contains no logarithmic factor in $n$; the noise enters only through the
largest signed sum of noise patches that a single direction can activate.
After alignment the filters remain in their signal cones, and after a
transition time $t_2$ the loss decays at rate $O(1/t)$. Experiments confirm
this order of events and show that the quantitative conditions are
conservative. \rev{Several} limitations point to future work. For $\Gamma>1$ the
bound on $t_2$ is exponential in $\epsilon^{-2(\Gamma-1)}$; the exponent
comes from a crude control of the total mass of a class of filters, and
removing it requires a noise bound that holds under data-dependent loss
weights. \rev{The same lack of control is why the final-convergence statement uses exact noise--signal orthogonality: a noise component inside $\Vsig$ acts on an aligned filter with the loss weights of all inputs, the signal with those of one class, and after the early phase their ratio is difficult to control; the early-alignment statement does tolerate such a component (Proposition~\ref{prop:leak}). The cone-width condition and the second signal-to-noise condition are restrictive, the latter increasingly so as $n$ grows, since it compares the noise with a single patch. Our experiments indicate that neither is needed for the phenomenon; they are the cost of a worst-case, instantaneous bound on the drift, and whether an assumption on the spread of the patches inside their cones removes them is open.}
Finally, the one-way switching of the signal activation pattern relies on
sum-pooling; whether a comparable early phase exists under max-pooling, or
in deeper convolutional networks, remains open.
\rev{For deeper networks, the step that fails first is the balancedness: here the second layer contributes a single scalar per filter, of fixed sign and of magnitude $\norm{\bw_j}$, whereas with a further nonlinear layer the coefficient multiplying each patch depends on the input.}

\section*{Disclosure of AI Use}

We used generative AI tools to assist with writing and editing experimental code, checking mathematical proofs developed by the authors, and polishing the manuscript for clarity and readability.
The research ideas and original mathematical proofs were developed by the authors without generative AI assistance.
The authors reviewed the AI-assisted writing, checked the experimental code, and independently verified the final mathematical proofs.
We take full responsibility for the final content of this paper, including its text, mathematical claims and proofs, experimental results, and accompanying code. 

\subsection*{Reproducibility statement}
All assumptions are stated in Section~\ref{sec:setup}, and complete proofs of all results are given in Appendices~\ref{app:gf}--\ref{app:final} \rev{and~\ref{app:leak}--\ref{app:solutions}}.

\bibliographystyle{plainnat}
%\bibliography{references}

\clearpage
\appendix
\section*{Appendices}
\startcontents[sections]
\printcontents[sections]{l}{1}{\setcounter{tocdepth}{2}}

\section{Experimental Details and Ablation Studies}\label{app:exp}
This appendix gives the full setting of the experiments of
Section~\ref{sec:exp} (Appendix~\ref{app:exp-setup}) and the four ablations
(Appendix~\ref{app:exp-ablation})\rev{, a test of the assumptions in which one condition is violated at a time (Appendix~\ref{app:exp-oat}), and a comparison of architectures (Appendix~\ref{app:exp-arch})}.
All experiments are implemented in NumPy.

\subsection{Setup}\label{app:exp-setup}
\paragraph{Data generation.}
The signal subspace is $\Vsig=\operatorname{span}\{\be_1,\be_2\}$. The class
axes are $\bu_+=\be_1$ and $\bu_-=(\cos\beta_0,\sin\beta_0,0,\dots,0)$, and the
signal patch of input $i$ is $\bs_i=\rho(\cos\vartheta_i,\sin\vartheta_i,0,\dots,0)$,
where $\vartheta_i$ is the angle of the class axis of $i$ plus $\pm\phi_i$
with $\phi_i\sim\mathrm{U}[0,\alpha]$ and either sign with probability $1/2$.
The noise patches are $\bxi_i^{(p)}\sim\mathcal N(0,\sxi^2I)$ on the
coordinates $3,\dots,D$, so that Assumption~\ref{asm:noise} holds by
construction. The classes are balanced, $n_+=n_-$, all signal norms are
$\rho=1$, and the signal patch is placed at position $p=1$, which is
immaterial under sum-pooling. We parametrize the geometry by $\ths$ through
$\alpha=\ths/2$ and $\beta_0=\pi-\ths$, so that $\ths=(\pi-\beta_0)/2+\alpha$
as in \eqref{eq:axis} and the class axes make an angle $\ths/2$ with $\pm\us$.
The noise level is parametrized by $\mathrm{SNR}:=\rho/(\sxi\sqrt D)$, so that
a noise patch has norm about $\rho/\mathrm{SNR}$.

\paragraph{Base configuration.}
\begin{center}
\begin{tabular}{ccccccccc}
$D$ & $P$ & $n$ & $h$ & $\ths$ ($\alpha$, $\beta_0$) & SNR & $\epsilon$ & $\eta$ & iterations\\
\hline
$100$ & $5$ & $40$ & $50$ & $24^\circ$ ($12^\circ$, $156^\circ$) & $10$ & $10^{-6}$ & $2\times10^{-3}$ & $4\times10^4$
\end{tabular}
\end{center}

\begin{sloppypar}
\paragraph{Training.}
Full-batch gradient descent with step size $\eta$ on the mean exponential loss
$\frac1n\sum_{i=1}^ne^{-y_if(\bX_i;W,\bv)}$, updating both layers, from
$W_{ij},v_j\sim\mathcal N(0,\epsilon^2)$ independently. The initialization is
not balanced, so $\sgn v_j$ may in principle change; the sets $\Vp(k)$ and
$\Vm(k)$ at iteration $k$ are defined by the current sign of $v_j(k)$.
\rev{Since the theory uses the sum $L$ of the losses and the experiments their mean, iteration $k$ of gradient descent corresponds to time $t=k\eta/n$ of the gradient flow \eqref{eq:gf}.}
\end{sloppypar}

\paragraph{Reported quantities.}
For filter $j$ at iteration $k$ we record
$c_j(k):=\cossim{\bw_j(k)}{\sgn(v_j(k))\,\us}$, and $\bar c(k)$ denotes the
average of $c_j(k)$ over the \emph{live} filters, those that activate at least
one signal patch at the end of training. Whether a filter is live can be read
off at the end of training: the gradient from the noise patches lies in
$\Vsig^\perp$, so once $\Amc(\bw_j)=\emptyset$ the projection of $\bw_j$ onto
the signal plane no longer changes. The alignment time
$\hat t_1$ is the first iteration at which the signal-plane
projection of every live filter makes an angle at most $\alpha$ with the axis
of its class; this is stricter than entering $\Sp$ or $\Sm$, which in the base
geometry are wedges of opening angle $132^\circ$ and which every live filter
has entered by iteration $2400$. \rev{A filter whose projection is within $\alpha$ of its class axis is within $\ths$ of $\pm\us$ in the signal plane, so from $\hat t_1$ on the live filters are aligned with the common axis at least as well as the signed signal patches themselves. The times $\hat t_1$ and $\hat t_2$ are landmarks of the two phases and not estimates of the bounds: $t_1$ in \eqref{eq:t1} is an upper bound on the time at which the filters of $\widetilde\Vp\cup\widetilde\Vm$ reach the cosine $c^*$ with $\pm\us$, and $t_2$ in Theorem~\ref{thm:main} is the first time by which both aligned masses have reached $b_0$.} The transition time $\hat t_2$ is the first
iteration at which both aligned masses $Q_\pm$ \rev{of \eqref{eq:LambdaQ}}
exceed $b_0=1/(4\rho)$\rev{; since $\widetilde{\mathcal V}_\pm$ is not defined under the unbalanced initialization, where the sign of $v_j$ may change, the sums in $Q_\pm$ are taken over the filters with the current sign of $v_j$}. The empirical noise level $\widehat G$ is a lower
estimate of $G=\sup_{\bw}\norm{\bg(\bw)}$, obtained by iterating
$\bw\leftarrow\bg(\bw)/\norm{\bg(\bw)}$ from random directions and from
$\pm\sum_{i,p}y_i\bxi_i^{(p)}$ and taking the largest norm encountered\rev{. This procedure can underestimate $G$. A rigorous upper bound is $G\le\sqrt{N'\lambda_{\max}}$, with $N'=n(P-1)$ and $\lambda_{\max}$ the spectral norm of the second-moment matrix of the noise patches as in Lemma~\ref{lem:noise}, which follows from the Cauchy--Schwarz inequality; whenever we check Assumption~\ref{asm:snr} on realized data we use this upper bound}. Snapshot iterations in the
figures are rounded to the nearest $1000$.

\subsection{Ablation Studies}\label{app:exp-ablation}
Each ablation varies one parameter and keeps the others at the base
configuration. \rev{The sweeps over $\epsilon$, the noise level and $\ths$ are paired: for a given seed, all values of the parameter share the same initialization direction and the same noise up to scaling, and the base run is one point of the sweep. The sweep over $P$ is not paired, because the number of noise patches changes the random draws, and it is run at $\mathrm{SNR}=1$, so the base run is not one of its points. Since the alignment is read at fixed iterations, a lower $\bar c$ at an early iteration can reflect a slower alignment as well as a worse one; the last column with a large enough iteration separates the two.} We run five seeds and report the median of $\bar c$ with the
range over seeds as a band, read at the four landmark iterations of the base
run, $\hat t_1/2$, $\hat t_1$, $\hat t_2$ and the
end of training, rounded to $3000$, $6000$, $12000$ and $40000$. The fraction
of filters that activate no signal patch is between $14\%$ and $20\%$ in all
configurations and does not depend on the parameter varied. 

\begin{figure}[t]
\centering
\includegraphics[width=\linewidth]{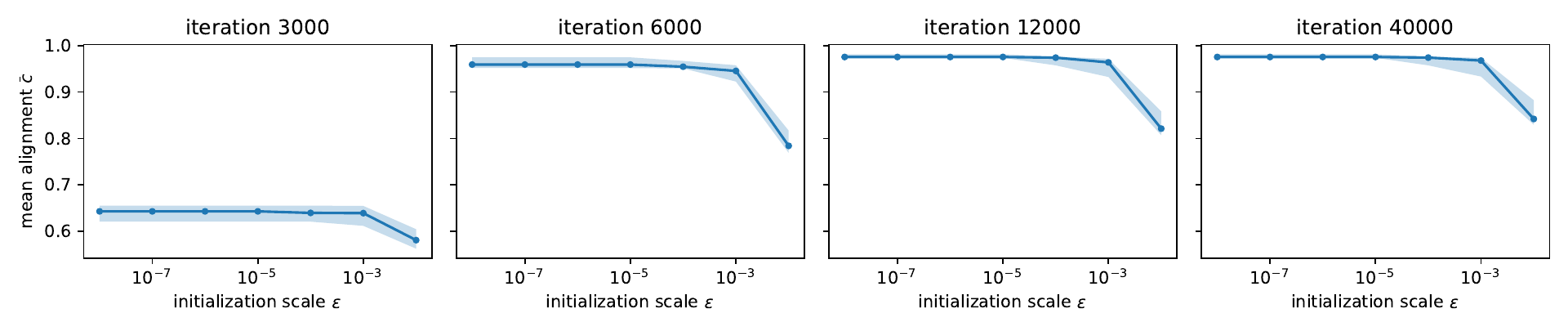}
\caption{Mean alignment $\bar c$ of the live filters against the
initialization scale $\epsilon$ at four iterations of training (median and
range over five seeds; other parameters as in the base run).}
\label{fig:abl-eps}
\end{figure}

\paragraph{Initialization scale (Figure~\ref{fig:abl-eps}).}
For $\epsilon\in\{10^{-2},\dots,10^{-8}\}$, the four columns are flat for
$\epsilon\le10^{-4}$, with final $\bar c=0.976$, and alignment degrades from
$\epsilon=10^{-3}$ on, reaching a final $\bar c=0.84$ at $\epsilon=10^{-2}$.
The onset of fitting moves later by $2320$ iterations for every factor of
$10$ by which $\epsilon$ decreases, that is, linearly in $\log(1/\epsilon)$,
which is the scaling of the window $\Tw:=\frac{1}{4nP\Xmax}\log\frac{1}{\sqrt h\,\epsilon}$. For large
$\epsilon$ the two phases overlap, and fitting begins before the directions
have converged; this is the cause of the degradation.

\begin{figure}[t]
\centering
\includegraphics[width=\linewidth]{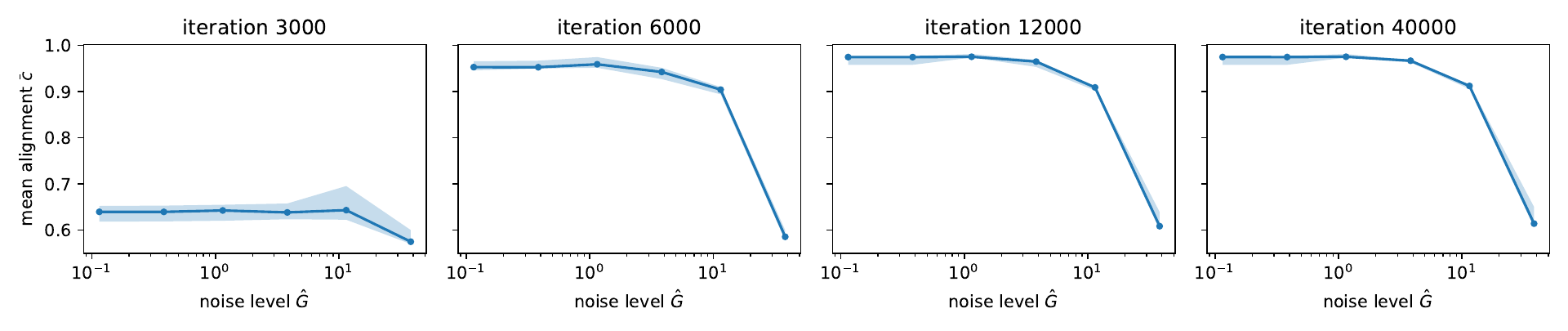}
\caption{Mean alignment $\bar c$ of the live filters against the empirical
noise level $\widehat G$ of Appendix~\ref{app:exp-setup}, at four iterations
of training (median and range over five seeds; other parameters as in the
base run).}
\label{fig:abl-G}
\end{figure}

\begin{sloppypar}
\paragraph{Noise level (Figure~\ref{fig:abl-G}).}
Varying $\mathrm{SNR}\in\{100,30,10,3,1,0.3\}$ gives
$\widehat G\approx0.11,0.38,1.15,3.8,11.5,38$ \rev{(lower estimates of $G$)}, against class masses
$R_\pm=20$. Alignment is unchanged up to $\widehat G\approx3.8$, about a fifth
of $R_\pm$, with final $\bar c\in\{0.975,0.975,0.976,0.967\}$; it drops to
$0.912$ at $\widehat G\approx11.5$ and to $0.614$ at $\widehat G\approx38$,
where the noise exceeds the class mass. At these noise levels the loss
decreases earlier and further than in the base run: the network fits the
noise patches, whose norms now exceed those of the signal patches, and the
training loss does not distinguish the two. This is why alignment, not loss,
is the quantity we track, and it is the regime excluded by the first
condition of Assumption~\ref{asm:snr}.
\end{sloppypar}

\begin{figure}[t]
\centering
\includegraphics[width=\linewidth]{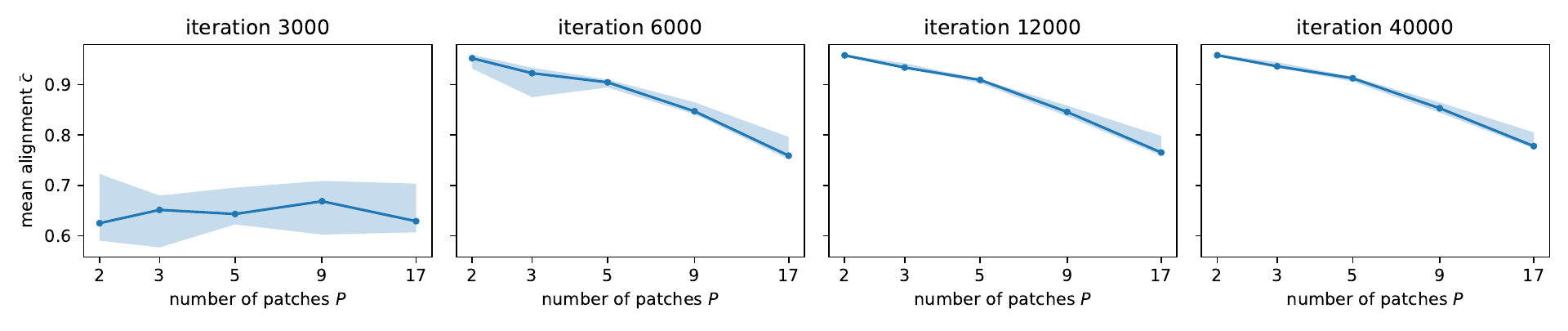}
\caption{Mean alignment $\bar c$ of the live filters against the number of
patches $P$ at $\mathrm{SNR}=1$, at four iterations of training (median and
range over five seeds; other parameters as in the base run).}
\label{fig:abl-P}
\end{figure}

\paragraph{Number of patches (Figure~\ref{fig:abl-P}).}
For $P\in\{2,3,5,9,17\}$ at $\mathrm{SNR}=10$ the noise level stays small
($\widehat G\approx2.3$ even at $P=17$) and it is hard to observe the trend of mean alignment, so we
sweep $P$ at $\mathrm{SNR}=1$, where $\widehat G\approx6,9,13,18,25$ grows
like $\sqrt{P-1}$ and the final $\bar c$ decreases monotonically from $0.96$
to $0.77$. The number of patches acts on alignment only through the noise
level, as in the analysis, where $P$ enters the alignment phase only through
$G$ and through the length of the window $\Tw$.

\begin{figure}[t]
\centering
\includegraphics[width=\linewidth]{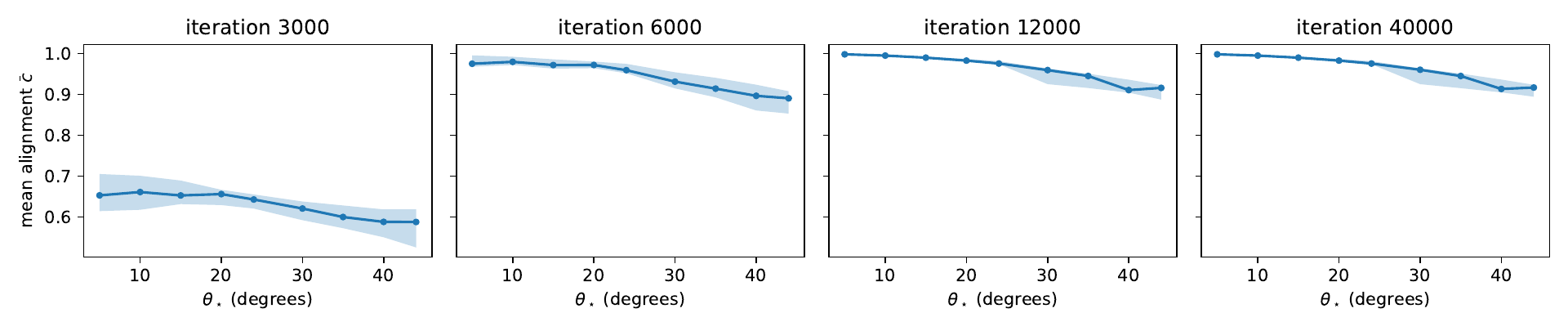}
\caption{Mean alignment $\bar c$ of the live filters against the cone width
$\ths$ at four iterations of training (median and range over five seeds;
other parameters as in the base run).}
\label{fig:abl-theta}
\end{figure}

\paragraph{Cone width (Figure~\ref{fig:abl-theta}).}
For $\ths\in\{5,10,15,20,24,30,35,40,44\}$ degrees the final $\bar c$
decreases from $0.998$ to $0.917$. The different columns show that wider cones align more slowly and finally achieve a worse alignment, indicating a lower $c^*$.

\begingroup
\subsection{Which Conditions Matter: One-at-a-Time Violations}\label{app:exp-oat}
The base run in ablation studies violates several assumptions of Theorem~\ref{thm:main} at once,
so the experiments in Appendix~\ref{app:exp-ablation} cannot attribute an effect
to a single assumption. Here we start from a reference configuration in
which Assumptions~\ref{asm:noise}--\ref{asm:snr} hold for the realized data,
and violate one assumption at a time, except for Assumption~\ref{asm:geometry}(a) since it cannot be violated alone.

\paragraph{Reference configuration.}
$\ths=4^\circ$, $\mathrm{SNR}=150$, $n=40$, $P=5$, $D=100$, $h=50$,
$\epsilon=10^{-6}$, $\eta=2\times10^{-3}$, and the balanced initialization
\eqref{eq:init} with Gaussian $W_0$ and independent random signs for $v_j(0)$;
data generation and training are otherwise as in
Appendix~\ref{app:exp-setup}. With $c^*=0.8$, the realized data give
$\zeta_0\approx0.74$ and $\kappa=0.36$; $\tan\ths=0.070$ is $0.78$ times the
threshold $\kappa/4$ of Assumption~\ref{asm:geometry}(b); and
$G\in[0.097,0.184]$, where the upper bound is $0.21$ times the threshold of
Assumption~\ref{asm:snr}(a) and $0.62$ times that of Assumption~\ref{asm:snr}(b). 
Condition \eqref{eq:eps0} on $\epsilon$ is not satisfied: its first
bound holds, but $\epsilon$
exceeds the second bound, $5.9\times10^{-9}$, by a factor of about $170$, and
the third bound is of order $e^{-780}$, which cannot be realized in
floating-point arithmetic. 
The bound $t_1=0.975$
corresponds to about $1.95\times10^4$ iterations. In the reference run
with the first seed, the $21$ filters of $\widetilde\Vp\cup\widetilde\Vm$
satisfy $c_j\ge c^*$ from iteration $1120$ on, while the loss is still equal
to its initial value to four digits; the loss starts to decrease around
iteration $9700$. The alignment asserted by Theorem~\ref{thm:main},
Part~1, is thus observed in this run, about $17$ times earlier than
the bound $t_1$.

\paragraph{Experimental protocol.}
Except for Assumption~\ref{asm:geometry}(a), each row is meant to violate one assumption, which sometimes requires changing two settings upon the reference configuration. We run five
seeds and report the median over seeds of the mean
alignment $\bar c$ of the live filters at the onset of fitting, the
first recorded iteration at which the loss is below $0.9$ times its initial
value. Reading the alignment at this moment, rather than at a fixed
iteration, asks the question that the theory addresses: whether the
directions have converged before the norms grow.

\begin{table}[t]
\centering
\caption{One-at-a-time violations of the conditions of
Theorem~\ref{thm:main}, starting from a reference configuration in which
Assumptions~\ref{asm:noise}--\ref{asm:snr} hold. Each row violates one assumption only, except the last two rows, where three conditions necessarily fail together. The factor is the ratio of
the constrained quantity to its threshold on the realized data (a value above
one means that the condition is violated); an interval corresponds to the
lower estimate and the upper bound of $G$. The last column is the mean
alignment $\bar c$ of the live filters at the onset of fitting (median over 5 
seeds).}
\label{tab:oat}
\small
\begin{tabular}{@{}llll@{}}
\hline
Condition changed & Setting & Factor & $\bar c$\\
\hline
None (reference) & --- & --- & $0.999$\\
Assumption~\ref{asm:noise} & isotropic noise $\mathcal N(0,\sxi^2I_D)$ & $\ge4$ (for $\Gpar\le\resid_1/2$) & $0.997$\\
Assumption~\ref{asm:geometry}(b) & $\ths=24^\circ$ & $9.5$ & $0.976$\\
Assumption~\ref{asm:snr}(a) & $\ths=0$, $\mathrm{SNR}=10$ & $1.6$--$3.1$ & $0.999$\\
 & $\ths=0$, $\mathrm{SNR}=3$ & $5.4$--$10.2$ & $0.991$\\
 & $\ths=0$, $\mathrm{SNR}=1$ & $16$--$31$ & $0.929$\\
 & $\ths=0$, $\mathrm{SNR}=0.3$ & $54$--$102$ & $0.602$\\
Assumption~\ref{asm:snr}(b) & $n=400$, $\mathrm{SNR}=25$ & $5.9$--$26.6$ & $0.999$\\
Balanced initialization & $W_{ij},v_j\sim\mathcal N(0,\epsilon^2)$ & --- & $0.999$\\
Initialization scale & $\epsilon=10^{-3}$ & --- & $0.990$\\
 & $\epsilon=10^{-2}$ & --- & $0.459$\\
 & $\epsilon=10^{-1}$ & --- & $0.048$\\
\hline
\multicolumn{4}{@{}l}{\emph{Three conditions fail together}}\\
Assumptions~\ref{asm:geometry}(a), \ref{asm:geometry}(b), \ref{asm:snr} (a) & $\ths=50^\circ$, $\mathrm{SNR}=600$ & --- & $0.898$\\
 & $\ths=60^\circ$, $\mathrm{SNR}=600$ & --- & $0.860$\\
\hline
\end{tabular}
\end{table}

\paragraph{Results (Table~\ref{tab:oat}).}
Four violations leave the two phases unchanged. With isotropic noise, each
noise patch is drawn from $\mathcal N(0,\sxi^2I_D)$ on the whole space instead
of on the orthogonal complement of the signal plane; its component in the
signal plane then has about $12\%$ of the norm of the patch. With
$\ths=24^\circ$, Assumption~\ref{asm:geometry}(b) is exceeded almost tenfold.
With $n=400$ and $\mathrm{SNR}=25$, only Assumption~\ref{asm:snr}(b) fails, by a factor between $6$ and $27$. With the
unbalanced Gaussian initialization the directions converge more slowly
($\bar c\ge0.9$ from iteration $4480$ instead of $1460$) but still well before
the onset of fitting. Beyond Assumption~\ref{asm:geometry}(a), at
$\ths=50^\circ$ and $60^\circ$, the two phases persist and the alignment with
$\pm\us$ follows $\cos(\ths/2)=0.906$ and $0.866$: each filter aligns with the
signal patches of its own class, whose axis is $\ths/2$ away from $\pm\us$ in
this geometry.

Two violations destroy the phenomenon. When Assumption~\ref{asm:snr}(a) is exceeded by factors of about $2$, $7$, $20$ and
$70$, the alignment at the onset of fitting is $0.999$, $0.991$, $0.929$ and
$0.602$: it is lost when the noise level becomes comparable to the class
signal mass, which is what this condition excludes up to its constant. When
$\epsilon$ is $10^{-2}$ or larger, fitting begins before the directions have
converged. 

In this experiment, therefore, the conditions that the phenomenon needs are a
small initialization and a noise level below the class signal mass.
Assumption~\ref{asm:noise}, Assumption~\ref{asm:geometry}(b), Assumption~\ref{asm:snr}(b) and balancedness can be violated by
large factors without visible effect; we regard them as requirements of the
proof rather than of the dynamics.

\subsection{Weight Sharing and Patchwise Activation}\label{app:exp-arch}
The network \eqref{eq:network} differs from a fully connected network on the
concatenated patches in two respects: the filter is shared across patch
positions, and the activation is applied to each patch. To separate the two,
we train four two-layer networks with $h$ hidden units on the same data:
(i) the network \eqref{eq:network}; (ii) a shared filter with the activation
applied after pooling, $\sum_jv_j\,\sigma(\inner{\bw_j}{\sum_p\bx^{(p)}})$;
(iii) one filter per position with the activation applied to each patch,
$\sum_jv_j\sum_p\sigma(\inner{\bw_j^{(p)}}{\bx^{(p)}})$, a locally connected
network; and (iv) one filter per position with the activation applied after
the sum, $\sum_jv_j\,\sigma(\sum_p\inner{\bw_j^{(p)}}{\bx^{(p)}})$, which is a
fully connected network on the concatenated patches. The data are those of
the reference configuration of Appendix~\ref{app:exp-oat}, except that the
signal patch is placed at a uniformly random position in each input and
$\mathrm{SNR}\in\{10,1\}$; the initialization is balanced, and we run three
seeds. Alignment is the cosine of a hidden unit with $\pm\us$ for (i) and
(ii), and with $\pm(\us,\dots,\us)/\sqrt P$ for (iii) and (iv).

\begin{table}[t]
\centering
\caption{Four two-layer architectures on the patch model with the signal
patch at a random position (medians over three seeds). The last two columns
are for $\mathrm{SNR}=10$; a dash means that $\bar c$ never reaches $0.9$.}
\label{tab:arch}
\small
\begin{tabular}{@{}lcccc@{}}
\hline
 & \multicolumn{2}{c}{$\bar c$ at onset of fitting} & first iteration & onset of\\
Architecture & $\mathrm{SNR}=10$ & $\mathrm{SNR}=1$ & with $\bar c\ge0.9$ & fitting\\
\hline
(i) shared filter, activation per patch & $0.999$ & $0.93$ & $1480$ & $9620$\\
(ii) shared filter, activation after pooling & $0.998$ & $0.92$ & $1480$ & $9540$\\
(iii) filter per position, activation per patch & $0.83$ & $0.60$ & --- & $20280$\\
(iv) filter per position, activation after the sum & $0.946$ & $0.69$ & $4280$ & $19260$\\
\hline
\end{tabular}
\end{table}

Table~\ref{tab:arch} shows that weight sharing is what matters in this data
model. The two networks with a shared filter are indistinguishable, and the
two networks without it align more slowly, begin to fit about twice as late,
and are less aligned when fitting begins. With a shared filter, the signal
patches drive a filter with the full class mass wherever they sit in the
input; a position-specific weight block is driven only by the inputs whose
signal patch occupies that position. Consistently, when the signal patch is
kept at a fixed position, network (iv) begins to fit as early as network (i). The
patchwise activation brings no benefit here. For the analysis it is the main
difficulty, since each noise patch is gated independently of the signal patch
of its input; this is what the uniform control of the noise field through $G$
addresses.
\endgroup

\section{Gradient Flow under Balanced Small Initialization}\label{app:gf}

This appendix collects the properties of the gradient flow \eqref{eq:gf} that
are used throughout the proofs. None of them depends on the data model beyond
the bound $\norm{\bx_i^{(p)}}\le\Xmax$; in particular, they hold for arbitrary
patches and labels. We first record a property of the loss
(Lemma~\ref{lem:envelope}) and the conservation law behind the balanced
initialization (Lemma~\ref{lem:balance}), then bound the filter norms and the
network outputs on an initial time window (Lemma~\ref{lem:norm}), and finally
show that on this window the direction of every filter evolves, up to a small
residual, according to its signed activation field which is defined as, 
\begin{equation}\label{eq:xa}
    \xa(\bw)\;:=\;\sum_{(i,p):\,\inner{\bw}{\bx_i^{(p)}}>0} y_i\,\bx_i^{(p)},
\end{equation}
following Lemma~\ref{lem:dir} and Corollary~\ref{cor:approx}).

\paragraph{Solutions.}
\rev{Throughout the appendices, a solution of \eqref{eq:gf} is a solution in the sense of
Definition~\ref{def:solution} (Appendix~\ref{app:solutions}): an absolutely continuous trajectory
$\{W(t),\bv(t)\}_{t\ge0}$ together with, for almost every $t$, gates $\gamma_{jip}(t)\in[0,1]$,
equal to $1$ where $\inner{\bw_j(t)}{\bx_i^{(p)}}>0$ and to $0$ where
$\inner{\bw_j(t)}{\bx_i^{(p)}}<0$, such that \eqref{eq:gf-blocks} below holds. We use two facts
proved in Appendix~\ref{app:solutions}: solutions exist for all $t\ge0$, and along every solution
the loss is absolutely continuous with $\frac{d}{dt}L=-\norm{\dot W}_F^2-\norm{\dot\bv}^2$, hence
nonincreasing (Proposition~\ref{prop:existence}). A gate differs from the indicator
$\ind_{\inner{\bw_j}{\bx_i^{(p)}}>0}$ only for a patch on the boundary
$\inner{\bw_j}{\bx_i^{(p)}}=0$, so that
\[
  \gamma_{jip}\,\inner{\bw_j}{\bx_i^{(p)}}=\sigma\big(\inner{\bw_j}{\bx_i^{(p)}}\big)
  \qquad\text{for all }j,i,p .
\]
The \emph{gated activation field} of filter $j$ at time $t$ is
\[
  \xg{j}(t):=\sum_{i=1}^n\sum_{p=1}^P\gamma_{jip}(t)\,y_i\,\bx_i^{(p)} .
\]
It equals the signed activation field $\xa(\bw_j(t))$ when no patch lies on the boundary, and in
general it differs from it by a combination, with coefficients in $[-1,1]$, of patches orthogonal
to $\bw_j(t)$; the approximation \eqref{eq:approx} is to be read with $\xg{j}$ in place of
$\xa(\bw_j)$.} All differential relations below hold for almost
every $t$, and we omit this qualifier. All our statements concern an arbitrary
solution.

\begin{lemma}[Loss-gradient envelope]\label{lem:envelope}
For both the exponential loss $\ell(y,\hat y)=\exp(-y\hat y)$ and the logistic
loss $\ell(y,\hat y)=2\log(1+\exp(-y\hat y))$,
\[
  \abs{-\nabla_{\hat y}\ell(y,\hat y)-y}\;\le\;2\abs{\hat y},
  \qquad \forall y\in\{+1,-1\},\ \ \forall\abs{\hat y}\le1 .
\]
\end{lemma}
\begin{proof}
For the exponential loss, $-\nabla_{\hat y}\ell(y,\hat y)=y\exp(-y\hat y)$, so
\begin{align*}
  \abs{-\nabla_{\hat y}\ell(y,\hat y)-y}
  &=\abs{y\exp(-y\hat y)-y}
   \le\abs{y}\abs{\exp(-y\hat y)-1}
   \le\abs{\exp(-y\hat y)-1}
   \le 2\abs{\hat y},
\end{align*}
where the last inequality is due to the fact that
$2x\ge\max\{1-\exp(-x),\exp(x)-1\}$ for all $x\in[0,1]$.

For the logistic loss,
$-\nabla_{\hat y}\ell(y,\hat y)=2y\exp(-y\hat y)/(1+\exp(-y\hat y))$, so
\begin{align*}
  \abs{-\nabla_{\hat y}\ell(y,\hat y)-y}
  &=\abs{\frac{2y\exp(-y\hat y)}{1+\exp(-y\hat y)}-y}
   =\abs{\frac{y\big(\exp(-y\hat y)-1\big)}{1+\exp(-y\hat y)}}
   \le\abs{\exp(-y\hat y)-1}
   \le 2\abs{\hat y}. \qedhere
\end{align*}
\end{proof}

\rev{The next lemma combines the conservation law of homogeneous networks
\citep{du2018algorithmic} with a Gr\"onwall argument which excludes that $v_j$ reaches zero in
finite time; for fully connected two-layer ReLU networks, the corresponding statement is due to
\citet{boursier2022gradient}.}

\begin{lemma}[Balancedness and sign preservation]\label{lem:balance}
Consider any solution to the gradient flow \eqref{eq:gf} starting from the
initialization \eqref{eq:init}. Then for every $j\in[h]$ and every $t\ge0$,
\[
  \abs{v_j(t)}=\norm{\bw_j(t)}>0
  \qquad\text{and}\qquad
  \sgn(v_j(t))=\sgn(v_j(0)),
\]
so that $v_j(t)=\sgn(v_j(0))\norm{\bw_j(t)}$. Consequently, the filters evolve
according to
\begin{equation}\label{eq:wdot}
  \dot\bw_j
  \;=\;-\sgn(v_j(0))\,\norm{\bw_j}
  \sum_{i=1}^n\sum_{p=1}^P\rev{\gamma_{jip}}\,
  \nabla_{\hat y}\ell\big(y_i,f(\bX_i;W,\bv)\big)\,\bx_i^{(p)} .
\end{equation}
\end{lemma}
\begin{proof}
Write $g_i:=\nabla_{\hat y}\ell(y_i,f(\bX_i;W,\bv))$ and let
$\Phi_{ij}:=\sum_{p=1}^P\sigma(\inner{\bw_j}{\bx_i^{(p)}})$ denote the pooled
response of filter $j$ to input $i$, so that $f(\bX_i;W,\bv)=\sum_j v_j\Phi_{ij}$.
\rev{By Definition~\ref{def:solution}, a solution satisfies}
\begin{equation}\label{eq:gf-blocks}
  \dot v_j=-\sum_{i=1}^n g_i\,\Phi_{ij},
  \qquad
  \dot\bw_j=-v_j\sum_{i=1}^n g_i\sum_{p=1}^P\rev{\gamma_{jip}}\,\bx_i^{(p)} .
\end{equation}
Since \rev{$\gamma_{jip}\inner{\bw_j}{\bx_i^{(p)}}=\sigma(\inner{\bw_j}{\bx_i^{(p)}})$}, taking the inner product of
the second equation with $\bw_j$ gives
$\inner{\bw_j}{\dot\bw_j}=-v_j\sum_i g_i\Phi_{ij}=v_j\dot v_j$, hence
\[
  \frac{d}{dt}\Big(v_j^2-\norm{\bw_j}^2\Big)
  =2v_j\dot v_j-2\inner{\bw_j}{\dot\bw_j}=0 .
\]
As $t\mapsto v_j(t)^2-\norm{\bw_j(t)}^2$ is absolutely continuous, it is
constant, and it vanishes at $t=0$ by \eqref{eq:init}. Thus
$\abs{v_j(t)}=\norm{\bw_j(t)}$ for all $t\ge0$.

It remains to show that $v_j$ never vanishes; then $\sgn(v_j(t))$ is constant by
continuity, and \eqref{eq:wdot} follows from \eqref{eq:gf-blocks} upon
substituting $v_j=\sgn(v_j(0))\norm{\bw_j}$. By positive homogeneity of $\sigma$
and Cauchy--Schwarz, $0\le\Phi_{ij}\le\norm{\bw_j}\sum_p\norm{\bx_i^{(p)}}\le
P\Xmax\norm{\bw_j}$. Moreover, $\abs{g_i}\le\ell(y_i,f(\bX_i;W,\bv))$ for both
losses: for the exponential loss this holds with equality, and for the logistic
loss, writing $r=\exp(-y_if(\bX_i;W,\bv))$,
$\abs{g_i}=\tfrac{2r}{1+r}\le2\log(1+r)$ because $\log(1+r)\ge\tfrac{r}{1+r}$ for
$r\ge0$. Since the loss is nonincreasing along the gradient flow \rev{(Proposition~\ref{prop:existence}(b))}, we obtain from
\eqref{eq:gf-blocks} and $\norm{\bw_j}=\abs{v_j}$,
\[
  \abs{\dot v_j}
  \le\sum_{i=1}^n\abs{g_i}\Phi_{ij}
  \le P\Xmax\norm{\bw_j}\sum_{i=1}^n\ell\big(y_i,f(\bX_i;W,\bv)\big)
  \le P\Xmax L(W(0),\bv(0))\,\abs{v_j} .
\]
Hence $\frac{d}{dt}\abs{v_j}\ge-P\Xmax L(W(0),\bv(0))\abs{v_j}$, and by
Gr\"onwall's inequality
$\abs{v_j(t)}\ge\abs{v_j(0)}\exp\big(-P\Xmax L(W(0),\bv(0))\,t\big)>0$ for every
$t\ge0$, where $\abs{v_j(0)}=\norm{[W_0]_{:,j}}\epsilon>0$ because the columns
of $W_0$ are nonzero. This finishes the proof.
\end{proof}

In particular, the index sets $\Vp:=\{j:v_j(0)>0\}$ and $\Vm:=\{j:v_j(0)<0\}$
of the two types of neurons are time-invariant, and every filter $\bw_j(t)$ is
nonzero, so that $\bw_j(t)/\norm{\bw_j(t)}$ is well defined for all $t\ge0$.

\begin{lemma}[Bounds on filter norms and network outputs]\label{lem:norm}
Consider any solution to the gradient flow \eqref{eq:gf} starting from the
initialization \eqref{eq:init} with
\begin{equation}\label{eq:eps1}
  \epsilon\;\le\;\frac{1}{4\sqrt h\,P\Xmax\Wmax^2} .
\end{equation}
Then for all $t\le\Tw$, with $\Tw:=\frac{1}{4nP\Xmax}\log\frac{1}{\sqrt h\,\epsilon}$, we have
\begin{equation}\label{eq:normbound}
  \max_{j\in[h]}\norm{\bw_j(t)}^2\;\le\;\frac{2\epsilon\Wmax^2}{\sqrt h},
  \qquad
  \max_{i\in[n]}\abs{f(\bX_i;W(t),\bv(t))}\;\le\;2\epsilon\sqrt h\,P\Xmax\Wmax^2 .
\end{equation}
\end{lemma}
\begin{proof}
We first relate the network outputs to the filter norms. By
Lemma~\ref{lem:balance}, $\abs{v_j}=\norm{\bw_j}$, hence for every $i\in[n]$,
\begin{align}
  \abs{f(\bX_i;W,\bv)}
  =\Big|\sum_{j=1}^h v_j\sum_{p=1}^P\sigma\big(\inner{\bw_j}{\bx_i^{(p)}}\big)\Big|
  &\le\sum_{j=1}^h\norm{\bw_j}\sum_{p=1}^P\norm{\bw_j}\norm{\bx_i^{(p)}}\notag\\
  &\le P\Xmax\sum_{j=1}^h\norm{\bw_j}^2
  \;\le\;hP\Xmax\max_{j\in[h]}\norm{\bw_j}^2 .
  \label{eq:fbound}
\end{align}

Let $T_0:=\inf\{t\ge0:\max_i\abs{f(\bX_i;W(t),\bv(t))}>2\epsilon\sqrt h\,P\Xmax\Wmax^2\}$.
For $t\le T_0$ we have $\max_i\abs{f(\bX_i;W,\bv)}\le2\epsilon\sqrt hP\Xmax\Wmax^2\le\tfrac12$ by
\eqref{eq:eps1}, so Lemma~\ref{lem:envelope} applies, and \eqref{eq:wdot} gives,
for every $j\in[h]$,
\begin{align}
  \frac{d}{dt}\norm{\bw_j}^2
  &=2\inner{\bw_j}{\dot\bw_j}\notag\\
  &=-2\sgn(v_j(0))\norm{\bw_j}\sum_{i,p}\rev{\gamma_{jip}}\,
     \nabla_{\hat y}\ell\big(y_i,f(\bX_i;W,\bv)\big)\inner{\bx_i^{(p)}}{\bw_j}\notag\\
  &\le2\norm{\bw_j}\sum_{i,p}\abs{\nabla_{\hat y}\ell\big(y_i,f(\bX_i;W,\bv)\big)}\,
     \abs{\inner{\bx_i^{(p)}}{\bw_j}}\notag\\
  &\le2\norm{\bw_j}\sum_{i,p}\big(1+2\abs{f(\bX_i;W,\bv)}\big)\,
     \abs{\inner{\bx_i^{(p)}}{\bw_j}}
   \qquad\text{(by Lemma~\ref{lem:envelope})}\notag\\
  &\le2\big(1+4\epsilon\sqrt hP\Xmax\Wmax^2\big)\sum_{i,p}\norm{\bx_i^{(p)}}\norm{\bw_j}^2
   \qquad\text{(since $t\le T_0$)}\notag\\
  &\le2nP\big(\Xmax+4\epsilon\sqrt hP\Xmax^2\Wmax^2\big)\norm{\bw_j}^2 .
  \label{eq:normdot}
\end{align}

Let $\tau_j:=\inf\{t\ge0:\norm{\bw_j(t)}^2>2\epsilon\Wmax^2/\sqrt h\}$ and
$j^*:=\arg\min_j\tau_j$. Then $\tau_{j^*}\le T_0$: indeed, by \eqref{eq:fbound},
$\max_i\abs{f(\bX_i;W(t),\bv(t))}>2\epsilon\sqrt hP\Xmax\Wmax^2$ implies
$\norm{\bw_j(t)}^2>2\epsilon\Wmax^2/\sqrt h$ for some $j$, i.e.\ $t\ge\tau_j\ge\tau_{j^*}$.
Therefore \eqref{eq:normdot} holds for $j^*$ on $[0,\tau_{j^*}]$, and
Gr\"onwall's inequality yields, for all $t\le\tau_{j^*}$,
\begin{align*}
  \norm{\bw_{j^*}(t)}^2
  &\le\exp\Big(2nP\big(\Xmax+4\epsilon\sqrt hP\Xmax^2\Wmax^2\big)t\Big)\norm{\bw_{j^*}(0)}^2\\
  &=\exp\Big(2nP\big(\Xmax+4\epsilon\sqrt hP\Xmax^2\Wmax^2\big)t\Big)\epsilon^2\norm{[W_0]_{:,j^*}}^2\\
  &\le\exp\Big(2nP\big(\Xmax+4\epsilon\sqrt hP\Xmax^2\Wmax^2\big)t\Big)\epsilon^2\Wmax^2 .
\end{align*}
Suppose $\tau_{j^*}<\Tw$. Then, by the continuity of $\norm{\bw_{j^*}(t)}^2$,
\begin{align*}
  \frac{2\epsilon\Wmax^2}{\sqrt h}
  =\norm{\bw_{j^*}(\tau_{j^*})}^2
  &\le\exp\Big(2nP\big(\Xmax+4\epsilon\sqrt hP\Xmax^2\Wmax^2\big)\tau_{j^*}\Big)\epsilon^2\Wmax^2\\
  &\le\exp\Big(2nP\big(\Xmax+4\epsilon\sqrt hP\Xmax^2\Wmax^2\big)
     \frac{1}{4nP\Xmax}\log\frac{1}{\sqrt h\epsilon}\Big)\epsilon^2\Wmax^2\\
  &=\exp\Big(\frac{1+4\epsilon\sqrt hP\Xmax\Wmax^2}{2}\log\frac{1}{\sqrt h\epsilon}\Big)\epsilon^2\Wmax^2\\
  &\le\exp\Big(\log\frac{1}{\sqrt h\epsilon}\Big)\epsilon^2\Wmax^2
   =\frac{\epsilon\Wmax^2}{\sqrt h},
\end{align*}
where the last inequality uses \eqref{eq:eps1}. This is the contradiction
$2\epsilon\le\epsilon$. Hence $\tau_j\ge\tau_{j^*}\ge\Tw$ for every $j$, which
gives the first bound in \eqref{eq:normbound} for all $t\le\Tw$, and the second
bound then follows from \eqref{eq:fbound}.
\end{proof}

\begin{lemma}[Directional dynamics of the filters]\label{lem:dir}
Consider any solution to the gradient flow \eqref{eq:gf} starting from the
initialization \eqref{eq:init}. Whenever $\max_i\abs{f(\bX_i;W,\bv)}\le1$, we
have for every $j\in[h]$,
\begin{equation}\label{eq:dir}
  \norm{\frac{d}{dt}\frac{\bw_j}{\norm{\bw_j}}
        -\sgn(v_j(0))\Big(I-\frac{\bw_j\bw_j^\top}{\norm{\bw_j}^2}\Big)\rev{\xg{j}}}
  \;\le\;2nP\Xmax\,\max_{i\in[n]}\abs{f(\bX_i;W,\bv)},
\end{equation}
where \rev{$\xg{j}=\sum_{i,p}\gamma_{jip}\,y_i\bx_i^{(p)}$ is the gated activation field; it
coincides with the signed activation field $\xa(\bw_j)$ of \eqref{eq:xa} whenever no patch lies on
the boundary $\inner{\bw_j}{\bx_i^{(p)}}=0$.}
\end{lemma}
\begin{proof}
Since $\bw_j\neq0$ (Lemma~\ref{lem:balance}),
$\frac{d}{dt}\frac{\bw_j}{\norm{\bw_j}}
=\frac{\dot\bw_j}{\norm{\bw_j}}-\frac{\bw_j\inner{\bw_j}{\dot\bw_j}}{\norm{\bw_j}^3}
=\frac{1}{\norm{\bw_j}}\Pp_{\bw_j}\dot\bw_j$, and \eqref{eq:wdot} gives
\[
  \frac{d}{dt}\frac{\bw_j}{\norm{\bw_j}}
  =\sgn(v_j(0))\,\Pp_{\bw_j}
   \rev{\sum_{i,p}\gamma_{jip}}
   \Big(-\nabla_{\hat y}\ell\big(y_i,f(\bX_i;W,\bv)\big)\Big)\bx_i^{(p)} .
\]
Subtracting $\sgn(v_j(0))\Pp_{\bw_j}\rev{\xg{j}}$ and using that $\Pp_{\bw_j}$ is
a contraction, we obtain, whenever $\max_i\abs{f(\bX_i;W,\bv)}\le1$,
\begin{align*}
  &\norm{\frac{d}{dt}\frac{\bw_j}{\norm{\bw_j}}-\sgn(v_j(0))\Pp_{\bw_j}\rev{\xg{j}}}\\
  &\qquad=\norm{\Pp_{\bw_j}\rev{\sum_{i,p}\gamma_{jip}}
     \Big(-\nabla_{\hat y}\ell\big(y_i,f(\bX_i;W,\bv)\big)-y_i\Big)\bx_i^{(p)}}\\
  &\qquad\le\sum_{i=1}^n\sum_{p=1}^P
     \abs{-\nabla_{\hat y}\ell\big(y_i,f(\bX_i;W,\bv)\big)-y_i}\,\norm{\bx_i^{(p)}}\\
  &\qquad\le\sum_{i=1}^n\sum_{p=1}^P2\abs{f(\bX_i;W,\bv)}\,\norm{\bx_i^{(p)}}
   &&\text{(by Lemma~\ref{lem:envelope})}\\
  &\qquad\le2nP\Xmax\max_{i\in[n]}\abs{f(\bX_i;W,\bv)} . \qedhere
\end{align*}
\end{proof}

Combining Lemmas~\ref{lem:norm} and~\ref{lem:dir} shows that on the window
$[0,\Tw]$ the directional residual in \eqref{eq:dir} can be made smaller than any
prescribed threshold by taking $\epsilon$ small. We record this in the form in
which it is used in Appendices~\ref{app:early} and~\ref{app:final}.

\begin{corollary}[Directional approximation on the small-output window]\label{cor:approx}
Let $\resid>0$. Consider any solution to the gradient flow \eqref{eq:gf} starting
from the initialization \eqref{eq:init} with
\begin{equation}\label{eq:eps2}
  \epsilon\;\le\;\min\Big\{\frac{1}{4\sqrt h\,P\Xmax\Wmax^2},\;
  \frac{\resid}{4\sqrt h\,nP^2\Xmax^2\Wmax^2}\Big\}.
\end{equation}
Then for all $t\le\Tw$ and all $j\in[h]$,
\[
  \norm{\frac{d}{dt}\frac{\bw_j}{\norm{\bw_j}}
        -\sgn(v_j(0))\,\Pp_{\bw_j}\rev{\xg{j}}}
  \;\le\;4\epsilon\sqrt h\,nP^2\Xmax^2\Wmax^2\;\le\;\resid .
\]
\end{corollary}
\begin{proof}
The first condition in \eqref{eq:eps2} is \eqref{eq:eps1}, so by
Lemma~\ref{lem:norm} we have
$\max_i\abs{f(\bX_i;W(t),\bv(t))}\le2\epsilon\sqrt hP\Xmax\Wmax^2\le\tfrac12$
for all $t\le\Tw$. Lemma~\ref{lem:dir} then bounds the residual by
$2nP\Xmax\cdot2\epsilon\sqrt hP\Xmax\Wmax^2=4\epsilon\sqrt h\,nP^2\Xmax^2\Wmax^2$,
which is at most $\resid$ by the second condition in \eqref{eq:eps2}.
\end{proof}

\section{Geometry of the Signal Cone and Uniform Control of the Noise}\label{app:geometry}

This appendix collects the facts about the data on which the proofs in
Appendices~\ref{app:early} and~\ref{app:final} rely. Appendix~\ref{app:axis}
proves Lemma~\ref{lem:axis}. Appendix~\ref{app:cone} derives from it the
inequalities that quantify how strongly the signal patches push a filter
toward $\us$ (Lemma~\ref{lem:cone}), shows that the signed activation field
\eqref{eq:xa} splits into a signal part, determined by which signal patches
the filter activates, and a noise part orthogonal to $\Vsig$
(Lemma~\ref{lem:split}), and records which signal patches a filter activates
depending on its angle with $\us$ (Lemma~\ref{lem:pattern}). All of this is
deterministic. Appendix~\ref{app:noise} bounds the size $G$ of the noise part
under a probabilistic model of the data (Lemma~\ref{lem:noise}, prepared by
Lemma~\ref{lem:secmom}); this is the only place where such a model enters.

Throughout this appendix, the data follow Definition~\ref{def:model} and
Assumption~\ref{asm:geometry}(a) holds, so that $\us,\ths,\mus,\mu$ in
\eqref{eq:axis} are well defined and Lemma~\ref{lem:axis} applies. Recall the
notation $\bg_i=y_i\bs_i$, $\rho_i=\norm{\bg_i}$, $\RA=\sum_{i\in\Amc}\rho_i$
and $\bz_\Amc=\sum_{i\in\Amc}\bg_i$ for $\Amc\subseteq[n]$, and
$\angle(\bx,\by)=\arccos\cossim{\bx}{\by}$.

\subsection{Proof of Lemma~\ref{lem:axis}}\label{app:axis}
\lemaxis* %
\begin{proof}[Proof of Lemma~\ref{lem:axis}]
Since $\nu_0<-\sin2\alpha\le0$, the vectors $\bu_+$ and $-\bu_-$ are not
antipodal, and $\us$ is the normalized sum of the two unit vectors $\bu_+$ and
$-\bu_-$. Hence $\us$ bisects the angle between them: it is a positive
combination of $\bu_+$ and $-\bu_-$, so
$\angle(\bu_+,\us)+\angle(\us,-\bu_-)=\angle(\bu_+,-\bu_-)=\pi-\beta_0$, and
$\inner{\bu_+}{\bu_+-\bu_-}=1-\nu_0=\inner{-\bu_-}{\bu_+-\bu_-}$ shows that
the two angles are equal. Therefore
\begin{equation}\label{eq:bisect}
  \angle(\bu_+,\us)=\angle(-\bu_-,\us)=\frac{\pi-\beta_0}{2}.
\end{equation}

Let $i\in\Ip$. Then $\bg_i=\bs_i$, and Assumption~\ref{asm:geometry}(a) gives
$\angle(\bg_i,\bu_+)\le\alpha$. By the triangle inequality and \eqref{eq:bisect},
\[
  \angle(\bg_i,\us)\le\angle(\bg_i,\bu_+)+\angle(\bu_+,\us)
  \le\alpha+\frac{\pi-\beta_0}{2}=\ths .
\]
Let $i\in\Imn$. Then $\bg_i=-\bs_i$, and Assumption~\ref{asm:geometry}(a) gives
$\angle(\bg_i,-\bu_-)=\angle(\bs_i,\bu_-)\le\alpha$, so the same argument with
$-\bu_-$ in place of $\bu_+$ gives $\angle(\bg_i,\us)\le\ths$.

Finally, since $\cos$ is decreasing on $[0,\pi]$ and $\tfrac\pi2+2\alpha\in[\tfrac\pi2,\pi)$,
\[
  \ths<\frac\pi4
  \iff\frac{\pi-\beta_0}{2}<\frac\pi4-\alpha
  \iff\beta_0>\frac\pi2+2\alpha
  \iff\nu_0=\cos\beta_0<\cos\Big(\frac\pi2+2\alpha\Big)=-\sin2\alpha,
\]
and the last inequality is part of Assumption~\ref{asm:geometry}(a). Hence
$\ths<\pi/4$, so $\mus=\cos\ths>1/\sqrt2$ and $\mu=\cos2\ths>0$, and
$\cossim{\bg_i}{\us}=\cos\angle(\bg_i,\us)\ge\cos\ths=\mus$ for every $i$.
\end{proof}

\subsection{The Signal Cone}\label{app:cone}

The first lemma converts the angular statement of Lemma~\ref{lem:axis} into
the inner-product bounds used in the dynamics. For $\Amc\subseteq[n]$ we
decompose $\bz_\Amc$ along and orthogonally to $\us$,
\begin{equation}\label{eq:zsplit}
  \bz_\Amc=s_\Amc\,\us+\bp_\Amc,\qquad
  s_\Amc:=\inner{\us}{\bz_\Amc},\qquad
  \bp_\Amc:=(I-\us\us^{\top})\bz_\Amc\perp\us .
\end{equation}

\begin{lemma}[Inner-product bounds on the signal cone]\label{lem:cone}
For all $i,k\in[n]$ and all $\Amc\subseteq[n]$,
\begin{enumerate}[label=\textup{(\roman*)},itemsep=2pt,topsep=2pt]
\item $\inner{\bg_i}{\bg_k}\ge\mu\,\rho_i\rho_k$;
\item $\inner{\us}{\bg_i}\ge\mus\rho_i$ and $\norm{(I-\us\us^{\top})\bg_i}\le\rho_i\sin\ths$;
\item $s_\Amc\ge\mus\RA$, $\ \norm{\bp_\Amc}\le\RA\sin\ths$, and $\norm{\bz_\Amc}\le\RA$.
\end{enumerate}
\end{lemma}
\begin{proof}
By Lemma~\ref{lem:axis}, $\angle(\bg_i,\us)\le\ths<\pi/4$ for every $i$.

\emph{(ii)} Since $\sin$ is increasing and $\cos$ is decreasing on $[0,\pi/2]$,
\[
  \inner{\us}{\bg_i}=\rho_i\cos\angle(\bg_i,\us)\ge\rho_i\cos\ths=\mus\rho_i,
  \qquad
  \norm{(I-\us\us^{\top})\bg_i}=\rho_i\sin\angle(\bg_i,\us)\le\rho_i\sin\ths .
\]

\emph{(i)} By the triangle inequality,
$\angle(\bg_i,\bg_k)\le\angle(\bg_i,\us)+\angle(\us,\bg_k)\le2\ths<\pi/2$, hence
\[
  \inner{\bg_i}{\bg_k}=\rho_i\rho_k\cos\angle(\bg_i,\bg_k)\ge\rho_i\rho_k\cos2\ths=\mu\rho_i\rho_k .
\]

\emph{(iii)} Summing \emph{(ii)} over $i\in\Amc$ and using the triangle inequality,
\[
  s_\Amc=\sum_{i\in\Amc}\inner{\us}{\bg_i}\ge\mus\RA,
  \quad
  \norm{\bp_\Amc}\le\sum_{i\in\Amc}\norm{(I-\us\us^{\top})\bg_i}\le\RA\sin\ths,
  \quad
  \norm{\bz_\Amc}\le\sum_{i\in\Amc}\rho_i=\RA . \qedhere
\]
\end{proof}

Note that in \emph{(iii)} both the on-axis component $s_\Amc$ and the
off-axis component $\norm{\bp_\Amc}$ scale with the same quantity $\RA$; this
is why no ratio $\max_i\rho_i/\rmin$ appears in our conditions.

Next we split the signed activation field \eqref{eq:xa} of a filter into its
signal and noise parts. For $\bw\in\R^D$, let
\begin{equation}\label{eq:Aw}
  \Amc(\bw):=\{i\in[n]:\inner{\bw}{\bs_i}>0\}
\end{equation}
be the set of inputs whose signal patch is activated by $\bw$, and recall the
noise field $\bg(\bw)$ from \eqref{eq:gw}.

\begin{lemma}[Signal and noise parts of the activation field]\label{lem:split}
Under Assumption~\ref{asm:noise}, for every $\bw\in\R^D$,
\[
  \xa(\bw)=\bz_{\Amc(\bw)}+\bg(\bw),\qquad \bg(\bw)\in\Vsig^{\perp}.
\]
In particular, $\inner{\us}{\xa(\bw)}=s_{\Amc(\bw)}$ and
$\inner{\bg_i}{\xa(\bw)}=\inner{\bg_i}{\bz_{\Amc(\bw)}}$ for every $i\in[n]$.
\end{lemma}
\begin{proof}
Split the sum in \eqref{eq:xa} into signal patches ($p=1$) and noise patches
($p\ge2$). The signal patch of input $i$ is activated if and only if
$i\in\Amc(\bw)$, and it contributes $y_i\bx_i^{(1)}=y_i\bs_i=\bg_i$; hence the
signal patches contribute $\bz_{\Amc(\bw)}$. The noise patches contribute
$\bg(\bw)$ by \eqref{eq:gw}, and $\bg(\bw)\in\Vsig^{\perp}$ because every
$\bxi_i^{(p)}$ is orthogonal to $\Vsig$ by Assumption~\ref{asm:noise}. The two
identities follow since $\us,\bg_i\in\Vsig$.
\end{proof}

Finally, we record how the set $\Amc(\bw)$ of activated signal patches is
constrained by the angle between $\bw$ and $\us$. Recall the signal cones
$\Sp,\Sm$ from \eqref{eq:Scones}: $\bw\in\Sp$ means $\Amc(\bw)=\Ip$ with
$\inner{\bw}{\bs_i}<0$ for all $i\in\Imn$, and $\bw\in\Sm$ means
$\Amc(\bw)=\Imn$ with $\inner{\bw}{\bs_i}<0$ for all $i\in\Ip$. Both sets are
open convex cones, $\Sp$ being the intersection of the open halfspaces
$\{\inner{\cdot}{\bg_i}>0\}$.

\begin{lemma}[Activation pattern of the signal patches]\label{lem:pattern}
Let $\bw\in\R^D\setminus\{0\}$ and $c:=\cossim{\bw}{\us}$.
\begin{enumerate}[label=\textup{(\alph*)},itemsep=2pt,topsep=2pt]
\item If $c>\sin\ths$, then $\bw\in\Sp$; in particular $\Amc(\bw)=\Ip$.
\item If $c<-\sin\ths$, then $\bw\in\Sm$; in particular $\Amc(\bw)=\Imn$.
\item If $\Amc(\bw)=\emptyset$, then $\abs{c}\le\sin\ths$.
\end{enumerate}
\end{lemma}
\begin{proof}
\emph{(a)} If $c>\sin\ths=\cos(\tfrac\pi2-\ths)$, then $\angle(\bw,\us)<\tfrac\pi2-\ths$,
and by the triangle inequality and Lemma~\ref{lem:axis}, for every $i\in[n]$,
\[
  \angle(\bw,\bg_i)\le\angle(\bw,\us)+\angle(\us,\bg_i)<\frac\pi2-\ths+\ths=\frac\pi2,
\]
so $\inner{\bw}{\bg_i}=\norm{\bw}\rho_i\cos\angle(\bw,\bg_i)>0$.
\emph{(b)} Apply \emph{(a)} to $-\bw$, using $\cossim{-\bw}{\us}=-c>\sin\ths$.
\emph{(c)} Suppose $\Amc(\bw)=\emptyset$, i.e.\ $\inner{\bw}{\bs_i}\le0$ for every
$i$. If $c>\sin\ths$, then \emph{(a)} gives $\inner{\bw}{\bs_i}=\inner{\bw}{\bg_i}>0$
for $i\in\Ip$, which is nonempty, a contradiction. If $c<-\sin\ths$, then
\emph{(b)} gives $\inner{\bw}{\bs_i}=-\inner{\bw}{\bg_i}>0$ for $i\in\Imn$,
which is nonempty, again a contradiction. Hence $\abs{c}\le\sin\ths$.
\end{proof}

\subsection{Uniform Bound on the Noise Field}\label{app:noise}

Since the filters are data-dependent, the noise field \eqref{eq:gw} has to be
controlled uniformly over all directions, which is what the quantity $G$ does. In this section we bound $G$ under a probabilistic model
of the data. The bound has two layers. The first uses only the randomness of
the labels and expresses $G$ through the spectral norm of the empirical
second-moment matrix of the noise patches; the second bounds that spectral
norm when the noise patches are independent and sub-Gaussian. We call a random
vector $\bxi\in\R^D$ \emph{$\sigma$-sub-Gaussian} if
$\norm{\inner{\bxi}{\bv}}_{\psi_2}\le\sigma$ for every unit vector $\bv$, where
$\norm{X}_{\psi_2}:=\inf\{t>0:\E\exp(X^2/t^2)\le2\}$ is the sub-Gaussian norm of
a real random variable $X$.

\begin{lemma}[Second-moment matrix of independent sub-Gaussian vectors]\label{lem:secmom}
Let $\zeta_1,\dots,\zeta_N\in\R^D$ be independent $\sigma$-sub-Gaussian random
vectors. There is an absolute constant $C_1$ such that for every
$\delta\in(0,1)$, with probability at least $1-\delta$,
\[
  \Big\|\sum_{k=1}^N\zeta_k\zeta_k^{\top}\Big\|_2
  \;\le\;C_1\sigma^2\big(N+D+\log(1/\delta)\big),
\]
where $\norm{\cdot}_2$ denotes the spectral norm.
\end{lemma}
\begin{proof}
Let $M:=\sum_{k=1}^N\zeta_k\zeta_k^{\top}$ and let $\mathcal N$ be a
$\tfrac14$-net of $\Sphere^{D-1}$ with $\abs{\mathcal N}\le9^D$. Since $M$ is
symmetric, $\norm{M}_2\le2\max_{\bv\in\mathcal N}\abs{\bv^{\top}M\bv}$
\citep[Exercise~4.4.3]{vershynin2018}. Fix $\bv\in\mathcal N$ and let
$X_k:=\inner{\zeta_k}{\bv}^2$, so that $\bv^{\top}M\bv=\sum_kX_k$. The $X_k$ are
independent, nonnegative, and sub-exponential with
$\norm{X_k}_{\psi_1}=\norm{\inner{\zeta_k}{\bv}}_{\psi_2}^2\le\sigma^2$
\citep[Lemma~2.7.6]{vershynin2018}, and $\E X_k\le C_2\sigma^2$ for an absolute
constant $C_2$ \citep[Proposition~2.7.1]{vershynin2018}. By Bernstein's
inequality \citep[Theorem~2.8.1]{vershynin2018}, there is an absolute constant
$c>0$ such that for every $u\ge0$,
\[
  \Prob\Big(\sum_{k=1}^N(X_k-\E X_k)\ge u\Big)
  \le\exp\Big(-c\min\Big\{\frac{u^2}{N\sigma^4},\frac{u}{\sigma^2}\Big\}\Big).
\]
Let $s:=D\log9+\log(1/\delta)$ and $u:=\sigma^2(\sqrt{Ns/c}+s/c)$; then the
right-hand side is at most $e^{-s}=9^{-D}\delta$. A union bound over the net
gives, with probability at least $1-\delta$, simultaneously for all
$\bv\in\mathcal N$,
\[
  \bv^{\top}M\bv\le C_2\sigma^2N+\sigma^2\Big(\sqrt{Ns/c}+s/c\Big)
  \le C_3\sigma^2(N+s),
\]
using $\sqrt{Ns}\le(N+s)/2$. Hence $\norm{M}_2\le2C_3\sigma^2(N+D\log9+\log(1/\delta))$,
which is the claim.
\end{proof}

\begin{lemma}[Uniform bound on the noise field]\label{lem:noise}
Let $N':=n(P-1)$, and let $\lambda_{\max}$ denote the spectral norm of the
empirical second-moment matrix $\sum_{i\in[n]}\sum_{p=2}^P\bxi_i^{(p)}\bxi_i^{(p)\top}$
of the noise patches. Suppose that $N'\ge D$ and that the labels
$y_1,\dots,y_n$ are independent Rademacher variables, independent of the noise
patches.
\begin{enumerate}[label=\textup{(\alph*)},itemsep=2pt,topsep=2pt]
\item For every $\delta\in(0,1)$, with probability at least $1-\delta$ over
the labels (for any fixed realization of the noise patches),
\[
  G\;\le\;2\sqrt{2(P-1)\lambda_{\max}\Big(D\log\frac{5eN'}{D}+\log\frac1\delta\Big)} .
\]
\item If, in addition, the noise patches are independent and $\sxi$-sub-Gaussian
and $N'\ge D+\log(2/\delta)$, then there is an absolute constant $C>0$ such
that with probability at least $1-\delta$ over the noise and the labels,
\[
  G\;\le\;C\,\sxi\,(P-1)\sqrt{\,n\Big(D\log\frac{5enP}{D}+\log\frac2\delta\Big)} .
\]
\end{enumerate}
\end{lemma}
\begin{proof}
Relabel the noise patches by $k=(i,p)$ with $p\ge2$, so that $k$ runs over
$[N']$; write $\zeta_k:=\bxi_i^{(p)}$ and $y(k):=y_i$ for the
label of the input to which patch $k$ belongs. Then
$\bg(\bw)=\sum_{k=1}^{N'}\ind_{\inner{\bw}{\zeta_k}>0}\,y(k)\,\zeta_k$, and
$\lambda_{\max}$ is the spectral norm of $\sum_{k=1}^{N'}\zeta_k\zeta_k^{\top}$.
We first prove \emph{(a)}.

We first reduce the supremum over $\bw$ to a maximum over a finite set of directions. Let $\mathcal N$ be a $\tfrac12$-net of
$\Sphere^{D-1}$ with $\abs{\mathcal N}\le5^D$. For every $\bx\in\R^D$ one has
$\norm{\bx}\le2\max_{\bv\in\mathcal N}\inner{\bv}{\bx}$, hence
\begin{equation}\label{eq:Gnet}
  G\le2\max_{\bv\in\mathcal N}\ \sup_{\bw\in\Sphere^{D-1}}\inner{\bv}{\bg(\bw)}
  =2\max_{\bv\in\mathcal N}\ \sup_{\bw\in\Sphere^{D-1}}
   \sum_{k=1}^{N'}\ind_{\inner{\bw}{\zeta_k}>0}\,y(k)\inner{\bv}{\zeta_k} .
\end{equation}

Next we condition on the noise and count the possible activation patterns. Condition on the noise realization
$\Xi:=\{\zeta_k\}_{k\in[N']}$; by assumption, the labels remain independent
Rademacher variables. As $\bw$ ranges over $\Sphere^{D-1}$, the
activation pattern $s(\bw):=(\ind_{\inner{\bw}{\zeta_k}>0})_{k\in[N']}$, an element of
$\{0,1\}^{N'}$, takes at most $(eN'/D)^D$ distinct values: homogeneous halfspaces in $\R^D$
have VC dimension at most $D$, so by the Sauer--Shelah lemma the number of
patterns is at most $\sum_{j=0}^D\binom{N'}{j}\le(eN'/D)^D$ for $N'\ge D$. Let
$\Sigma=\Sigma(\Xi)\subseteq\{0,1\}^{N'}$ be the set of realized patterns. For
fixed $\bv\in\mathcal N$ and $s\in\Sigma$, grouping the patches by input (the
label $y(k)=y_i$ is the same for all patches of input $i$) gives
\begin{equation}\label{eq:groupinput}
  \sum_{k=1}^{N'}s_k\,y(k)\inner{\bv}{\zeta_k}=\sum_{i=1}^ny_i\,a_i(s,\bv),
  \qquad
  a_i(s,\bv):=\sum_{p\ge2:\,s_{(i,p)}=1}\inner{\bv}{\bxi_i^{(p)}} .
\end{equation}
Conditionally on $\Xi$, the right-hand side is a Rademacher sum with fixed
coefficients, hence sub-Gaussian with variance proxy
$A(s,\bv)^2:=\sum_{i=1}^na_i(s,\bv)^2$: by Hoeffding's inequality,
\begin{equation}\label{eq:hoeffding}
  \Prob\Big(\sum_{i=1}^ny_ia_i(s,\bv)\ge A(s,\bv)\,\tau\ \Big|\ \Xi\Big)\le e^{-\tau^2/2},
  \qquad\tau\ge0 .
\end{equation}

We now take a union bound over the net and the patterns. Given $\Xi$, consider
the family $\{\sum_iy_ia_i(s,\bv):\bv\in\mathcal N,\,s\in\Sigma\}$. It is a
fixed finite collection of Rademacher sums, at most $K:=\abs{\mathcal N}\abs{\Sigma}\le5^D(eN'/D)^D$
of them, each with variance proxy at most
$\bar A:=\max_{\bv\in\mathcal N,\,s\in\Sigma}A(s,\bv)$. A union bound over this
collection in \eqref{eq:hoeffding}, combined with \eqref{eq:Gnet}, gives
$\Prob(G\ge2\bar A\tau\mid\Xi)\le Ke^{-\tau^2/2}$. Choosing
$\tau=\sqrt{2\log(K/\delta)}$, we obtain that conditionally on $\Xi$, with
probability at least $1-\delta$,
\begin{equation}\label{eq:Gcond}
  G\le2\bar A\sqrt{2\log(K/\delta)},
  \qquad
  \log\frac{K}{\delta}\le D\log\frac{5eN'}{D}+\log\frac1\delta .
\end{equation}
We stress that the union bound is over a collection that is finite and fixed
once $\Xi$ is given; no deterministic superset of the data-dependent family
$\Sigma(\Xi)$ is needed.

It remains to bound the variance proxy, which we do deterministically. For every $s$, $\bv$ and
$i$, the sum defining $a_i(s,\bv)$ in \eqref{eq:groupinput} has at most $P-1$
terms, so by Cauchy--Schwarz
$a_i(s,\bv)^2\le(P-1)\sum_{p=2}^P\inner{\bv}{\bxi_i^{(p)}}^2$. Summing over $i$,
\[
  A(s,\bv)^2\le(P-1)\sum_{k=1}^{N'}\inner{\bv}{\zeta_k}^2
  =(P-1)\,\bv^{\top}\Big(\sum_{k=1}^{N'}\zeta_k\zeta_k^{\top}\Big)\bv
  \le(P-1)\,\lambda_{\max}.
\]
This holds for all $s$ and $\bv$, hence $\bar A\le\sqrt{(P-1)\lambda_{\max}}$.
Substituting into \eqref{eq:Gcond} proves \emph{(a)}.

We turn to \emph{(b)}. The vectors $\zeta_1,\dots,\zeta_{N'}$ are now
independent and $\sxi$-sub-Gaussian (only the labels, not the noise vectors,
are shared within an input), so Lemma~\ref{lem:secmom}, applied with $\delta/2$
in place of $\delta$, gives with probability at least $1-\delta/2$ over the
noise
\begin{equation}\label{eq:lambdamax}
  \lambda_{\max}\le C_1\sxi^2\big(N'+D+\log(2/\delta)\big)\le3C_1\sxi^2N',
\end{equation}
where the last inequality uses $N'\ge D+\log(2/\delta)$. On the intersection
of this event with the event of \emph{(a)} (applied with $\delta/2$), which has
probability at least $1-\delta$, we combine \emph{(a)} with
\eqref{eq:lambdamax}, $N'=n(P-1)$ and $N'\le nP$:
\[
\begin{aligned}
  G&\le2\sqrt{2(P-1)\cdot3C_1\sxi^2N'\Big(D\log\frac{5eN'}{D}+\log\frac2\delta\Big)}\\
   &\le2\sqrt{6C_1}\,\sxi\,(P-1)\sqrt{n\Big(D\log\frac{5enP}{D}+\log\frac2\delta\Big)} ,
\end{aligned}
\]
which is \emph{(b)} with $C:=2\sqrt{6C_1}$.
\end{proof}

\section{Proof of Theorem~\ref{thm:main}: Early Alignment Phase}\label{app:early}

We break the proof of Theorem~\ref{thm:main} into two parts. In this appendix
we prove the first part, on directional convergence during the early phase of
training; in Appendix~\ref{app:final} we prove the second part, on final
convergence. Appendix~\ref{app:early-aux} collects the auxiliary lemmas: a
lower bound on the derivative of $\cossim{\bw_j}{\us}$ (Lemma~\ref{lem:cdot}),
the dynamics of the signal coordinates $\inner{\bw_j/\norm{\bw_j}}{\bg_i}$
(Lemma~\ref{lem:coord}), the fact that these coordinates can cross zero in one
direction only (Lemma~\ref{lem:oneway}), and lower bounds on the drift of the
cosine in each region of the sphere (Lemma~\ref{lem:drift}).
Appendix~\ref{app:early-proof} proves the first part of Theorem~\ref{thm:main},
and Appendix~\ref{app:early-prop} records what the same argument gives for
neurons that do not activate a positive signal patch at initialization.

\paragraph{Standing conventions.}
Throughout this appendix, Assumptions~\ref{asm:noise}--\ref{asm:snr} hold, and
$\epsilon$ satisfies \eqref{eq:eps0}. In particular $\epsilon$ satisfies
\eqref{eq:eps2} with $\resid=\resid_1$, so Corollary~\ref{cor:approx} gives,
for all $t\le\Tw$ and all $j\in[h]$,
\begin{equation}\label{eq:dyn}
  \frac{d}{dt}\frac{\bw_j}{\norm{\bw_j}}
  =\sgn(v_j(0))\,\Pp_{\bw_j}\rev{\xg{j}}+\br_j(t),
  \qquad\norm{\br_j(t)}\le\resid_1 .
\end{equation}
We fix a neuron $j\in\Vp$, so that $\sgn(v_j(0))=+1$; the case $j\in\Vm$ is
treated at the end of Appendix~\ref{app:early-proof}. To lighten notation we
drop the index $j$ and write $\bw(t)=\bw_j(t)$, $\br(t)=\br_j(t)$, and
\begin{equation}\label{eq:coords}
  c(t):=\cossim{\bw(t)}{\us},\qquad
  a_i(t):=\Big\langle\frac{\bw(t)}{\norm{\bw(t)}},\bg_i\Big\rangle=\rho_i\cossim{\bw(t)}{\bg_i},
  \qquad
  \Amc(t):=\Amc(\bw(t)),
\end{equation}
with $\Amc(\cdot)$ from \eqref{eq:Aw}. Since $\inner{\bw}{\bs_i}=y_i\inner{\bw}{\bg_i}$,
\begin{equation}\label{eq:Apattern}
  \Amc(t)=\{i\in[n]:y_ia_i(t)>0\}
  =\{i\in\Ip:a_i(t)>0\}\cup\{i\in\Imn:a_i(t)<0\} ,
\end{equation}
that is, a positive signal patch is activated when its coordinate is positive,
and a negative signal patch is activated when its coordinate is negative. Recall
that $\bw(t)\neq0$ for all $t$ (Lemma~\ref{lem:balance}), so $c$ and $a_i$ are
well defined and absolutely continuous, and that $s_\Amc,\bp_\Amc$ denote the
components of $\bz_\Amc$ along and orthogonal to $\us$, see \eqref{eq:zsplit}.

\paragraph{\rev{Patches on the activation boundary.}}
\rev{In \eqref{eq:dyn}, $\xg{j}$ is the gated activation field of Appendix~\ref{app:gf}. For the
fixed neuron we drop the index $j$ and write $x_a^{\gamma}(t)$ for this field and $\gamma_{ip}(t)$
for its gates. The gated field differs from $\xa(\bw)$ only through the patches with
$\inner{\bw}{\bx_i^{(p)}}=0$:
\[
  x_a^{\gamma}=\xa(\bw)+\sum_{i:\,\inner{\bw}{\bs_i}=0}\gamma_{i1}\,\bg_i
  +\sum_{(i,p):\,p\ge2,\ \inner{\bw}{\bxi_i^{(p)}}=0}\gamma_{ip}\,y_i\,\bxi_i^{(p)} .
\]
We use two consequences. Every patch on the boundary is orthogonal to $\bw$, hence
\begin{equation*}\tag{R}\label{eq:R}
  \Big\langle\frac{\bw}{\norm{\bw}},x_a^{\gamma}\Big\rangle
  =\Big\langle\frac{\bw}{\norm{\bw}},\xa(\bw)\Big\rangle .
\end{equation*}
The noise patches are orthogonal to $\us$ and to every $\bg_k$
(Assumption~\ref{asm:noise}), while $\inner{\us}{\bg_i}>0$ and $\inner{\bg_i}{\bg_k}>0$ for all
$i,k$ (Lemma~\ref{lem:cone}), hence, by Lemma~\ref{lem:split},
\begin{equation*}\tag{U}\label{eq:U}
  \inner{\us}{x_a^{\gamma}}\;\ge\;\inner{\us}{\xa(\bw)}=s_{\Amc(t)},
  \qquad
  \inner{\bg_k}{x_a^{\gamma}}\;\ge\;\inner{\bg_k}{\xa(\bw)}=\inner{\bg_k}{\bz_{\Amc(t)}}
  \ \ (k\in[n]).
\end{equation*}
In words, a noise patch on the boundary does not act on the quantities we track, whatever its
gate, and a signal patch on the boundary can only push the filter further toward $\us$.}

\subsection{Auxiliary Lemmata}\label{app:early-aux}

\begin{lemma}[Lower bound on the derivative of the cosine]\label{lem:cdot}
For all $t\le\Tw$,
\begin{equation}\label{eq:cdot}
  \dot c\;\ge\;s_{\Amc(t)}\big(1-c^2\big)-\abs{c}\big(\norm{\bp_{\Amc(t)}}+G\big)-\resid_1 .
\end{equation}
\end{lemma}
\begin{proof}
Write $\Amc=\Amc(t)$. Taking the inner product of \eqref{eq:dyn} with $\us$
and using $\inner{\us}{\bw/\norm{\bw}}=c$,
\[
\begin{aligned}
  \dot c&=\inner{\us}{\Pp_{\bw}\rev{x_a^{\gamma}}}+\inner{\us}{\br}
  =\inner{\us}{\rev{x_a^{\gamma}}}-c\,\Big\langle\frac{\bw}{\norm{\bw}},\rev{x_a^{\gamma}}\Big\rangle+\inner{\us}{\br}\\
  &\rev{\ge\inner{\us}{\xa(\bw)}-c\,\Big\langle\frac{\bw}{\norm{\bw}},\xa(\bw)\Big\rangle+\inner{\us}{\br},}
\end{aligned}
\]
\rev{where the inequality uses \eqref{eq:U} for the first term and \eqref{eq:R} for the second.}
By Lemma~\ref{lem:split} and \eqref{eq:zsplit},
$\inner{\us}{\xa(\bw)}=s_\Amc$ and
\[
  \Big\langle\frac{\bw}{\norm{\bw}},\xa(\bw)\Big\rangle
  =\Big\langle\frac{\bw}{\norm{\bw}},s_\Amc\us+\bp_\Amc+\bg(\bw)\Big\rangle
  =s_\Amc c+\Big\langle\frac{\bw}{\norm{\bw}},\bp_\Amc\Big\rangle+\Big\langle\frac{\bw}{\norm{\bw}},\bg(\bw)\Big\rangle .
\]
Hence, by Cauchy--Schwarz, $\norm{\bg(\bw)}\le G$ and $\norm{\br}\le\resid_1$,
\[
  \dot c\rev{\;\ge\;}s_\Amc(1-c^2)
  -c\,\Big\langle\frac{\bw}{\norm{\bw}},\bp_\Amc\Big\rangle
  -c\,\Big\langle\frac{\bw}{\norm{\bw}},\bg(\bw)\Big\rangle
  +\inner{\us}{\br}
  \ge s_\Amc(1-c^2)-\abs{c}\big(\norm{\bp_\Amc}+G\big)-\resid_1 . \qedhere
\]
\end{proof}

\begin{lemma}[Dynamics of the signal coordinates]\label{lem:coord}
For every $i\in[n]$ and all $t\le\Tw$,
\begin{equation}\label{eq:adot}
  \dot a_i\rev{\;\ge\;}\inner{\bz_{\Amc(t)}}{\bg_i}
  -a_i\,\Big\langle\frac{\bw}{\norm{\bw}},\xa(\bw)\Big\rangle+\inner{\br}{\bg_i},
  \qquad
  \abs{\inner{\br}{\bg_i}}\le\resid_1\rho_i,
  \quad
  \Big|\Big\langle\frac{\bw}{\norm{\bw}},\xa(\bw)\Big\rangle\Big|\le R+G .
\end{equation}
Moreover, if $\Amc(t)\neq\emptyset$, then for every $i\in[n]$,
\begin{equation}\label{eq:drivepos}
  \inner{\bz_{\Amc(t)}}{\bg_i}\;\ge\;\mu\,\rho_i\,R_{\Amc(t)}\;\ge\;\mu\,\rho_i\,\rmin .
\end{equation}
\end{lemma}
\begin{proof}
Write $\Amc=\Amc(t)$. Taking the inner product of \eqref{eq:dyn} with $\bg_i$,
\[
  \dot a_i=\inner{\Pp_{\bw}\rev{x_a^{\gamma}}}{\bg_i}+\inner{\br}{\bg_i}
  =\inner{\rev{x_a^{\gamma}}}{\bg_i}-\Big\langle\frac{\bw}{\norm{\bw}},\rev{x_a^{\gamma}}\Big\rangle\Big\langle\frac{\bw}{\norm{\bw}},\bg_i\Big\rangle+\inner{\br}{\bg_i},
\]
and \rev{$\inner{x_a^{\gamma}}{\bg_i}\ge\inner{\bz_\Amc}{\bg_i}$ by \eqref{eq:U}, while the radial
factor equals $\inner{\bw/\norm{\bw}}{\xa(\bw)}$ by \eqref{eq:R}};
this is \eqref{eq:adot}. The two bounds follow from Cauchy--Schwarz, since
$\norm{\bg_i}=\rho_i$ and, by Lemma~\ref{lem:split} and Lemma~\ref{lem:cone}(iii),
$\norm{\xa(\bw)}\le\norm{\bz_\Amc}+\norm{\bg(\bw)}\le\RA+G\le R+G$. Finally,
if $\Amc\neq\emptyset$, then by Lemma~\ref{lem:cone}(i),
\[
  \inner{\bz_\Amc}{\bg_i}=\sum_{k\in\Amc}\inner{\bg_k}{\bg_i}
  \ge\mu\rho_i\sum_{k\in\Amc}\rho_k=\mu\rho_i\RA\ge\mu\rho_i\rmin ,
\]
where the last step uses that $\Amc$ contains at least one index.
\end{proof}

The next lemma shows that, as long as the neuron activates at least one signal
patch, its signal activation pattern can change in one direction only.

\begin{lemma}[One-way switching of the signal activation pattern]\label{lem:oneway}
Let $0\le t_a\le t_b\le\Tw$.
\begin{enumerate}[label=\textup{(\alph*)},itemsep=2pt,topsep=2pt]
\item If $i\in\Ip$ and $a_i(t_a)>0$, then $a_i(t)>0$ for all $t\in[t_a,\Tw]$.
\item If $\Amc(t)\neq\emptyset$ for all $t\in[t_a,t_b]$, then for every
$i\in[n]$, $a_i(t_a)\ge0$ implies $a_i(t)\ge0$ for all $t\in[t_a,t_b]$.
\end{enumerate}
In words: a positive signal patch, once activated, stays activated \textup{(a)};
and as long as the neuron activates at least one signal patch, a positive
signal patch cannot be deactivated and a negative signal patch cannot be
activated \textup{(b)}.
\end{lemma}
\begin{proof}
Both parts rest on the following observation. Let
$\varsigma_i:=\mu\rho_i\rmin/(4(R+G))>0$. If $t\le\Tw$, $\Amc(t)\neq\emptyset$
and $\abs{a_i(t)}\le\varsigma_i$, then by \eqref{eq:adot}, \eqref{eq:drivepos}
and $\resid_1\le\mu\rmin/2$,
\begin{equation}\label{eq:adot-pos}
  \dot a_i\ge\mu\rho_i\rmin-\varsigma_i(R+G)-\resid_1\rho_i
  \ge\mu\rho_i\rmin\Big(1-\frac14-\frac12\Big)=\frac{\mu\rho_i\rmin}{4}>0 .
\end{equation}

\emph{(a)} Suppose, for contradiction, that $a_i(t)\le0$ for some $t\in[t_a,\Tw]$,
and let $\tau:=\inf\{t\in[t_a,\Tw]:a_i(t)\le0\}$. By continuity, $a_i(\tau)=0$,
$a_i>0$ on $[t_a,\tau)$, and $\tau>t_a$. Choose $\delta\in(0,\tau-t_a]$ such
that $a_i\le\varsigma_i$ on $[\tau-\delta,\tau]$. For $t\in[\tau-\delta,\tau)$
we have $a_i(t)\in(0,\varsigma_i]$, hence $i\in\Amc(t)$ by \eqref{eq:Apattern}
(recall $i\in\Ip$), so $\Amc(t)\neq\emptyset$ and \eqref{eq:adot-pos} applies.
Integrating over $[\tau-\delta,\tau]$ gives
$a_i(\tau)\ge a_i(\tau-\delta)+\delta\,\mu\rho_i\rmin/4>0$, which contradicts
$a_i(\tau)=0$.

\emph{(b)} Suppose $a_i(t_a)\ge0$ and, for contradiction, that $a_i(t)<0$ for
some $t\in[t_a,t_b]$; let $\tau:=\inf\{t\in[t_a,t_b]:a_i(t)<0\}$. Then
$a_i(\tau)\ge0$ (either $\tau=t_a$, or $a_i\ge0$ on $[t_a,\tau)$ and $a_i$ is
continuous), while there are $t_k\downarrow\tau$ with $a_i(t_k)<0$, so
$a_i(\tau)=0$. Choose $\delta>0$ with $\tau+\delta\le t_b$ and
$\abs{a_i}\le\varsigma_i$ on $[\tau,\tau+\delta]$. On this interval
$\Amc(t)\neq\emptyset$ by hypothesis, so \eqref{eq:adot-pos} applies and
$a_i(t)\ge a_i(\tau)+(t-\tau)\mu\rho_i\rmin/4\ge0$ for all $t\in[\tau,\tau+\delta]$,
which contradicts $a_i(t_k)<0$ for $t_k\in(\tau,\tau+\delta]$.
\end{proof}

Note where the heterogeneity of the signal norms went: by \eqref{eq:drivepos},
the coordinate of a light generator ($\rho_i$ small) is pushed more slowly, but
it also has proportionally less to overcome; the only requirement is
$\resid_1\le\mu\rmin/2$, i.e.\ the residual must not overwhelm the coherence of
the lightest generator with the activated ones.

For the fixed neuron, define the first time at which it activates a positive
signal patch,
\begin{equation}\label{eq:tact}
  \tau^{\mathrm{act}}:=\inf\Big\{t\in[0,\Tw]:\max_{i\in\Ip}a_i(t)>0\Big\}
  \qquad(\inf\emptyset:=+\infty).
\end{equation}
Lemma~\ref{lem:oneway}(a) implies that for every $t\in(\tau^{\mathrm{act}},\Tw]$
some positive signal patch is activated: indeed, there is
$s\in[\tau^{\mathrm{act}},t)$ with $a_i(s)>0$ for some $i\in\Ip$, and then
$a_i(t)>0$. Combining this with Lemma~\ref{lem:pattern}(a),(b) (a filter with
$c>\sin\ths$ activates every positive signal patch; one with $c<-\sin\ths$
activates none), we obtain
\begin{equation}\label{eq:after-tact}
  \Amc(t)\neq\emptyset\ \text{ and }\ c(t)\ge-\sin\ths\quad\text{for }t\in(\tau^{\mathrm{act}},\Tw],
  \qquad
  c(t)\le\sin\ths\quad\text{for }t\in[0,\tau^{\mathrm{act}})\cap[0,\Tw] .
\end{equation}

We now turn the general bound \eqref{eq:cdot} into explicit drift bounds in
each region of the sphere. Set
\[
  \underline c:=\min\Big\{-1+\frac{\zeta_0}{2},\,-2\sin\ths\Big\},\qquad
  \beta_1:=\frac{\kappa}{2}\Rmin\mus,\qquad
  \beta_2:=\frac{\rmin}{3},\qquad
  \beta_0:=\sin\ths\,G+\resid_1 .
\]
Note that $\underline c<-\sin\ths$, that $1+\underline c=\min\{\zeta_0/2,\,1-2\sin\ths\}\ge\kappa$
by $\kappa:=\min\Big\{\frac{\zeta_0}{2},\;1-2\sin\ths,\;1-c^{*2}\Big\}$, and that $c(0)\ge-1+\zeta_0>\underline c$ by Assumption~\ref{asm:init}.

\begin{lemma}[Drift of the cosine in each region]\label{lem:drift}
For all $t\le\Tw$:
\begin{enumerate}[label=\textup{(\roman*)},itemsep=2pt,topsep=2pt]
\item if $c(t)\in[\underline c,-\sin\ths)$, then $\dot c\ge\beta_1$;
\item if $\abs{c(t)}\le\sin\ths$ and $\Amc(t)\neq\emptyset$, then $\dot c\ge\beta_2$;
\item if $c(t)\in(\sin\ths,c^*]$, then $\dot c\ge\beta_1$;
\item if $\Amc(t)=\emptyset$, then $\dot c\ge-\beta_0$, where $\beta_0\le\rmin/24=\beta_2/8$.
\end{enumerate}
Moreover, $c(t)>\underline c$ for all $t\in[0,\Tw]$, and if $c(t_a)\ge c^*$ for
some $t_a\le\Tw$, then $c(t)\ge c^*$ for all $t\in[t_a,\Tw]$.
\end{lemma}
\begin{proof}
All four bounds instantiate \eqref{eq:cdot} with Lemma~\ref{lem:cone}(iii),
using $\resid_1\le\min\{\rmin/48,\,\kappa\Rmin\mus/8\}$ from \eqref{eq:t1} and
$G\le\kappa\Rmin\mus/8$, $G\sin\ths\le\rmin/48$ from Assumption~\ref{asm:snr}.

\emph{(i)} Since $c<-\sin\ths$, Lemma~\ref{lem:pattern}(b) gives $\Amc(t)=\Imn$,
so Lemma~\ref{lem:cone}(iii) gives $s_{\Amc(t)}\ge\mus R_-$ and
$\norm{\bp_{\Amc(t)}}\le R_-\sin\ths$. On $[\underline c,-\sin\ths)$ we have
$1-c^2=(1-c)(1+c)\ge1+\underline c\ge\kappa$ and $\abs{c}\le1$, so
\begin{align*}
  \dot c&\ge\kappa\mus R_--R_-\sin\ths-G-\resid_1\\
        &\ge\kappa\mus R_--\frac{\kappa}{4}\mus R_--\frac{\kappa}{4}\Rmin\mus
        &&\text{(by Assumption~\ref{asm:geometry}(b): $\sin\ths=\mus\tan\ths\le\tfrac\kappa4\mus$)}\\
        &\ge\frac{\kappa}{2}\Rmin\mus=\beta_1 . &&\text{(since $R_-\ge\Rmin$)}
\end{align*}

\emph{(ii)} Here $1-c^2\ge1-\sin^2\ths=\mus^2$ and $\abs{c}\le\sin\ths$, and
Lemma~\ref{lem:cone}(iii) gives $s_{\Amc(t)}\ge\mus R_{\Amc(t)}$ and
$\norm{\bp_{\Amc(t)}}\le R_{\Amc(t)}\sin\ths$. Hence
\[
  \dot c\ge\mus^3R_{\Amc(t)}-\sin\ths\big(R_{\Amc(t)}\sin\ths+G\big)-\resid_1
  =R_{\Amc(t)}\big(\cos^3\ths-\sin^2\ths\big)-\sin\ths\,G-\resid_1 .
\]
Assumption~\ref{asm:geometry}(b) gives $\tan\ths\le\tfrac14$, hence $\ths<\pi/6$
and $\cos^3\ths-\sin^2\ths\ge(\sqrt3/2)^3-\tfrac14>0.399$. Since
$\Amc(t)\neq\emptyset$ we have $R_{\Amc(t)}\ge\rmin$, and
$\sin\ths\,G\le\rmin/48$, $\resid_1\le\rmin/48$; therefore
$\dot c\ge0.399\,\rmin-\rmin/24\ge\rmin/3=\beta_2$.

\emph{(iii)} Since $c>\sin\ths$, Lemma~\ref{lem:pattern}(a) gives $\Amc(t)=\Ip$,
and on $(\sin\ths,c^*]$ we have $1-c^2\ge1-c^{*2}\ge\kappa$. The computation of
\emph{(i)} with $R_+$ in place of $R_-$ gives $\dot c\ge\beta_1$.

\emph{(iv)} If $\Amc(t)=\emptyset$, then $\bz_{\Amc(t)}=0$, so $s_{\Amc(t)}=0$
and $\bp_{\Amc(t)}=0$, and \eqref{eq:cdot} reads $\dot c\ge-\abs{c}G-\resid_1$.
By Lemma~\ref{lem:pattern}(c), $\abs{c}\le\sin\ths$, hence
$\dot c\ge-\sin\ths\,G-\resid_1=-\beta_0$, and
$\beta_0\le\rmin/48+\rmin/48=\rmin/24=\beta_2/8$.

We next show that the cosine never reaches $\underline c$. Suppose, for contradiction,
that $c(t)<\underline c$ for some $t\le\Tw$, and let
$\tau:=\inf\{t\in[0,\Tw]:c(t)<\underline c\}$. Since $c(0)>\underline c$, we have
$\tau>0$, $c(\tau)=\underline c$ and $c\ge\underline c$ on $[0,\tau]$. As
$\underline c<-\sin\ths$, by continuity there is $\delta\in(0,\tau]$ with
$c(t)\in[\underline c,-\sin\ths)$ for all $t\in[\tau-\delta,\tau]$, so
$\dot c\ge\beta_1$ on this interval by \emph{(i)}, and
$c(\tau)\ge c(\tau-\delta)+\beta_1\delta\ge\underline c+\beta_1\delta>\underline c$,
a contradiction.

Finally, we show that the set $\{c\ge c^*\}$ is forward invariant. Suppose $c(t_a)\ge c^*$ and,
for contradiction, $c(t_b)<c^*$ for some $t_b\in(t_a,\Tw]$. Let
$\sigma:=\sup\{t\in[t_a,t_b]:c(t)\ge c^*\}$; then $c(\sigma)=c^*$, $\sigma<t_b$,
and $c<c^*$ on $(\sigma,t_b]$. By continuity there is $\delta\in(0,t_b-\sigma]$
with $c(t)\in(\sin\ths,c^*)$ for all $t\in(\sigma,\sigma+\delta]$, so
$\dot c\ge\beta_1$ on $[\sigma,\sigma+\delta]$ by \emph{(iii)}, and
$c(\sigma+\delta)\ge c(\sigma)+\beta_1\delta>c^*$, contradicting
$c(\sigma+\delta)<c^*$.
\end{proof}

\subsection{Proof of the First Part of Theorem~\ref{thm:main}}\label{app:early-proof}

\begin{proof}[Proof of Theorem~\ref{thm:main}, Part~\ref{it:early}]
We first verify that the choice of $\epsilon$ in \eqref{eq:eps0} provides everything the argument needs. The first condition in \eqref{eq:eps0} is
\eqref{eq:eps1}, and the first two conditions together are \eqref{eq:eps2} with
$\resid=\resid_1$; hence Lemma~\ref{lem:norm} and Corollary~\ref{cor:approx}
apply on $[0,\Tw]$, and \eqref{eq:dyn} holds. The third condition in
\eqref{eq:eps0} is equivalent to $\log\frac{1}{\sqrt h\epsilon}\ge4nP\Xmax t_1$,
i.e.\ to $\Tw\ge t_1$ by $\Tw:=\frac{1}{4nP\Xmax}\log\frac{1}{\sqrt h\,\epsilon}$. Thus the whole argument below takes
place inside the window $[0,\Tw]$ on which \eqref{eq:dyn} is valid.

We now fix one neuron. Let $j\in\Vp$ with
$\max_{i\in\Ip}\inner{\bw_j(0)}{\bs_i}>0$ and use the notation
\eqref{eq:coords}--\eqref{eq:tact}. The hypothesis says $\max_{i\in\Ip}a_i(0)>0$,
i.e.\ $\tau^{\mathrm{act}}=0$, so by \eqref{eq:after-tact} the neuron activates
at least one signal patch at every $t\in(0,\Tw]$. We must show $c(t)\ge c^*$
for all $t\in[t_1,\Tw]$; membership in $\Sp$ then follows from
Lemma~\ref{lem:pattern}(a), since $c^*>\sin\ths$.

The argument tracks $c$ through a potential function that rescales time by the drift available in each region. Let $\varphi:[\underline c,c^*]\to[0,\infty)$ be
the continuous, piecewise linear function with $\varphi(\underline c)=0$ and
\[
  \varphi'(c)=\begin{cases}
    1/\beta_1, & c\in[\underline c,-\sin\ths)\cup(\sin\ths,c^*],\\[2pt]
    1/\beta_2, & c\in[-\sin\ths,\sin\ths] .
  \end{cases}
\]
Thus $\varphi$ is strictly increasing, and since the two outer intervals have
total length at most $2$,
\begin{equation}\label{eq:phi-t1}
  \varphi(c^*)\le\frac{2}{\beta_1}+\frac{2\sin\ths}{\beta_2}
  =\frac{4}{\kappa\Rmin\mus}+\frac{6\sin\ths}{\rmin}=t_1 .
\end{equation}
By Lemma~\ref{lem:drift}, $c(t)>\underline c$ for all $t\le\Tw$, so
$\varphi(c(t))$ is defined whenever $c(t)\le c^*$; as $\varphi$ is Lipschitz
and $c$ is absolutely continuous, $t\mapsto\varphi(c(t))$ is absolutely
continuous on any interval on which $c\le c^*$, and
$\frac{d}{dt}\varphi(c(t))=\varphi'(c(t))\,\dot c(t)$ for almost every $t$ at
which $c(t)\notin\{\pm\sin\ths\}$, while $\frac{d}{dt}\varphi(c(t))=\dot c(t)=0$
for almost every $t$ at which $c(t)\in\{\pm\sin\ths\}$. Lemma~\ref{lem:drift}
now gives the two facts we use, valid for almost every $t\le\Tw$ with
$c(t)<c^*$:
\begin{equation}\label{eq:D1}
  \text{if }\Amc(t)\neq\emptyset,\ \text{ then }\ \frac{d}{dt}\varphi(c(t))\ge1 ,
\end{equation}
because in the outer intervals $\dot c\ge\beta_1$ and $\varphi'=1/\beta_1$
(parts (i),(iii)), in $[-\sin\ths,\sin\ths]$ we have $\dot c\ge\beta_2$ and
$\varphi'=1/\beta_2$ (part (ii)), and the levels $c=\pm\sin\ths$ carry no time
since $\dot c\ge\beta_2>0$ there; and
\begin{equation}\label{eq:D2}
  \text{if }\Amc(t)=\emptyset,\ \text{ then }\ \frac{d}{dt}\varphi(c(t))\ge-\frac18 ,
\end{equation}
because then $\abs{c(t)}\le\sin\ths$ by Lemma~\ref{lem:pattern}(c), so
$\varphi'=1/\beta_2$ and $\frac{d}{dt}\varphi(c(t))\ge-\beta_0/\beta_2\ge-\tfrac18$
(part (iv)).

We can now show that the neuron aligns within time $t_1$. Suppose, for contradiction, that
$c(t)<c^*$ for some $t\in[t_1,\Tw]$. By the forward invariance of $\{c\ge c^*\}$
(Lemma~\ref{lem:drift}), $c(s)<c^*$ for all $s\in[0,t]$. Since the neuron
activates a signal patch at every $s\in(0,t]$, \eqref{eq:D1} applies on $(0,t]$,
and integrating gives
\[
  t\le\varphi(c(t))-\varphi(c(0))\le\varphi(c(t))<\varphi(c^*)\le t_1\le t ,
\]
where we used $\varphi\ge0$, the strict monotonicity of $\varphi$ and
\eqref{eq:phi-t1}. This is a contradiction. Hence $c(t)\ge c^*$ for all
$t\in[t_1,\Tw]$, and $\bw(t)\in\Sp$ on this interval by Lemma~\ref{lem:pattern}(a).

Finally we treat the neurons in $\Vm$. For $j\in\Vm$ we have $\sgn(v_j(0))=-1$ in
\eqref{eq:dyn}. Flipping all labels, $y_i\mapsto-y_i$, exchanges $\Ip$ and
$\Imn$, replaces $\bg_i$ by $-\bg_i$, $\bu_\pm$ by $\bu_\mp$ and hence $\us$ by
$-\us$, and replaces $\xa(\bw)$ by $-\xa(\bw)$ \rev{and $x_a^{\gamma}$ by $-x_a^{\gamma}$}; thus \eqref{eq:dyn} for a neuron
in $\Vm$ is \eqref{eq:dyn} for a neuron in $\Vp$ under the flipped labels.
Definition~\ref{def:model} and Assumptions~\ref{asm:noise}--\ref{asm:snr} are
invariant under the flip (the margin condition of Assumption~\ref{asm:init}
for $\Vm$ becomes the one for $\Vp$), and $\Sp$ becomes $\Sm$. The argument
above therefore applies verbatim and gives $\cossim{\bw_j(t)}{-\us}\ge c^*$
and $\bw_j(t)\in\Sm$ for all $t\in[t_1,\Tw]$ whenever
$\max_{i\in\Imn}\inner{\bw_j(0)}{\bs_i}>0$. This finishes the proof of
Part~\ref{it:early}.
\end{proof}

\subsection{Neurons that Activate No Positive Signal Patch at Initialization}\label{app:early-prop}

The proof above used the hypothesis $\max_{i\in\Ip}\inner{\bw_j(0)}{\bs_i}>0$
only through $\tau^{\mathrm{act}}=0$. The same argument describes an arbitrary
neuron in $\Vp$: it aligns within time $t_1$ after it first activates a
positive signal patch, and before that time it can activate signal patches only
during a bounded amount of time. For a neuron $j\in\Vp$ let
\[
  \mathrm{act}_j(t):=\Leb\big\{s\in[0,t]:\Amc_j(s)\neq\emptyset\big\}
\]
denote the total time in $[0,t]$ during which it activates at least one signal
patch, where $\Amc_j(s)=\Amc(\bw_j(s))$, and let $\tau^{\mathrm{act}}_j$ be its
first activation time \eqref{eq:tact}.

\begin{proposition}\label{prop:general}
Under the hypotheses of Theorem~\ref{thm:main}, every neuron $j\in\Vp$
satisfies the following, with $c_j(t)=\cossim{\bw_j(t)}{\us}$.
\begin{enumerate}[label=\textup{(\alph*)},itemsep=2pt,topsep=2pt]
\item If $\tau^{\mathrm{act}}_j<\Tw$, then $c_j(t)\ge c^*$, and hence
$\bw_j(t)\in\Sp$, for all $t\in[\tau^{\mathrm{act}}_j+t_1,\Tw]$.
\item For all $t\le\min\{\tau^{\mathrm{act}}_j,\Tw\}$,
$\ \mathrm{act}_j(t)\le t_1+t/8$.
\item For all $t\in[t_1,\Tw]$, either $c_j(t)\ge c^*$, or
$\tau^{\mathrm{act}}_j>t-t_1$ and the neuron activates no signal patch during a
subset of $[0,t-t_1]$ of measure at least $\tfrac78(t-t_1)-t_1$.
\end{enumerate}
The symmetric statements hold for $j\in\Vm$, with $\us$ replaced by $-\us$ and
the roles of $\Ip$ and $\Imn$ exchanged.
\end{proposition}
\begin{proof}
Fix $j\in\Vp$, drop the index $j$, and use the notation and the potential
$\varphi$ of Appendix~\ref{app:early-proof}; in particular \eqref{eq:D1} and
\eqref{eq:D2} hold for almost every $t\le\Tw$ with $c(t)<c^*$.

\emph{(a)} Write $\tau=\tau^{\mathrm{act}}$ and suppose, for contradiction,
that $c(t)<c^*$ for some $t\in[\tau+t_1,\Tw]$. By the forward invariance of
$\{c\ge c^*\}$, $c(s)<c^*$ for all $s\in[0,t]$. By \eqref{eq:after-tact} the
neuron activates a signal patch at every $s\in(\tau,t]$, so \eqref{eq:D1} applies
on $(\tau,t]$ and
\[
  t-\tau\le\varphi(c(t))-\varphi(c(\tau))\le\varphi(c(t))<\varphi(c^*)\le t_1\le t-\tau,
\]
a contradiction. Membership in $\Sp$ follows from Lemma~\ref{lem:pattern}(a).

\emph{(b)} Fix $t\le\min\{\tau^{\mathrm{act}},\Tw\}$. By \eqref{eq:after-tact}
and continuity, $c(s)\le\sin\ths<c^*$ for all $s\in[0,t]$, so \eqref{eq:D1} and
\eqref{eq:D2} apply on $[0,t]$. Integrating, and using $\varphi\ge0$ and
$\varphi(\sin\ths)\le\varphi(c^*)\le t_1$,
\[
  t_1\ge\varphi(c(t))-\varphi(c(0))
  \ge\mathrm{act}(t)-\frac18\big(t-\mathrm{act}(t)\big)
  \ge\mathrm{act}(t)-\frac t8 .
\]

\emph{(c)} Let $t\in[t_1,\Tw]$ and suppose $c(t)<c^*$. By \emph{(a)},
$\tau^{\mathrm{act}}>t-t_1$ (otherwise $t\in[\tau^{\mathrm{act}}+t_1,\Tw]$ and
$c(t)\ge c^*$). Applying \emph{(b)} at $t':=t-t_1\le\min\{\tau^{\mathrm{act}},\Tw\}$,
the time in $[0,t']$ during which no signal patch is activated is
$t'-\mathrm{act}(t')\ge t'-t_1-t'/8=\tfrac78t'-t_1$.

The statements for $j\in\Vm$ follow by the symmetry described at the end of
Appendix~\ref{app:early-proof}.
\end{proof}

\section{Proof of Theorem~\ref{thm:main}: Final Convergence}\label{app:final}

Since we have proved the first part of Theorem~\ref{thm:main} in
Appendix~\ref{app:early}, we use it as a fact and prove the second part. The
small-output approximation of Appendix~\ref{app:gf} is no longer available
after time $\Tw$; instead, the argument rests on exact identities for the
gradient flow that hold for all $t\ge0$ once a filter lies in a signal cone.
Appendix~\ref{app:final-aux} collects the auxiliary lemmas: the exact dynamics
of the signal coordinates and the fact that $\Sp,\Sm$ are trapping regions
(Lemma~\ref{lem:trap}), bounds on the filter norms up to time $t_1$
(Lemma~\ref{lem:normt1}), a comparison between the loss weights and the loss
values (Lemma~\ref{lem:chi}), and a lower bound on the gradient norm
(Lemma~\ref{lem:gradlb}). Appendix~\ref{app:final-proof} proves the second
part of Theorem~\ref{thm:main}.

\paragraph{Standing conventions.}
Throughout this appendix the hypotheses of Theorem~\ref{thm:main} hold and
$\widetilde\Vp,\widetilde\Vm$ are as in Part~\ref{it:final}. For $i\in[n]$
let
\begin{equation}\label{eq:lambda}
  \lambda_i(t):=-y_i\nabla_{\hat y}\ell\big(y_i,f(\bX_i;W(t),\bv(t))\big)
  =\begin{cases}
    e^{-y_if(\bX_i;W(t),\bv(t))}, &\text{exponential loss},\\[2pt]
    2/\big(1+e^{y_if(\bX_i;W(t),\bv(t))}\big), &\text{logistic loss},
  \end{cases}
\end{equation}
which is positive in both cases; we call $\lambda_i$ the \emph{loss weight}
of input $i$, and write $\ell_i(t):=\ell(y_i,f(\bX_i;W(t),\bv(t)))$ and
$\Phi_{ij}(t):=\sum_{p=1}^P\sigma(\inner{\bw_j(t)}{\bx_i^{(p)}})$ as in the
proof of Lemma~\ref{lem:balance}. Since $\nabla_{\hat y}\ell(y_i,\cdot)=-y_i\lambda_i$,
the gradient flow \eqref{eq:gf-blocks}--\eqref{eq:wdot} reads, for every
$j\in[h]$ and all $t\ge0$,
\begin{equation}\label{eq:exact}
  \dot v_j=\sum_{i=1}^ny_i\lambda_i\Phi_{ij},
  \qquad
  \dot\bw_j=\sgn(v_j(0))\,\norm{\bw_j}\sum_{i=1}^ny_i\lambda_i
  \rev{\sum_{p=1}^P\gamma_{jip}}\,\bx_i^{(p)} .
\end{equation}
\rev{Here $\gamma_{jip}$ are the gates of the solution (Appendix~\ref{app:gf}); they equal the
indicators $\ind_{\inner{\bw_j}{\bx_i^{(p)}}>0}$ except for patches with
$\inner{\bw_j}{\bx_i^{(p)}}=0$.}
Recall $d_i,\mu_i,\Gamma$ from \eqref{eq:Gamma}, and set $d_\Sigma:=\sum_{i=1}^nd_i$,
$d_{\max}:=\max_id_i$. Finally, let
\begin{equation}\label{eq:LambdaQ}
  \Lambda_\pm(t):=\sum_{i\in\mathcal I_\pm}\rho_i\mu_i\lambda_i(t),
  \qquad
  Q_+(t):=\sum_{j\in\widetilde\Vp}\inner{\us}{\bw_j(t)}^2,
  \qquad
  Q_-(t):=\sum_{j\in\widetilde\Vm}\inner{-\us}{\bw_j(t)}^2 ,
\end{equation}
so that $\Lambda_\pm$ is the loss-weighted signal mass of each class projected
on the axis, and $Q_\pm$ is the squared mass of each aligned group of neurons
along the axis. Throughout, the case of $\widetilde\Vm$ follows from that of
$\widetilde\Vp$ by the label flip described at the end of
Appendix~\ref{app:early-proof}, and we only write the arguments for
$\widetilde\Vp$.

\subsection{Auxiliary Lemmata}\label{app:final-aux}

First, we show that $\Sp$ and $\Sm$ are trapping regions for the exact
dynamics, and that inside them the mass along the axis can only grow.

\begin{lemma}[Exact dynamics in the signal cones]\label{lem:trap}
Let $j\in\Vp$. For every $i\in[n]$ and all $t\ge0$,
\begin{equation}\label{eq:exact-coord}
  \frac{d}{dt}\inner{\bw_j}{\bg_i}\rev{\;\ge\;}\norm{\bw_j}\sum_{k\in\Amc(\bw_j)}\lambda_k\inner{\bg_k}{\bg_i},
  \qquad
  \frac{d}{dt}\inner{\us}{\bw_j}\rev{\;\ge\;}\norm{\bw_j}\sum_{k\in\Amc(\bw_j)}\lambda_k\rho_k\mu_k ,
\end{equation}
\rev{with equality in both relations whenever $\inner{\bw_j}{\bs_k}\neq0$ for every $k$, in
particular whenever $\bw_j\in\Sp$.}
Consequently, if $\bw_j(t_a)\in\Sp$ for some $t_a\ge0$, then $\bw_j(t)\in\Sp$
for all $t\ge t_a$, and on $[t_a,\infty)$,
\begin{equation}\label{eq:qdot}
  \frac{d}{dt}\inner{\us}{\bw_j}=\norm{\bw_j}\,\Lambda_+\ \ge\ 0 .
\end{equation}
The symmetric statements hold for $j\in\Vm$ with $\Sm$, $-\us$ and $\Lambda_-$.
\end{lemma}
\begin{proof}
By \eqref{eq:exact} with $\sgn(v_j(0))=+1$, the signal patch of input $k$
\rev{contributes $\norm{\bw_j}\gamma_{jk1}\,y_k\lambda_k\bs_k=\norm{\bw_j}\gamma_{jk1}\lambda_k\bg_k$
to $\dot\bw_j$, where $\gamma_{jk1}=1$ if $k\in\Amc(\bw_j)$ (see \eqref{eq:Aw}), $\gamma_{jk1}=0$
if $\inner{\bw_j}{\bs_k}<0$, and $\gamma_{jk1}\in[0,1]$ if $\inner{\bw_j}{\bs_k}=0$}; the noise
patches contribute vectors in $\Vsig^{\perp}$ by Assumption~\ref{asm:noise}.
Taking the inner product with $\bg_i\in\Vsig$ and with $\us\in\Vsig$, and using
$\inner{\us}{\bg_k}=\rho_k\mu_k$ \rev{and the fact that $\inner{\us}{\bg_k}>0$ and
$\inner{\bg_k}{\bg_i}>0$ (Lemma~\ref{lem:cone}), so that the terms with
$\inner{\bw_j}{\bs_k}=0$ are nonnegative,} gives \eqref{eq:exact-coord}\rev{, with equality when
no signal patch lies on the boundary}.

Suppose $\bw_j(t_a)\in\Sp$, i.e.\ $\inner{\bw_j(t_a)}{\bg_i}>0$ for all $i$, and,
for contradiction, that $\bw_j(t)\notin\Sp$ for some $t>t_a$. Let
$\tau:=\inf\{t\ge t_a:\min_i\inner{\bw_j(t)}{\bg_i}\le0\}$. By continuity,
$\min_i\inner{\bw_j(\tau)}{\bg_i}=0$, $\tau>t_a$, and $\bw_j(t)\in\Sp$ for
$t\in[t_a,\tau)$. On $[t_a,\tau)$ we have $\Amc(\bw_j)=\Ip$, so by
\eqref{eq:exact-coord} \rev{(with equality, since $\bw_j\in\Sp$)} and Lemma~\ref{lem:cone}(i), for every $i$,
\[
  \frac{d}{dt}\inner{\bw_j}{\bg_i}
  =\norm{\bw_j}\sum_{k\in\Ip}\lambda_k\inner{\bg_k}{\bg_i}
  \ge\norm{\bw_j}\,\mu\rho_i\sum_{k\in\Ip}\lambda_k\rho_k\ >\ 0 ,
\]
since $\norm{\bw_j}>0$ (Lemma~\ref{lem:balance}), $\lambda_k>0$ and
$\Ip\neq\emptyset$. Hence every $\inner{\bw_j}{\bg_i}$ is nondecreasing on
$[t_a,\tau]$, and $\inner{\bw_j(\tau)}{\bg_i}\ge\inner{\bw_j(t_a)}{\bg_i}>0$
for all $i$, contradicting $\min_i\inner{\bw_j(\tau)}{\bg_i}=0$. Thus
$\bw_j(t)\in\Sp$ for all $t\ge t_a$, and \eqref{eq:qdot} is the second identity
in \eqref{eq:exact-coord} with $\Amc(\bw_j)=\Ip$.
\end{proof}

Next we bound the filter norms at time $t_1$ from below and above in terms of
the initialization; the lower bound is what we need, and it does not follow
from Lemma~\ref{lem:norm}.

\begin{lemma}[Filter norms up to time $t_1$]\label{lem:normt1}
For every $j\in[h]$ and all $t\in[0,t_1]$,
\[
  \epsilon^2e^{-4d_\Sigma t}\norm{[W_0]_{:,j}}^2
  \;\le\;\norm{\bw_j(t)}^2\;\le\;
  \epsilon^2e^{4d_\Sigma t}\norm{[W_0]_{:,j}}^2 .
\]
\end{lemma}
\begin{proof}
Since $t_1\le\Tw$ (Part~\ref{it:early}), Lemma~\ref{lem:norm} gives
$\max_i\abs{f(\bX_i;W,\bv)}\le2\epsilon\sqrt hP\Xmax\Wmax^2\le\tfrac12$ on
$[0,t_1]$, so by Lemma~\ref{lem:envelope},
$\lambda_i=\abs{\nabla_{\hat y}\ell(y_i,f(\bX_i;W,\bv))}\le\abs{y_i}+2\abs{f(\bX_i;W,\bv)}\le2$.
From \eqref{eq:exact} and Cauchy--Schwarz, for all $t\in[0,t_1]$,
\[
\begin{aligned}
  \Big|\frac{d}{dt}\norm{\bw_j}^2\Big|=2\abs{\inner{\bw_j}{\dot\bw_j}}
  &\le2\norm{\bw_j}\sum_{i=1}^n\lambda_i\sum_{p=1}^P\abs{\inner{\bw_j}{\bx_i^{(p)}}}\\
  &\le4\norm{\bw_j}^2\sum_{i=1}^n\sum_{p=1}^P\norm{\bx_i^{(p)}}=4d_\Sigma\norm{\bw_j}^2 .
\end{aligned}
\]
Gr\"onwall's inequality in both directions, together with
$\norm{\bw_j(0)}^2=\epsilon^2\norm{[W_0]_{:,j}}^2$, gives the claim.
\end{proof}

The last two lemmas concern the fitting phase. The first compares the loss
weight of an input with its loss value; the second turns this comparison into
a lower bound on the gradient norm.

\begin{lemma}[Loss weights versus loss values]\label{lem:chi}
Let $\overline L:=2n\log(1+e^{1/2})$ and let $\bar\chi$ be as in
Theorem~\ref{thm:main}, i.e.\ $\bar\chi=1$ for the exponential loss and
$\bar\chi=2(1-e^{-\overline L/2})/\overline L$ for the logistic loss. Then for
all $t\ge t_1$, $0<L(W(t),\bv(t))\le\overline L$ and
\[
  \lambda_i(t)\;\ge\;\bar\chi\,\ell_i(t)\qquad\text{for all }i\in[n].
\]
\end{lemma}
\begin{proof}
At time $t_1$ we have $\abs{f(\bX_i;W,\bv)}\le\tfrac12$ (Lemma~\ref{lem:norm},
as $t_1\le\Tw$), hence \rev{$\ell_i(t_1)\le e^{1/2}$ for the exponential loss and
$\ell_i(t_1)\le2\log(1+e^{1/2})$ for the logistic loss; since $e^{1/2}\le2\log(1+e^{1/2})$, in both
cases} $L(W(t_1),\bv(t_1))\le\overline L$. The loss is positive and
nonincreasing along the gradient flow \rev{(Proposition~\ref{prop:existence}(b))}, which gives the first claim for all
$t\ge t_1$. For the exponential loss, $\lambda_i=e^{-y_if(\bX_i;W,\bv)}=\ell_i$
and the second claim holds with $\bar\chi=1$. For the logistic loss, solving
$\ell_i=2\log(1+e^{-y_if(\bX_i;W,\bv)})$ for $e^{-y_if(\bX_i;W,\bv)}$ and
substituting into \eqref{eq:lambda} gives $\lambda_i=2(1-e^{-\ell_i/2})$. The
function $x\mapsto2(1-e^{-x/2})$ is concave and vanishes at $0$, so on
$[0,\overline L]$ it lies above the chord through its endpoints, whose slope is
$2(1-e^{-\overline L/2})/\overline L=\bar\chi$; since
$0<\ell_i(t)\le L(W(t),\bv(t))\le\overline L$, this gives $\lambda_i\ge\bar\chi\ell_i$.
\end{proof}

\begin{lemma}[Lower bound on the gradient norm]\label{lem:gradlb}
Let $t\ge t_1$ be such that $\bw_j(t)\in\Sp$ for all $j\in\widetilde\Vp$ and
$\bw_j(t)\in\Sm$ for all $j\in\widetilde\Vm$\rev{, and such that \eqref{eq:exact} holds at $t$}. Then
\[
  \rev{\norm{\dot W(t)}_F^2}\;\ge\;Q_+(t)\Lambda_+(t)^2+Q_-(t)\Lambda_-(t)^2 .
\]
If moreover $Q_+(t)\ge b_0$ and $Q_-(t)\ge b_0$ for some $b_0>0$, then
\[
  \rev{\norm{\dot W(t)}_F^2}\;\ge\;\tfrac12\,b_0\,(\mus\rmin\bar\chi)^2\,L(W(t),\bv(t))^2 .
\]
\end{lemma}
\begin{proof}
\rev{For $j\in\widetilde\Vp$,
\eqref{eq:qdot} gives $\inner{\us}{\dot\bw_j}=\norm{\bw_j}\Lambda_+$, and
symmetrically $\inner{-\us}{\dot\bw_j}=\norm{\bw_j}\Lambda_-$ for
$j\in\widetilde\Vm$. Keeping only these neurons and only the component of each
velocity along $\pm\us$,}
\begin{align*}
  \rev{\norm{\dot W}_F^2}
  &\ge\sum_{j\in\widetilde\Vp}\inner{\us}{\rev{\dot\bw_j}}^2
   +\sum_{j\in\widetilde\Vm}\inner{-\us}{\rev{\dot\bw_j}}^2\\
  &=\Lambda_+^2\sum_{j\in\widetilde\Vp}\norm{\bw_j}^2+\Lambda_-^2\sum_{j\in\widetilde\Vm}\norm{\bw_j}^2
  \;\ge\;Q_+\Lambda_+^2+Q_-\Lambda_-^2 ,
\end{align*}
where the last step uses $\norm{\bw_j}^2\ge\inner{\pm\us}{\bw_j}^2$. For the
second claim, Lemma~\ref{lem:chi} and $\rho_i\mu_i\ge\rmin\mus$ give
$\Lambda_+\ge\mus\rmin\bar\chi\sum_{i\in\Ip}\ell_i=:\mus\rmin\bar\chi L_+$ and
likewise $\Lambda_-\ge\mus\rmin\bar\chi L_-$ with $L_-:=\sum_{i\in\Imn}\ell_i$;
hence, using $Q_\pm\ge b_0$ and $L_+^2+L_-^2\ge\tfrac12(L_++L_-)^2=\tfrac12L^2$,
\[
  \rev{\norm{\dot W}_F^2}\ge b_0(\mus\rmin\bar\chi)^2\big(L_+^2+L_-^2\big)
  \ge\tfrac12\,b_0\,(\mus\rmin\bar\chi)^2L^2 . \qedhere
\]
\end{proof}

\subsection{Proof of the Second Part of Theorem~\ref{thm:main}}\label{app:final-proof}

\begin{proof}[Proof of Theorem~\ref{thm:main}, Part~\ref{it:final}]
We first show that the aligned neurons never leave the signal cones. By Part~\ref{it:early}, every
$j\in\widetilde\Vp$ satisfies $\cossim{\bw_j(t_1)}{\us}\ge c^*$ and
$\bw_j(t_1)\in\Sp$. Lemma~\ref{lem:trap} with $t_a=t_1$ shows that
$\bw_j(t)\in\Sp$ for all $t\ge t_1$ and that $\inner{\us}{\bw_j(t)}$ is
nondecreasing on $[t_1,\infty)$; it is positive there because
$\inner{\us}{\bw_j(t_1)}\ge c^*\norm{\bw_j(t_1)}>0$. The same holds for
$\widetilde\Vm$ with $\Sm$ and $-\us$. This proves \emph{(a)}. In particular,
$Q_+$ and $Q_-$ are nondecreasing on $[t_1,\infty)$, and the hypothesis of
Lemma~\ref{lem:gradlb} holds for every $t\ge t_1$.

Next we lower bound the growth of the aligned mass $Q_+$. For $t\ge t_1$, by \eqref{eq:qdot} and
$0<\inner{\us}{\bw_j}\le\norm{\bw_j}$,
\[
  \dot Q_+=2\sum_{j\in\widetilde\Vp}\inner{\us}{\bw_j}\,\norm{\bw_j}\,\Lambda_+
  \;\ge\;2\Lambda_+Q_+ ,
\]
hence, writing $I_+(t):=\int_{t_1}^t\Lambda_+(s)\,ds$ for the integrated
loss-weighted signal mass,
\begin{equation}\label{eq:Qgrowth}
  Q_+(t)\;\ge\;Q_+(t_1)\,e^{2I_+(t)},
  \qquad
  Q_+(t_1)\;\ge\;\underline Q_+:=c^{*2}\epsilon^2e^{-4d_\Sigma t_1}\sum_{j\in\widetilde\Vp}\norm{[W_0]_{:,j}}^2 ,
\end{equation}
where the lower bound on $Q_+(t_1)$ uses $\inner{\us}{\bw_j(t_1)}\ge c^*\norm{\bw_j(t_1)}$
and Lemma~\ref{lem:normt1}.

We also need an upper bound on the growth of the total mass of $\Vp$. Let $E_+(t):=\sum_{j\in\Vp}\norm{\bw_j(t)}^2$.
For any $j\in\Vp$ and $t\ge0$, by \eqref{eq:exact},
$\frac{d}{dt}\norm{\bw_j}^2=2\norm{\bw_j}\sum_iy_i\lambda_i\Phi_{ij}$, and
dropping the (nonpositive) terms with $i\in\Imn$ and using
$0\le\Phi_{ij}\le d_i\norm{\bw_j}$ and $d_i\le\Gamma\rho_i\mu_i$,
\[
  \frac{d}{dt}\norm{\bw_j}^2\le2\norm{\bw_j}^2\sum_{i\in\Ip}\lambda_id_i
  \le2\Gamma\Lambda_+\norm{\bw_j}^2 .
\]
Summing over $j\in\Vp$ and integrating from $t_1$, and bounding $E_+(t_1)$ by
Lemma~\ref{lem:normt1},
\begin{equation}\label{eq:Egrowth}
  E_+(t)\;\le\;\overline E_+\,e^{2\Gamma I_+(t)},
  \qquad
  \overline E_+:=\epsilon^2e^{4d_\Sigma t_1}\sum_{j\in\Vp}\norm{[W_0]_{:,j}}^2 .
\end{equation}

The two growth bounds combine into a lower bound on the loss weights of the positive class. For $i\in\Ip$ and $t\ge t_1$, by
\eqref{eq:network} and $v_j=\sgn(v_j(0))\norm{\bw_j}$, the neurons in $\Vm$
contribute nonpositively to $f(\bX_i;W,\bv)$, so
$f(\bX_i;W,\bv)\le\sum_{j\in\Vp}\norm{\bw_j}\Phi_{ij}\le d_iE_+$. For the
exponential loss this gives $\lambda_i=e^{-f(\bX_i;W,\bv)}\ge e^{-d_iE_+}$; for
the logistic loss, $f(\bX_i;W,\bv)\le M$ implies
$\lambda_i=2/(1+e^{f(\bX_i;W,\bv)})\ge2/(1+e^{M})\ge e^{-M}$. In both cases, by
\eqref{eq:Egrowth} and $d_i\le d_{\max}$,
\begin{equation}\label{eq:lamlow}
  \lambda_i(t)\;\ge\;\exp\!\Big(-d_{\max}\overline E_+\,e^{2\Gamma I_+(t)}\Big)
  \qquad\text{for all }i\in\Ip,\ t\ge t_1 .
\end{equation}

We can now bound the time at which the aligned mass reaches the threshold $b_0$. Fix $b_0>0$ and $\epsilon\le1$, and let
$t_2^+:=\inf\{t\ge t_1:Q_+(t)\ge b_0\}$. Since $Q_+$ is nondecreasing,
$Q_+(t)\ge b_0$ for all $t\ge t_2^+$. By \eqref{eq:Qgrowth}, $Q_+(t)\ge b_0$
as soon as $I_+(t)\ge\bar g_+:=\tfrac12\log_+(b_0/\underline Q_+)$, where
$\log_+x:=\max\{0,\log x\}$. To bound the time needed for $I_+$ to reach
$\bar g_+$, note that by \eqref{eq:LambdaQ}, \eqref{eq:lamlow} and
$\sum_{i\in\Ip}\rho_i\mu_i\ge\mus R_+$,
\[
  \dot I_+=\Lambda_+\;\ge\;h(I_+),
  \qquad
  h(g):=\mus R_+\exp\!\Big(-d_{\max}\overline E_+\,e^{2\Gamma g}\Big)>0 ,
\]
and $h$ is decreasing. Let $H(g):=\int_0^g\frac{du}{h(u)}$, which is strictly
increasing. For $t\ge t_1$, $\frac{d}{dt}H(I_+(t))=\dot I_+/h(I_+)\ge1$, so
$H(I_+(t))\ge t-t_1$. Hence if $t-t_1>H(\bar g_+)$, then $H(I_+(t))>H(\bar g_+)$,
so $I_+(t)>\bar g_+$ and $Q_+(t)\ge b_0$. Therefore
\[
  t_2^+\;\le\;t_1+H(\bar g_+)
  =t_1+\int_0^{\bar g_+}\frac{\exp\big(d_{\max}\overline E_+e^{2\Gamma u}\big)}{\mus R_+}\,du
  \;\le\;t_1+\frac{\bar g_+}{\mus R_+}\exp\!\Big(d_{\max}\overline E_+e^{2\Gamma\bar g_+}\Big),
\]
where we bounded the increasing integrand by its value at $\bar g_+$. It
remains to make the two quantities involving $\bar g_+$ explicit. By
\eqref{eq:Qgrowth} and $\epsilon\le1$,
\[
  \bar g_+=\tfrac12\log_+\Big(\frac{b_0e^{4d_\Sigma t_1}}{c^{*2}\sum_{j\in\widetilde\Vp}\norm{[W_0]_{:,j}}^2}\cdot\frac{1}{\epsilon^2}\Big)
  \le\log\frac1\epsilon+C_0^+,
  \qquad
  C_0^+:=\tfrac12\log_+\frac{b_0e^{4d_\Sigma t_1}}{c^{*2}\sum_{j\in\widetilde\Vp}\norm{[W_0]_{:,j}}^2},
\]
and $e^{2\Gamma\bar g_+}=\max\{1,b_0/\underline Q_+\}^{\Gamma}\le(1+b_0/\underline Q_+)^{\Gamma}$,
so that, by \eqref{eq:Egrowth}, \eqref{eq:Qgrowth} and $\epsilon\le1$,
\[
  d_{\max}\overline E_+e^{2\Gamma\bar g_+}
  \le d_{\max}\,\epsilon^2e^{4d_\Sigma t_1}\sum_{j\in\Vp}\norm{[W_0]_{:,j}}^2
  \Big(1+\frac{b_0e^{4d_\Sigma t_1}}{c^{*2}\sum_{j\in\widetilde\Vp}\norm{[W_0]_{:,j}}^2}\Big)^{\Gamma}\epsilon^{-2\Gamma}
  =C_{\mathrm{tr}}^+\,\epsilon^{-2(\Gamma-1)},
\]
with
\begin{equation}\label{eq:Ctr}
\begin{gathered}
  C_{\mathrm{tr}}^{\pm}:=d_{\max}e^{4d_\Sigma t_1}\sum_{j\in\mathcal V_\pm}\norm{[W_0]_{:,j}}^2
  \Big(1+\frac{b_0e^{4d_\Sigma t_1}}{c^{*2}\sum_{j\in\widetilde{\mathcal V}_\pm}\norm{[W_0]_{:,j}}^2}\Big)^{\Gamma},\\
  C_{\mathrm{tr}}:=\max\{C_{\mathrm{tr}}^+,C_{\mathrm{tr}}^-\},
  \qquad
  C_0:=\max\{C_0^+,C_0^-\},
\end{gathered}
\end{equation}
where $C_0^-$ is defined as $C_0^+$ with $\widetilde\Vm$ in place of
$\widetilde\Vp$. The same argument for $\widetilde\Vm$ gives the analogous
bound on $t_2^-:=\inf\{t\ge t_1:Q_-(t)\ge b_0\}$, and with
$t_2:=\max\{t_2^+,t_2^-\}$ and $R_\pm\ge\Rmin$ we obtain
\begin{equation}\label{eq:t2bound}
  t_2\le t_1+\frac{\log(1/\epsilon)+C_0}{\mus\Rmin}\exp\!\Big(C_{\mathrm{tr}}\,\epsilon^{-2(\Gamma-1)}\Big),
  \qquad
  Q_+(t)\ge b_0\ \text{ and }\ Q_-(t)\ge b_0\quad\text{for all }t\ge t_2 .
\end{equation}

It remains to prove the $O(1/t)$ convergence after $t_2$. For $t\ge t_2$, Lemma~\ref{lem:gradlb}
gives $\rev{\norm{\dot W}_F^2}\ge\alpha L^2$ with
$\alpha=\tfrac12b_0(\mus\rmin\bar\chi)^2$. Along the gradient flow
\eqref{eq:gf}, \rev{by Proposition~\ref{prop:existence}(b),} $\dot L=-\rev{\norm{\dot W}_F^2}-\rev{\norm{\dot\bv}^2}\le-\alpha L^2$.
Since $L$ is positive and absolutely continuous,
$\frac{d}{dt}\frac1L=-\frac{\dot L}{L^2}\ge\alpha$, and integrating from $t_2$
to $t$,
\[
  \frac{1}{L(W(t),\bv(t))}\ge\frac{1}{L(W(t_2),\bv(t_2))}+\alpha(t-t_2)
  =\frac{1+\alpha L(W(t_2),\bv(t_2))(t-t_2)}{L(W(t_2),\bv(t_2))} .
\]
Taking reciprocals proves \emph{(b)}; the denominator grows linearly in $t$,
so $L(W(t),\bv(t))=O(1/t)$ and $L(W(t),\bv(t))\to0$. This finishes the proof.
\end{proof}

\begingroup
\section{Early Alignment without Exact Noise--Signal Orthogonality}\label{app:leak}

This appendix shows that the first part of Theorem~\ref{thm:main} does not
require the noise to be exactly orthogonal to the signal subspace. A component
of the noise inside $\Vsig$ acts on the quantities we track in the same way as
the residual of the small-initialization approximation, and it is harmless as
long as it is at most $\resid_1/2$. The second part of
Theorem~\ref{thm:main} does use exact orthogonality, for the reason given at
the end of this appendix.

Throughout this appendix the data follow Definition~\ref{def:model}, the noise
patches $\bxi_i^{(p)}\in\R^D$ are arbitrary, and
Assumption~\ref{asm:noise} is not imposed. The noise field $\bg(\bw)$ and its
size $G=\sup_{\bw\in\Sphere^{D-1}}\norm{\bg(\bw)}$ are defined by the formula
\eqref{eq:gw} as before; $\bg(\bw)$ need no longer be orthogonal to $\Vsig$.
Let $\Pi_{\mathrm{sig}}$ denote the orthogonal projection onto $\Vsig$. For
$\bw\neq0$, let $\mathcal B(\bw)$ be the set of weights
$b=(b_{ip})_{i\in[n],\,2\le p\le P}\in[0,1]^{n(P-1)}$ such that $b_{ip}=1$ if
$\inner{\bw}{\bxi_i^{(p)}}>0$ and $b_{ip}=0$ if $\inner{\bw}{\bxi_i^{(p)}}<0$,
and let
\[
  \Gpar:=\sup_{\bw\neq0}\ \sup_{b\in\mathcal B(\bw)}\
  \Big\|\Pi_{\mathrm{sig}}\sum_{i=1}^n\sum_{p=2}^Pb_{ip}\,y_i\,\bxi_i^{(p)}\Big\|
\]
be the largest norm of the component in $\Vsig$ of a signed sum of activated
noise patches, a patch on the boundary of activation being counted with an
arbitrary weight in $[0,1]$. Under Assumption~\ref{asm:noise}, $\Gpar=0$, and
in general $\Gpar\le\sum_{i}\sum_{p\ge2}\norm{\Pi_{\mathrm{sig}}\bxi_i^{(p)}}$.

\begin{proposition}[Early alignment without exact orthogonality]\label{prop:leak}
Let the data follow Definition~\ref{def:model} with arbitrary noise patches.
Suppose that Assumptions~\ref{asm:init}, \ref{asm:geometry}
and~\ref{asm:snr} hold, that
\[
  \Gpar\;\le\;\frac{\resid_1}{2}
\]
with $\resid_1$ from \eqref{eq:t1}, and that $\epsilon$ satisfies
\eqref{eq:eps0} with $\resid_1$ replaced by $\resid_1/2$ in the second term.
Then every solution to the gradient flow \eqref{eq:gf} starting from the
initialization \eqref{eq:init} satisfies the conclusions of
Theorem~\ref{thm:main}, Part~1, and of
Proposition~\ref{prop:general}, with the same $t_1$ and the same $\Tw$.
\end{proposition}
\begin{proof}
The results of Appendix~\ref{app:gf} use no property of the data beyond
$\norm{\bx_i^{(p)}}\le\Xmax$. Hence Corollary~\ref{cor:approx} with
$\resid=\resid_1/2$ gives \eqref{eq:dyn} with $\norm{\br_j(t)}\le\resid_1/2$
for all $t\le\Tw$, and $\Tw\ge t_1$ as before. Fix a neuron in $\Vp$ and use
the notation of Appendix~\ref{app:early}. We split the gated activation field
into its signal and noise parts,
\[
  x_a^{\gamma}=\bz^{\gamma}+\bm{\nu}^{\gamma},
  \qquad
  \bz^{\gamma}:=\sum_{i=1}^n\gamma_{i1}\,\bg_i,
  \qquad
  \bm{\nu}^{\gamma}:=\sum_{i=1}^n\sum_{p=2}^P\gamma_{ip}\,y_i\,\bxi_i^{(p)},
\]
so that $\norm{\Pi_{\mathrm{sig}}\bm{\nu}^{\gamma}}\le\Gpar$ by the definition
of $\Gpar$. The identity \eqref{eq:R} holds as before, because it only uses
that the patches on the boundary are orthogonal to $\bw$, and
$\xa(\bw)=\bz_{\Amc(t)}+\bg(\bw)$ with $\norm{\bg(\bw)}\le G$. Since $\us$ and
$\bg_k$ belong to $\Vsig$, and $\inner{\us}{\bg_i}>0$ and
$\inner{\bg_i}{\bg_k}>0$ for all $i,k$ by Lemma~\ref{lem:cone}, the
inequalities \eqref{eq:U} are replaced by
\[
  \inner{\us}{x_a^{\gamma}}
  =\inner{\us}{\bz^{\gamma}}+\inner{\us}{\Pi_{\mathrm{sig}}\bm{\nu}^{\gamma}}
  \ \ge\ s_{\Amc(t)}-\Gpar,
  \qquad
  \inner{\bg_k}{x_a^{\gamma}}\ \ge\ \inner{\bg_k}{\bz_{\Amc(t)}}-\rho_k\,\Gpar .
\]
Repeating the proof of Lemma~\ref{lem:cdot} with the first inequality, and
writing $\Amc=\Amc(t)$,
\[
  \dot c\ \ge\ s_\Amc-\Gpar
  -c\,\Big(s_\Amc c+\Big\langle\frac{\bw}{\norm{\bw}},\bp_\Amc\Big\rangle
  +\Big\langle\frac{\bw}{\norm{\bw}},\bg(\bw)\Big\rangle\Big)-\frac{\resid_1}{2}
  \ \ge\ s_\Amc\big(1-c^2\big)-\abs{c}\big(\norm{\bp_\Amc}+G\big)-\resid_1 ,
\]
which is \eqref{eq:cdot}. Repeating the proof of Lemma~\ref{lem:coord} with
the second inequality,
\[
  \dot a_i\ \ge\ \inner{\bz_\Amc}{\bg_i}
  -a_i\,\Big\langle\frac{\bw}{\norm{\bw}},\xa(\bw)\Big\rangle
  -\rho_i\Big(\Gpar+\frac{\resid_1}{2}\Big)
  \ \ge\ \inner{\bz_\Amc}{\bg_i}
  -a_i\,\Big\langle\frac{\bw}{\norm{\bw}},\xa(\bw)\Big\rangle-\resid_1\rho_i,
\]
together with
$\abs{\inner{\bw/\norm{\bw}}{\xa(\bw)}}\le\norm{\bz_\Amc}+\norm{\bg(\bw)}\le R+G$;
this is the lower bound that \eqref{eq:adot} provides, and \eqref{eq:drivepos}
involves the signal patches only. Lemmas~\ref{lem:oneway}
and~\ref{lem:drift}, the proof of Theorem~\ref{thm:main},
Part~1, and the proof of Proposition~\ref{prop:general} use the
data only through these bounds, Lemmas~\ref{lem:cone} and~\ref{lem:pattern},
Assumption~\ref{asm:snr} for $G$, and the continuity of $c$ and of the $a_i$,
none of which involves the position of the noise relative to $\Vsig$. They
therefore hold without change. The neurons in $\Vm$ are treated by the label
flip of Appendix~\ref{app:early-proof}.
\end{proof}

When the noise is orthogonal to $\Vsig$, $\Gpar=0$ and
Proposition~\ref{prop:leak} is the first part of Theorem~\ref{thm:main}, up to
the factor $2$ in the second condition on $\epsilon$. Under
Assumption~\ref{asm:geometry}(b), $\mu\ge1/24$, so
$\resid_1=\min\{\rmin/48,\ \kappa\Rmin\mus/8\}$: the component of the noise in
$\Vsig$ is compared with the mass of a single signal patch, without the factor
$\sin\ths$ that appears in the second condition of Assumption~\ref{asm:snr}.
The reason is that the part of the noise orthogonal to $\Vsig$ acts on $c$
only through the radial term, which carries the factor $\abs{c}\le\sin\ths$
inside the band, whereas the part inside $\Vsig$ acts along $\us$ directly.
Like Assumption~\ref{asm:snr}, the condition $\Gpar\le\resid_1/2$ is
conservative: for the isotropic noise of Table~\ref{tab:oat}, $\Gpar$ is at
least four times $\resid_1/2$, and alignment is unaffected.

The second part of Theorem~\ref{thm:main} rests on Lemma~\ref{lem:trap}, where
the noise drops out of the derivative of $\inner{\bw_j}{\bg_i}$ exactly.
Without Assumption~\ref{asm:noise}, \eqref{eq:exact} gives instead, for
$j\in\Vp$ and $\bw_j\in\Sp$,
\[
\begin{aligned}
  \frac{d}{dt}\inner{\bw_j}{\bg_i}
  &=\norm{\bw_j}\Big[\sum_{k\in\Ip}\lambda_k\inner{\bg_k}{\bg_i}
  +\sum_{k=1}^ny_k\lambda_k\sum_{p=2}^P\gamma_{jkp}\,\inner{\bxi_k^{(p)}}{\bg_i}\Big]\\
  &\ge\norm{\bw_j}\,\rho_i\Big[\mu\sum_{k\in\Ip}\lambda_k\rho_k
  -\sum_{k=1}^n\lambda_k\sum_{p=2}^P\norm{\Pi_{\mathrm{sig}}\bxi_k^{(p)}}\Big].
\end{aligned}
\]
The signal term carries the loss weights of the positive inputs only, and the
noise term those of all inputs. During the early phase all loss weights are
close to one, and the comparison is the one made in
Proposition~\ref{prop:leak}. Afterwards the loss weights of the two classes
evolve separately, and keeping the bracket positive requires a bound on their
ratio across classes, which we do not have; the same lack of control is behind
the factor $\exp(C_{\mathrm{tr}}\,\epsilon^{-2(\Gamma-1)})$ in the bound
\eqref{eq:t2bound} on $t_2$. Extending the second part of
Theorem~\ref{thm:main} to noise that is not orthogonal to the signal subspace
is left open.

\section{Solutions of the Gradient Flow}\label{app:solutions}

This appendix makes precise the notion of solution used throughout the paper.
Appendix~\ref{app:sol-def} gives the definition and relates it to the Clarke
differential inclusion. Appendix~\ref{app:sol-exist} proves that solutions
exist for all times and that the loss decreases along them.
Appendix~\ref{app:sol-minnorm} shows that, at almost every time, the velocity
of a solution is determined by the current parameters.
Appendix~\ref{app:sol-counter} shows that the narrower notion in which the
derivative of the ReLU at zero is given a fixed value is not adequate under
our assumptions. Except for the example of Appendix~\ref{app:sol-counter},
nothing here depends on the data model.

We write $\Theta=(W,\bv)\in\R^{D\times h}\times\R^h$ for the parameters, and,
as functions of $\Theta$,
\[
  u_{jip}:=\inner{\bw_j}{\bx_i^{(p)}},\qquad
  \Phi_{ij}:=\sum_{p=1}^P\sigma(u_{jip}),\qquad
  \ell_i':=\nabla_{\hat y}\ell\big(y_i,f(\bX_i;W,\bv)\big),
\]
for the pre-activations, the pooled responses and the derivatives of the
loss, so that $f(\bX_i;W,\bv)=\sum_jv_j\Phi_{ij}$ and $\ell_i'=-y_i\lambda_i$
with the loss weights $\lambda_i>0$ of \eqref{eq:lambda}. We assume without
loss of generality that every patch is nonzero; a zero patch contributes to
neither the output nor the dynamics.

\subsection{Definition}\label{app:sol-def}

At a parameter $\Theta$ for which no pre-activation vanishes, the loss is
continuously differentiable, and its gradient is given by the chain rule with
$\sigma'(u_{jip})=\ind_{u_{jip}>0}$. Where some pre-activation vanishes the
loss is in general not differentiable, and we let the corresponding factor
take any value between the two one-sided derivatives of $\sigma$.

\begin{definition}[Solution of the gradient flow]\label{def:solution}
A family of numbers $\gamma=(\gamma_{jip})\in[0,1]^{h\times n\times P}$ is
\emph{admissible} at $\Theta$ if $\gamma_{jip}=1$ whenever $u_{jip}>0$ and
$\gamma_{jip}=0$ whenever $u_{jip}<0$; we call $\gamma_{jip}$ the \emph{gate}
of patch $(i,p)$ for filter $j$. Let $\mathcal G(\Theta)$ be the set of all
vectors $\big((\bm{q}_j)_{j\in[h]},(r_j)_{j\in[h]}\big)$ of the form
\[
  \bm{q}_j=v_j\sum_{i=1}^n\ell_i'\sum_{p=1}^P\gamma_{jip}\,\bx_i^{(p)},
  \qquad
  r_j=\sum_{i=1}^n\ell_i'\,\Phi_{ij},
  \qquad\gamma\ \text{admissible at }\Theta .
\]
A \emph{solution} of the gradient flow \eqref{eq:gf} with initial condition
$\Theta_0$ is a map $\Theta=(W,\bv):[0,\infty)\to\R^{D\times h}\times\R^h$,
absolutely continuous on every compact interval, such that $\Theta(0)=\Theta_0$
and $\dot\Theta(t)\in-\mathcal G(\Theta(t))$ for almost every $t$. Explicitly,
for almost every $t$ there are gates $\gamma_{jip}(t)$, admissible at
$\Theta(t)$, with which \eqref{eq:gf-blocks} holds.
\end{definition}

No regularity of $t\mapsto\gamma(t)$ is required. Where no pre-activation
vanishes, $\mathcal G(\Theta)=\{\nabla L(\Theta)\}$ and the inclusion is the
equation \eqref{eq:gf}. An absolutely continuous trajectory that satisfies
\eqref{eq:gf} almost everywhere with a fixed convention
$\sigma'(0)=s\in[0,1]$ is a solution, with all gates on the boundary equal to
$s$. The next lemma shows that the solutions of the Clarke differential
inclusion, the notion of gradient flow commonly adopted for ReLU networks
\citep{lyu2020gradient,ji2020directional}, are solutions as well. We recall
that the Clarke subdifferential of a locally Lipschitz function $F$ at $x$ is
\[
  \partial F(x)=\operatorname{conv}\Big\{\lim_{k\to\infty}\nabla F(x_k):\
  x_k\to x,\ x_k\in\Omega\Big\},
\]
where $\Omega$ is any set of full measure on which $F$ is differentiable, and
that this set does not depend on the choice of $\Omega$
\citep[Theorem~2.5.1]{clarke1983optimization}.

\begin{lemma}[Clarke subdifferential of the loss]\label{lem:clarke}
For every $\Theta$, the set $\mathcal G(\Theta)$ is convex and compact, and
$\partial L(\Theta)\subseteq\mathcal G(\Theta)$. Consequently, every
absolutely continuous solution of $\dot\Theta\in-\partial L(\Theta)$ is a
solution in the sense of Definition~\ref{def:solution}.
\end{lemma}
\begin{proof}
For fixed $\Theta$, the vector in the definition of $\mathcal G(\Theta)$ is an
affine function of $\gamma$, and the admissible families form a product of
intervals, each equal to $\{0\}$, $\{1\}$ or $[0,1]$. Hence
$\mathcal G(\Theta)$ is the image of a convex compact set under an affine map,
and is convex and compact. Let $\Omega$ be the set of parameters at which no
pre-activation vanishes. Its complement is a finite union of hyperplanes,
because every patch is nonzero, so $\Omega$ has full measure, and on $\Omega$
the loss is continuously differentiable with $\nabla L(\Theta)$ equal to the
vector of $\mathcal G(\Theta)$ with gates $\gamma_{jip}=\ind_{u_{jip}>0}$. Let
$\Theta_k\to\Theta$ with $\Theta_k\in\Omega$ be such that
$\nabla L(\Theta_k)$ converges. Passing to a subsequence, the gates
$\ind_{u_{jip}(\Theta_k)>0}$ do not depend on $k$; call them
$\bar\gamma_{jip}\in\{0,1\}$. If $u_{jip}(\Theta)>0$ then
$u_{jip}(\Theta_k)>0$ for large $k$, so $\bar\gamma_{jip}=1$, and likewise
$\bar\gamma_{jip}=0$ if $u_{jip}(\Theta)<0$; thus $\bar\gamma$ is admissible
at $\Theta$. Since $\ell_i'$, $\Phi_{ij}$ and $v_j$ are continuous in the
parameters, $\lim_k\nabla L(\Theta_k)$ is the vector of $\mathcal G(\Theta)$
with gates $\bar\gamma$. Therefore all the limits in the formula for
$\partial L(\Theta)$ belong to $\mathcal G(\Theta)$, and so does their convex
hull.
\end{proof}

\subsection{Existence and the Energy Identity}\label{app:sol-exist}

\begin{proposition}[Energy identity and global existence]\label{prop:existence}

\begin{enumerate}[label=\textup{(\alph*)},itemsep=2pt,topsep=2pt]
\item For every initial condition $\Theta_0$, the inclusion
$\dot\Theta\in-\partial L(\Theta)$ has an absolutely continuous solution on
$[0,\infty)$ with $\Theta(0)=\Theta_0$. In particular the gradient flow
\eqref{eq:gf} has a solution in the sense of Definition~\ref{def:solution}.
\item Along every solution in the sense of Definition~\ref{def:solution},
$t\mapsto L(\Theta(t))$ is absolutely continuous on compact intervals and
\[
  \frac{d}{dt}L(\Theta(t))=-\norm{\dot\Theta(t)}^2
  =-\norm{\dot W(t)}_F^2-\norm{\dot\bv(t)}^2
  \qquad\text{for almost every }t .
\]
In particular the loss is nonincreasing, and
$\norm{\Theta(t)-\Theta(s)}\le\sqrt{(t-s)\,L(\Theta_0)}$ for all $0\le s\le t$.
\end{enumerate}
\end{proposition}
\begin{proof}
We first prove \emph{(b)}; the argument applies verbatim to a solution defined
on a bounded interval. Fix a solution. Each $u_{jip}(t):=u_{jip}(\Theta(t))$
is absolutely continuous. We claim that for almost every $t$, for every
$(j,i,p)$, either $u_{jip}(t)\neq0$ or $\dot u_{jip}(t)=0$. Indeed, the
isolated zeros of $u_{jip}$ form a countable set, and at a zero that is a
limit of other zeros and at which $u_{jip}$ is differentiable, the difference
quotients along these zeros vanish, so the derivative is zero. Let $t$ be a
time at which this alternative holds, $\Theta$ is differentiable and
$\dot\Theta(t)\in-\mathcal G(\Theta(t))$ with gates $\gamma_{jip}(t)$. Then
$s\mapsto\sigma(u_{jip}(s))$ is differentiable at $t$ with derivative
$\gamma_{jip}(t)\,\dot u_{jip}(t)$: if $u_{jip}(t)\neq0$ this is the chain
rule, the gate being $\sigma'(u_{jip}(t))$, and if
$u_{jip}(t)=\dot u_{jip}(t)=0$ then
$\abs{\sigma(u_{jip}(s))}\le\abs{u_{jip}(s)}=o(\abs{s-t})$, so both sides
vanish. Consequently, at such $t$,
\[
  \frac{d}{dt}f(\bX_i;W,\bv)
  =\sum_{j=1}^h\dot v_j\,\Phi_{ij}
  +\sum_{j=1}^hv_j\sum_{p=1}^P\gamma_{jip}\,\inner{\dot\bw_j}{\bx_i^{(p)}} ,
\]
and, multiplying by $\ell_i'$, summing over $i$ and using
\eqref{eq:gf-blocks},
\[
  \frac{d}{dt}L
  =\sum_{j=1}^h\dot v_j\sum_{i=1}^n\ell_i'\,\Phi_{ij}
  +\sum_{j=1}^h\Big\langle\dot\bw_j,\ v_j\sum_{i=1}^n\ell_i'\sum_{p=1}^P\gamma_{jip}\,\bx_i^{(p)}\Big\rangle
  =-\sum_{j=1}^h\dot v_j^{\,2}-\sum_{j=1}^h\norm{\dot\bw_j}^2 .
\]
The function $t\mapsto L(\Theta(t))$ is absolutely continuous on compact
intervals because $L$ is locally Lipschitz and $\Theta$ is absolutely
continuous, so it is the integral of its derivative. Since $L\ge0$, we get
$\int_0^{\infty}\norm{\dot\Theta}^2\le L(\Theta_0)$, and the last claim
follows from the Cauchy--Schwarz inequality,
$\norm{\Theta(t)-\Theta(s)}\le\int_s^t\norm{\dot\Theta}
\le\sqrt{t-s}\,\big(\int_s^t\norm{\dot\Theta}^2\big)^{1/2}$.

We turn to \emph{(a)}. The loss is locally Lipschitz, so $\partial L$ has
nonempty, convex and compact values and is upper semicontinuous
\citep[Section~2.1]{clarke1983optimization}. For such a right-hand side, the
inclusion $\dot\Theta\in-\partial L(\Theta)$ has, for every initial condition,
an absolutely continuous solution on some interval $[0,\delta]$ with
$\delta>0$ \citep[Chapter~2]{aubin1984differential}; see also
\citet[\S7]{filippov1988differential}. Let $\Theta$ be a solution defined on a
maximal interval $[0,T_{\max})$, and suppose that $T_{\max}<\infty$. By
Lemma~\ref{lem:clarke}, $\Theta$ satisfies $\dot\Theta\in-\mathcal G(\Theta)$
on $[0,T_{\max})$, so the bound of \emph{(b)} gives
$\norm{\Theta(t)-\Theta(s)}\le\sqrt{(t-s)L(\Theta_0)}$ for
$s\le t<T_{\max}$. Hence $\Theta(t)$ converges as $t\to T_{\max}$, and
concatenating $\Theta$ with a solution started from this limit gives a
solution on a larger interval, which contradicts maximality. Therefore
$T_{\max}=\infty$.
\end{proof}

For solutions of the Clarke inclusion, part \emph{(b)} is known: the loss is
definable in an o-minimal structure, hence admits a chain rule along
absolutely continuous arcs \citep[Theorem~5.8]{davis2020stochastic}, from
which the identity follows
\citep[Lemma~5.2]{davis2020stochastic}; see also
\citet[Lemma~B.9]{ji2020directional}. We give a direct proof because
Definition~\ref{def:solution} is slightly more general than the Clarke
inclusion and the argument is elementary.

\subsection{The Velocity is Determined by the Parameters}\label{app:sol-minnorm}

Since the gates of the patches on the boundary are not prescribed, one may ask
whether the inclusion leaves the motion undetermined. It does not: at almost
every time, the velocity of a solution is a function of the current
parameters. For a filter $j$ and a parameter $\Theta$, let
\[
  B_j:=\big\{(i,p):u_{jip}=0\big\},
  \qquad
  \bm{d}_j:=-\sum_{i=1}^n\ell_i'\sum_{p:\,u_{jip}>0}\bx_i^{(p)}
  =\sum_{i=1}^ny_i\lambda_i\sum_{p:\,u_{jip}>0}\bx_i^{(p)},
\]
denote the set of patches on the boundary and the drive exerted by the
strictly activated patches, and let $\Pi_j$ be the orthogonal projection of
$\R^D$ onto $\operatorname{span}\{\bx_i^{(p)}:(i,p)\in B_j\}$.

\begin{proposition}[Minimal-norm selection]\label{prop:minnorm}
Let $\Theta$ be a solution in the sense of Definition~\ref{def:solution}. For
almost every $t$ and every $j\in[h]$, with $B_j$, $\bm{d}_j$ and $\Pi_j$
evaluated at $\Theta(t)$,
\[
  \dot\bw_j(t)=v_j(t)\,(I-\Pi_j)\,\bm{d}_j,
  \qquad
  \dot v_j(t)=-\sum_{i=1}^n\ell_i'\,\Phi_{ij},
\]
and $-\dot\Theta(t)$ is the unique element of minimal norm of
$\mathcal G(\Theta(t))$. If $\Theta$ solves
$\dot\Theta\in-\partial L(\Theta)$, then $-\dot\Theta(t)$ is also the element
of minimal norm of $\partial L(\Theta(t))$.
\end{proposition}
\begin{proof}
Let $t$ be a time at which $\Theta$ is differentiable,
$\dot\Theta(t)\in-\mathcal G(\Theta(t))$ with gates $\gamma_{jip}(t)$, and
$\dot u_{jip}(t)=0$ for every $(j,i,p)$ with $u_{jip}(t)=0$; almost every $t$
has these properties by the proof of Proposition~\ref{prop:existence}. For
$(i,p)\in B_j$ we have
$0=\dot u_{jip}(t)=\inner{\dot\bw_j(t)}{\bx_i^{(p)}}$, hence
$\Pi_j\dot\bw_j(t)=0$. On the other hand, by \eqref{eq:gf-blocks},
\[
  \dot\bw_j(t)=v_j\big(\bm{d}_j+\bm{b}_j\big),
  \qquad
  \bm{b}_j:=-\sum_{(i,p)\in B_j}\gamma_{jip}(t)\,\ell_i'\,\bx_i^{(p)}
  \in\operatorname{range}\Pi_j ,
\]
because the gates of the strictly activated patches equal one and those of
the strictly inactive patches vanish. Applying $I-\Pi_j$ to both sides gives
$\dot\bw_j(t)=v_j(I-\Pi_j)\bm{d}_j$. The formula for $\dot v_j$ is part of
\eqref{eq:gf-blocks} and does not involve the gates.

Let now $(\bm{q},r)\in\mathcal G(\Theta(t))$ be arbitrary. Its component $r$
does not depend on the gates, so it equals $-\dot\bv(t)$, and by the same
computation $\bm{q}_j=-v_j(\bm{d}_j+\bm{b})$ for some
$\bm{b}\in\operatorname{range}\Pi_j$. By the Pythagorean theorem,
\[
  \norm{\bm{q}_j}^2
  =v_j^2\,\norm{(I-\Pi_j)\bm{d}_j}^2+v_j^2\,\norm{\Pi_j\bm{d}_j+\bm{b}}^2
  \ \ge\ \norm{\dot\bw_j(t)}^2,
\]
with equality if and only if $v_j(\Pi_j\bm{d}_j+\bm{b})=0$, that is, if and
only if $\bm{q}_j=-\dot\bw_j(t)$. Hence $-\dot\Theta(t)$ is the unique element
of minimal norm of $\mathcal G(\Theta(t))$. If $\Theta$ solves the Clarke
inclusion, then $-\dot\Theta(t)\in\partial L(\Theta(t))\subseteq\mathcal G(\Theta(t))$
by Lemma~\ref{lem:clarke}, so it is also the element of minimal norm of the
smaller set.
\end{proof}

For solutions of the Clarke inclusion, the fact that the velocity is the
subgradient of minimal norm is known in greater generality; see
\citet[Lemma~5.2]{davis2020stochastic} for functions that admit a chain rule
and \citet[Lemma~B.9]{ji2020directional} for the networks considered there.
Proposition~\ref{prop:minnorm} adds the explicit form of the velocity for
the network \eqref{eq:network}: a filter moves as if driven by its strictly
activated patches, with the component along the patches on its activation
boundary removed, so that these patches stay on the boundary for as long as
both one-sided dynamics push toward it. The gates are then determined by
$\sum_{(i,p)\in B_j}\gamma_{jip}\,y_i\lambda_i\,\bx_i^{(p)}=-\Pi_j\bm{d}_j$,
uniquely when the patches on the boundary are linearly independent; for a
single boundary patch $\bx$ of input $i$,
\[
  \gamma=-\frac{y_i\,\inner{\bx}{\bm{d}_j}}{\lambda_i\,\norm{\bx}^2}\in[0,1].
\]
The value of a gate on the boundary is thus an outcome of the dynamics and
changes with time, which is why it cannot be fixed in advance.
Proposition~\ref{prop:minnorm} determines the velocity given the parameters;
it does not assert that the solution with a given initial condition is unique,
and we do not need this, since our results hold for every solution.

\subsection{A Fixed Value of \texorpdfstring{$\sigma'(0)$}{sigma'(0)} is not Sufficient}\label{app:sol-counter}

The submitted version of this paper fixed $\sigma'(0)=0$ and considered
absolutely continuous trajectories satisfying \eqref{eq:gf} almost everywhere.
The following example, which satisfies all our assumptions, shows that such a
trajectory need not exist beyond a finite time. The mechanism is a noise patch
of a negative input that attracts a filter of $\Vp$ while it is inactive,
through its positive correlation with an activated noise patch of a positive
input, and repels it once it is active.

\begin{proposition}[Non-existence under a fixed convention]\label{prop:counterexample}
Let $D=3$, $n=2$, $P=2$, $h=1$, and let $\be_1,\be_2,\be_3$ be the canonical
basis of $\R^3$. Consider the data
\[
  y_1=+1,\ \ \bs_1=\be_1,\ \ \bxi_1^{(2)}=r_1\,\be_2;
  \qquad
  y_2=-1,\ \ \bs_2=-\be_1,\ \ \bxi_2^{(2)}=r_2\big(\cos\psi\,\be_2+\sin\psi\,\be_3\big),
\]
with $r_1=0.02$, $r_2=0.04$ and $\psi=\pi/3$, and the initialization
\eqref{eq:init} with $W_0=(1,1,-1)^\top$, $v(0)=\norm{\bw(0)}$ and any
$\epsilon>0$. Then Definition~\ref{def:model} and
Assumptions~\ref{asm:noise}--\ref{asm:snr} hold with $\ths=0$, $\us=\be_1$,
$\zeta_0=1$, $c^*=1/\sqrt2$ and $\kappa=1/2$, the neuron satisfies the
hypothesis of Theorem~\ref{thm:main}, Part~1, and $t_1=8$.
Nevertheless, for both the exponential and the logistic loss, there is a time
$t_0<\infty$ such that, for every $\eta>0$, no absolutely continuous
trajectory on $[0,t_0+\eta]$ starting from this initialization satisfies
\eqref{eq:gf} almost everywhere with $\sigma'(0)=0$.
\end{proposition}
\begin{proof}
We first check the assumptions. The class axes are $\bu_+=\be_1$ and
$\bu_-=-\be_1$, with $\alpha=0$ and $\nu_0=-1<0$, so $\beta_0=\pi$, $\ths=0$,
$\us=\be_1$, $\mus=\mu=1$ and $\rho_1=\rho_2=\Rmin=1$. Both noise patches are
orthogonal to $\be_1$, which is Assumption~\ref{asm:noise}. Since
$\cossim{\bw(0)}{\us}=1/\sqrt3\ge0$, Assumption~\ref{asm:init} holds with
$\zeta_0=1$, and with $c^*=1/\sqrt2$ we get $\kappa=1/2$ and
$\tan\ths=0\le\kappa/4$. The noise field takes its values in
$\{0,\bxi_1^{(2)},-\bxi_2^{(2)},\bxi_1^{(2)}-\bxi_2^{(2)}\}$, and
$\norm{\bxi_1^{(2)}-\bxi_2^{(2)}}^2=r_1^2+r_2^2-2r_1r_2\cos\psi=0.0012$, so
$G=0.04\le\kappa\Rmin\mus/8=1/16$ and $G\sin\ths=0$. Finally
$\inner{\bw(0)}{\bs_1}=\epsilon>0$ and $t_1=4/(\kappa\Rmin\mus)=8$.

Suppose that a trajectory with the stated properties exists on $[0,T']$. It
is a solution in the sense of Definition~\ref{def:solution} on this interval,
so $v=\norm{\bw}>0$ by Lemma~\ref{lem:balance}. Write
$\bw=(w_1,w_2,w_3)$, let $\omega(t):=\inner{\bw(t)}{\bxi_2^{(2)}}$, and let
$\mathcal O:=\{\bw:w_1>0,\ w_2>0\}$. For $\bw\in\mathcal O$ the patches
$\bs_1$ and $\bxi_1^{(2)}$ are active and $\bs_2$ is inactive, so the outputs
are $f(\bX_1)=v\,(w_1+r_1w_2)\ge0$ and $f(\bX_2)=v\,\sigma(\omega)\ge0$, and
the loss weights \eqref{eq:lambda} satisfy $\lambda_1\le1\le\lambda_2$ for
both losses. By \eqref{eq:exact} with the indicator in place of the gate, for
almost every $t$ with $\bw(t)\in\mathcal O$,
\[
  \dot\bw=v\Big[\lambda_1\big(\be_1+r_1\be_2\big)-\ind_{\omega>0}\,\lambda_2\,\bxi_2^{(2)}\Big],
  \qquad
  \dot\omega=v\,r_2\Big[\lambda_1r_1\cos\psi-\ind_{\omega>0}\,\lambda_2\,r_2\Big].
\]

We have $\omega(0)=\epsilon\,r_2(\cos\psi-\sin\psi)<0$. As long as $\omega<0$,
the first formula gives $\bw(t)=\bw(0)+\tau(t)(\be_1+r_1\be_2)$ with
$\tau(t):=\int_0^tv\lambda_1$, so $\bw$ remains in $\mathcal O$ and
$\omega(t)=\omega(0)+\tau(t)\,r_1r_2\cos\psi$. Let
$\tau^*:=-\omega(0)/(r_1r_2\cos\psi)>0$. On the compact segment
$\{\bw(0)+\tau(\be_1+r_1\be_2):\tau\in[0,\tau^*]\}$ the quantity $v\lambda_1$,
a continuous function of $\bw$ since $v=\norm{\bw}$, is bounded below by some
$m>0$. Hence $\dot\tau\ge m$ while $\omega<0$, and the trajectory, which is
uniquely determined up to that point, reaches $\omega=0$ at a time
$t_0\le\tau^*/m$, provided $T'\ge t_0$.

Suppose now that $T'>t_0$. By continuity there are $\eta'>0$, $v_{\min}>0$ and
$\lambda_{\min}>0$ such that $\bw(t)\in\mathcal O$, $v(t)\ge v_{\min}$ and
$\lambda_1(t)\ge\lambda_{\min}$ for all $t\in J:=[t_0,t_0+\eta']$. The formula
for $\dot\omega$, $\lambda_1\le1\le\lambda_2$ and $r_1\cos\psi=0.01<r_2$ then
give, for almost every $t\in J$,
\[
\begin{aligned}
  \omega(t)\le0\ &\Longrightarrow\ \dot\omega(t)\ge c_+:=v_{\min}\lambda_{\min}\,r_1r_2\cos\psi>0,\\
  \omega(t)>0\ &\Longrightarrow\ \dot\omega(t)\le-c_-:=-v_{\min}\,r_2\,(r_2-r_1\cos\psi)<0 .
\end{aligned}
\]
The set $Z:=\{t\in J:\omega(t)=0\}$ has measure zero, since the derivative of
an absolutely continuous function vanishes almost everywhere on each of its
level sets, whereas $\dot\omega\ge c_+>0$ almost everywhere on $Z$. The set
$\{t\in J:\omega(t)>0\}$ is empty: on one of its connected components, with
left endpoint $s_1$, we would have $\omega(s_1)=0$ and
$\omega(t)=\int_{s_1}^t\dot\omega\le-c_-(t-s_1)<0$. In the same way
$\{t\in(t_0,t_0+\eta']:\omega(t)<0\}$ is empty, because on a component with
left endpoint $s_1$ we would have $\omega(s_1)=0$ and
$\omega(t)\ge c_+(t-s_1)>0$. Therefore $\omega=0$ on $(t_0,t_0+\eta']$, which
contradicts the fact that $Z$ has measure zero. Hence $T'\le t_0$.
\end{proof}

In this example the vector field points toward the hyperplane
$\{\inner{\bw}{\bxi_2^{(2)}}=0\}$ from both sides, and the convention
$\sigma'(0)=0$ forbids the trajectory to remain on it. In the sense of
Definition~\ref{def:solution} the trajectory continues: by
Proposition~\ref{prop:minnorm} it slides along the hyperplane, with the gate
of $\bxi_2^{(2)}$ equal to $\lambda_1r_1\cos\psi/(\lambda_2r_2)\le1/4$, a value
that changes with time through the loss weights, so that no other fixed value
of $\sigma'(0)$ would do either. Numerically, $t_0\approx3.31$ for
$\epsilon\in\{10^{-3},10^{-6}\}$ and the exponential loss, which is smaller
than the alignment time $t_1=8$ of Theorem~\ref{thm:main}: for this instance
the statement of the theorem would be void for the narrower notion of
solution, whereas along the sliding solution $\cossim{\bw}{\us}$ keeps
increasing, as Theorem~\ref{thm:main} asserts for every solution in the sense
of Definition~\ref{def:solution}. Gradient descent is not affected by this
issue, since its iterates are always defined: on this example its iterates
alternate between the two sides of the hyperplane and, as the step size
decreases from $10^{-2}$ to $10^{-5}$, converge to the sliding solution at a
rate proportional to the step size, the fraction of iterations at which
$\bxi_2^{(2)}$ is active approaching the time average of the gate.
\endgroup

\end{document}